\pdfoutput=1
\documentclass[11pt]{article}

\PassOptionsToPackage{table}{xcolor}
\usepackage[preprint]{acl}
\usepackage{times}
\usepackage{latexsym}
\usepackage[T1]{fontenc}
\usepackage{microtype}
\usepackage{inconsolata}
\usepackage{graphicx}
\usepackage{booktabs}
\usepackage{amsmath}
\usepackage{amssymb}

\definecolor{frozenrow}{HTML}{EAF2FB}
\definecolor{softrow}{HTML}{F4F6F9}
\definecolor{muted}{HTML}{5A6876}
\definecolor{headerrule}{HTML}{9AA6B8}
\definecolor{posclr}{HTML}{1E7B48}
\definecolor{negclr}{HTML}{B6282E}

\newtheorem{proposition}{Proposition}

\newcommand{\best}[1]{\textbf{#1}}
\newcommand{\runner}[1]{\underline{#1}}
\newcommand{\sd}[1]{{\color{muted}\scriptsize$\pm$#1}}
\newcommand{\TopSum}{\operatorname{TopSum}}

\title{%
  \vspace{-1.00cm}%
  \includegraphics[width=\textwidth]{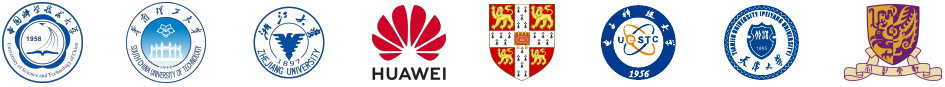}\\[0.22cm]
  {\color{headerrule}\rule{\textwidth}{0.55pt}}\\[0.26cm]
  EquiCert: Certifying Rank Reversals After\\
  Grading Revisions via Equality Archives\\[0.10cm]
  {\color{headerrule}\rule{\textwidth}{0.55pt}}\\[-0.25cm]%
}

\author{%
  {\normalsize\bfseries
    Zhihao Wang$^{1,*}$,\enspace
    Ke Wang$^{1,*}$,\enspace
    Jianbo Liu$^{2}$,\enspace
    Zhifan Jiang$^{3}$,\enspace
    Hejing Wang$^{1}$,\enspace
    Yansong Wei$^{3}$,}\\[-1pt]
  {\normalsize\bfseries
    Junbao Hu$^{4}$,\enspace
    Minghong Zhao$^{5}$,\enspace
    Ningsheng Wu$^{6}$,\enspace
    Qi Tang$^{7,\dagger}$,\enspace
    Haodong Li$^{8,\dagger}$}\\[4pt]
  {\small\mdseries
    $^{1}$University of Science and Technology of China (USTC)\quad
    $^{2}$South China University of Technology (SCUT)}\\[-1pt]
  {\small\mdseries
    $^{3}$Zhejiang University (ZJU)\quad
    $^{4}$Huawei Technologies Co., Ltd.\quad
    $^{5}$University of Cambridge}\\[-1pt]
  {\small\mdseries
    $^{6}$University of Electronic Science and Technology of China (UESTC)\quad
    $^{7}$Tianjin University (TJU)}\\[-1pt]
  {\small\mdseries
    $^{8}$The Chinese University of Hong Kong (CUHK)}\\[3pt]
  {\footnotesize\mdseries
    $^{*}$Equal contribution.\qquad $^{\dagger}$Corresponding authors.}\\[2pt]
  {\scriptsize\mdseries\ttfamily
    \{wangzh\_pukcuas, kewang\_luk, wanghejing\}@mail.ustc.edu.cn,\enspace
    202520143316@mail.scut.edu.cn,\enspace
    \{jiangzf1231, weiyansong\}@zju.edu.cn,}\\[-2pt]
  {\scriptsize\mdseries\ttfamily
    hujunbao2022@163.com,\enspace
    mz492@cam.ac.uk,\enspace
    2026080907017@std.uestc.edu.cn,\enspace
    qitang2319@tju.edu.cn,\enspace
    mickyhimself4@gmail.com}%
}

\begin{document}
\maketitle

\begin{abstract}
Benchmark revisions can reverse pairwise rankings on fixed model outputs.
We study custodian-held audits where a maintainer retains raw responses, discloses which models produced identical canonical parsed answers, and pays to regrade reviewed items.
\textbf{EquiCert} archives anonymous equivalence partitions per ambiguous old-score group; under a shared deterministic grader, equalities tighten worst-case integer bounds on revised differences, including under item withdrawal.
We prove a zero-false-positive one-bit normal form and fixed-subgroup unanimity optimality under mixture-i.i.d.\ priors (0.30--0.50 bits/item), while lossless packets encode full partitions in 311--1,564~B/suite (1,287~B MMLU-Redux; 1,564~B PlatinumBench, 28,479$\times$ below its 44.5~MB raw responses).
At half budget ($\lceil 0.5n\rceil$ rows/task), frozen \texttt{pack\_width} certifies \textbf{82/94} reversals on MMLU-Redux and \textbf{43/104} on PlatinumBench vs.\ 72.7/29.0 for 26 external baselines, matched by zero-tuning \texttt{EquiCert-Simple} (\textbf{80.0/94}, \textbf{43.2/104}, 10 seeds).
On PlatinumBench, even an omniscient Scores-only auditor choosing a separate half-budget list per pair certifies at most 28/104 ($B^*{=}26$ shared); reaching 43 saves 23.2\% rows vs.\ Scores online ($\ge$8.4\% allocated quota vs.\ oracle) and cuts judge calls by 88.9--92.4\% via deduplication (+13.0--14.3 leads at equal unique calls).
Across six archival positive panels (526 reversals) and pre-registered 49-model relation extraction (TACREV/Re-TACRED; 19 strict reversals, 13.5\% withdrawals), \texttt{pack\_width} and \texttt{Simple} reach 13W/18T/0L and 12W/19T/0L vs.\ QBC entropy at 50\% across 31 positive tasks/panels (winning 6.0--7.0 vs.\ 0.0--0.3 at 25\% on Re-TACRED-dev, where Scores-only's oracle stays 0/19 through 75\%), while WANLI, logic, open-generation, and multi-rater audits map scope boundaries.
Code and anonymized boards are available at \url{https://github.com/Pukcuas/EquiCert}.
\end{abstract}

\section{Introduction}
\label{sec:intro}

On PlatinumBench DROP~\citep{vendrow-etal-2025-platinum}, Meta-Llama-3.1-405B-Instruct initially trails Meta-Llama-3.1-70B-Instruct by 25/250 answers; after curation withdraws 41 flawed items and updates references, 405B leads by 5/209 retained items.
Suppose an auditor reviews 125 items (half the benchmark) to certify this reversal exceeds 1 percentage point with zero statistical assumptions on unreviewed rows.
From old pass/fail scores alone, 125 rows leave the pair undecided---even a hindsight oracle knowing all revised grades needs $\ge$174 rows.
Recording which models gave identical parsed answers within ambiguous old-score groups drops the single-pair minimum from 174 to 56 rows and certifies the reversal on the same 125-row schedule (Figure~\ref{fig:main-results}c; Appendix Figure~\ref{fig:app-mechanism}a).

Throughout, \emph{equality} means two models produced the same canonical parsed answer on an item, so any shared deterministic revised grader assigns identical scores.
Grading revisions are routine as maintainers withdraw flawed items, repair keys, expand references, or upgrade judges~\citep{alzahrani-etal-2024-benchmarks,gema-etal-2025-done,parry-etal-2025-variations,panthi-abdelfattah-2026-same}.
A binary scorecard collapses two misses $(0,0)$ regardless of whether models picked the same distractor $B$ or distinct distractors $B, C$, and collapses multi-reference hits $(1,1)$ whose revised grades can diverge; equal parsed answers lock a pair's score gap at zero, whereas unequal or unknown answers allow a full-point swing on every unreviewed row.

\begin{figure*}[t]
\centering
\includegraphics[width=\textwidth]{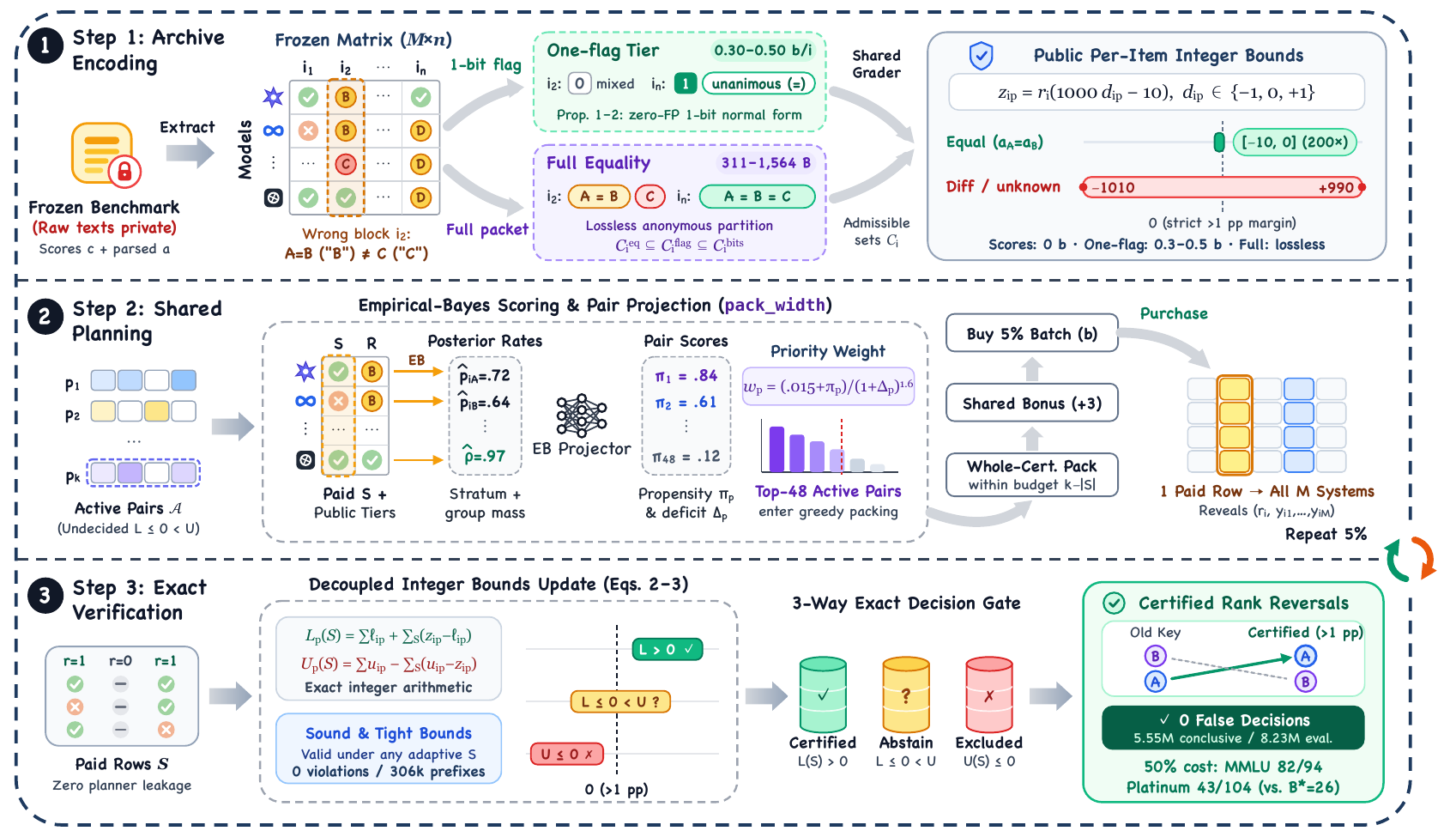}
\caption{Overview of \textbf{EquiCert}. \textbf{Step~1:} Encode frozen submissions into nested public archive tiers per ambiguous old-score group while raw texts stay private (200$\times$ tighter bounds on equal answers). \textbf{Step~2:} Run 5\%-batch planning with empirical-Bayes projections and whole-certificate packing. \textbf{Step~3:} Decoupled verifier certifies ($L>0$), abstains, or excludes ($U\le 0$), with 0 false decisions across 5.55M conclusive decisions.}
\label{fig:workflow}
\end{figure*}

Existing efficient-benchmarking selectors target MAE or global rank correlation rather than worst-case pairwise intervals~\citep{maia-polo-etal-2024-tinybenchmarks,li-xiong-2025-towards,li-etal-2025-active,zhang-etal-2025-benchmark,bowyer-etal-2026-efficient}: on 50\% PlatinumBench, Uniform and AIPW reach 1.44--1.46~pp MAE yet certify 0/104 reversals.
Moreover, counting certified reversals is non-submodular: upgrading the verifier alone adds 0.67 confirmations on MMLU-Redux and 0 on PlatinumBench, whereas replanning with equality unlocks large gains.

When does a maintainer need EquiCert?
With shareable answers and public revised keys, named options suffice: on MMLU-Redux, 2,801~B of named wrong options recover 94/94 reversals offline vs.\ 30/94 for 1,287~B anonymous partitions (Appendix Table~\ref{tab:app-cost-perm}).
Yet in two real regimes---contamination-protected private suites (\emph{Humanity's Last Exam} private split~\citep{phan-etal-2026-hle}, \emph{FrontierMath}~\citep{glazer-etal-2025-frontiermath}, \emph{LiveBench}~\citep{white-etal-2025-livebench}, Scale SEAL) and licensed corpora (LDC-licensed TACRED~\citep{alt-etal-2020-tacred,stoica-etal-2021-retacred})---three constraints hold jointly:
(1) named answers plus old scores expose plaintext accepted answers on \textbf{95.0--97.7\%} of items (2,910/3,062 PlatinumBench; 5,361/5,559 MMLU; 97.3--97.7\% TACRED) while raw caches (44.5--101.6~MB) face contamination/licensing bans;
(2) holding frozen completions avoids \emph{re-generation}, not paying experts to verify/repair flawed items (\emph{HLE-Verified}~\citep{zhai-etal-2026-hle-verified}, PlatinumBench, TREC) or paying LLM judges under rubric updates; and
(3) across thousands of leaderboard pairs, statistical CIs suffer 13--70\% FDR unadjusted or collapse to 0.0--0.3 reversals under valid FWER/FDR control (\S\ref{sec:transfer}).
EquiCert (Figure~\ref{fig:workflow}) keeps raw responses private, publishes anonymous equalities (\emph{One-flag} or lossless \emph{Full}), and pays to regrade requested rows---enabling external planning, zero-FP certification, and 88.9--92.4\% judge deduplication (no formal privacy guarantee).
Our contributions on fixed submissions are:
\begin{enumerate}
\setlength{\itemsep}{0pt}\setlength{\parskip}{0pt}\setlength{\topsep}{1.0pt}
    \item \textbf{Deterministic certificates, ceilings, and threshold law (\S\ref{sec:setup}).} Exact integer intervals handle withdrawal with 0 false decisions across 5.55M conclusive decisions, prove shared ceilings ($B^*, F^*, E^*$) on 74 tasks, and derive a fixed-schedule threshold law explaining verifier-only stalls.
    \item \textbf{Minimal-bit theory and packets (\S\ref{sec:coding}).} We prove a one-bit normal form and fixed-subgroup optimality under mixture-i.i.d.\ priors (40,976 encoders verified), grounding \emph{One-flag} (0.30--0.50 b/r) and lossless \emph{Full} packets (311--1,564~B; 35.7--52.3\% below flat).
    \item \textbf{Archive gains, tuning-free planning, and transfer (\S\ref{sec:results}--\ref{sec:transfer}).} At 50\% cost, frozen \texttt{pack\_width} certifies \textbf{82/94} (MMLU) and \textbf{43/104} (PlatinumBench, above Scores-only's separate-pair oracle of 28) vs.\ 72.7/29.0 externally, matched by zero-tuning \texttt{EquiCert-Simple} (\textbf{80.0/43.2}, 10 seeds). Across 31 positive tasks/panels including six archival panels and pre-registered 49-model \textbf{Re-TACRED/TACREV}, both achieve 13W/18T/0L and 12W/19T/0L vs.\ QBC entropy at 50\% (0 losses), breaking a 0/19 Scores-only oracle wall and beating valid statistical CIs (0.0--3.7).
\end{enumerate}

\section{Problem Setup and Exact Certificates}
\label{sec:setup}

\paragraph{Exact tests under changing denominators.}
Consider a task with $n$ original items and $M$ systems whose frozen outputs are graded under an old and a revised rule.
Revisions may withdraw items ($r_i \in \{0,1\}$) and update binary scores ($y_{im} \in \{0,1\}$), altering the accuracy denominator $\sum_i r_i$.
Fix a strict margin $\delta = m/1000$ ($m=10$, i.e., 1~pp).
An ordered pair $p=(A,B)$ enters the eligible pool $\mathcal{P}$ when $A$ trailed $B$ by strictly more than $\delta$ on the $n$ old items.
A \emph{true reversal} occurs when $A$ leads $B$ by strictly more than $\delta$ on retained items ($\sum_i r_i \ge 1$), equivalent to the integer condition
\begin{equation}
\sum_{i=1}^n z_{ip} > 0, \qquad z_{ip} = r_i \bigl(1000\, d_{ip} - m\bigr),
\label{eq:integer-target}
\end{equation}
where $d_{ip} = y_{iA} - y_{iB} \in \{-1, 0, 1\}$ (in hundredths at $m{=}10$: $\sum_i r_i(100 d_{ip}-1) \ge 1$; e.g., the DROP witness yields $+2910$, strictly $>0$).
No reversal is certifiable while the all-withdrawn completion ($r_i{=}0\,\forall i$) remains admissible; observing any retained paid row ($r_i{=}1$) rules it out (Appendix Proposition~\ref{prop:adaptive-sound}).

\paragraph{Admissible sets and interval bounds.}
For each item $i$, the public archive and revision policy specify an admissible set $C_i$ of joint outcomes $(r_i, y_{i1}, \dots, y_{iM})$, with per-pair extrema $\ell_{ip} = \min_{C_i} z_{ip}$ and $u_{ip} = \max_{C_i} z_{ip}$.
Buying row $i \in S$ reveals $(r_i, y_{i1}, \dots, y_{iM})$ for all $M$ systems at once, collapsing $[\ell_{ip}, u_{ip}]$ to $z_{ip}$.
After buying $S \subseteq \{1,\dots,n\}$, the worst-case bounds are
\begin{align}
L_p(S) &= \sum_{i=1}^n \ell_{ip} + \sum_{i \in S} (z_{ip} - \ell_{ip}), \label{eq:lower} \\
U_p(S) &= \sum_{i=1}^n u_{ip} - \sum_{i \in S} (u_{ip} - z_{ip}). \label{eq:upper}
\end{align}
The verifier certifies a reversal if $L_p(S) > 0$, excludes it if $U_p(S) \le 0$, and abstains otherwise.

Under unrestricted key or reference repair with optional withdrawal, any shared deterministic grader enforces $d_{ip}=0$ whenever $a_{iA}=a_{iB}$, locking $z_{ip} \in [-m, 0]$ (width 10).
When canonical answers differ or equality is unknown, either system can gain a point, widening $z_{ip}$ to $[-1000-m, 1000-m]$ (width 2000).

\begin{table}[t]
\centering
\renewcommand{\arraystretch}{0.88}
\resizebox{\linewidth}{!}{%
\begin{tabular}{@{}lp{7.2cm}@{}}
\toprule
\textbf{Field / Tier} & \textbf{Public vs.\ custodian specification} \\
\midrule
Public metadata & Old scores $c_{im}$, item IDs, roster order, \texttt{single\_old} flag, option count $k_i$ (or open), canonical parser. \\
Custodian-only & Raw response texts; executes paid regrade of row $i$, returning $(r_i, y_{i1},\dots,y_{iM})$. \\
\emph{Scores only} & Rule-implied equality (hits if \texttt{single\_old}; misses if $k_i=2$); unknowns decoded as singletons. \\
\emph{One-flag} & +1 unanimity bit per ambiguous equal-score block (wrong blocks; plus old-hit blocks if $\neg$\texttt{single\_old}). \\
\rowcolor{frozenrow}\textbf{\emph{Full equality}} & Lossless anonymous partition per ambiguous equal-score block (wrong + multi-ref.\ old-hit). \\
\bottomrule
\end{tabular}%
}
\caption{Archive protocol and field visibility. Lower tiers decode unknown equalities as isolated singletons without reading hidden answers.}
\label{tab:protocol}
\end{table}

\paragraph{Protocol, parsing, and soundness audit.}
Table~\ref{tab:protocol} lists public vs.\ custodian fields: single-key items encode only wrong blocks, whereas multi-reference items (\texttt{single\_old}=false, 66/250 SQuAD) also encode old-hit blocks.
Parse failures map to canonical \texttt{None} scored 0 (9/73,488 PlatinumBench cells); math canonicalizes floats while open text compares literal strings.
Auditing all 74 primary tasks (174,539 cells) confirms \textbf{0} determinism violations and that \texttt{chaos-alphanli} is the sole $k_i{=}2$ task (0 parse failures; all PlatinumBench tasks use open-set $k_i{=}0$, and binary tasks admitting parse failures must set $k_i^{\mathrm{eff}}{=}3$, Appendix Proposition~\ref{prop:binary-parse}); any paid row with $a_{iA}{=}a_{iB}$ and $y_{iA}{\ne}y_{iB}$ flags broken determinism (as on WMT23).

\paragraph{Soundness, threshold law, and ceilings.}
Under Cartesian-product item sets $C_i$, Eqs.~\eqref{eq:lower}--\eqref{eq:upper} are sound and tight for any adaptive $S$, with nested bounds $L_p^{\mathrm{eq}}(S){\ge}L_p^{\mathrm{flag}}(S){\ge}L_p^{\mathrm{bits}}(S)$ and $U_p^{\mathrm{eq}}(S){\le}U_p^{\mathrm{flag}}(S){\le}U_p^{\mathrm{bits}}(S)$ (0 violations across 3,510 trajectories and 306,225 prefixes).
On any fixed schedule $S$, upgrading Scores-only to Full satisfies $L_p^{\mathrm{Full}}(S) - L_p^{\mathrm{Scores}}(S) = 1000\,N_p(S)$ ($N_p(S)$ counting unreviewed rows equating $(A,B)$ beyond old-score rules), certifying $p$ newly iff $1000\,N_p(S) \ge 1 - L_p^{\mathrm{Scores}}(S)$ (\textbf{0} mismatches across 13,544 primary pair-schedule instances; exact 1/1 Scores-planned and 75/75 Full-planned match; Appendix Proposition~\ref{prop:threshold}).
At budget $k$, the \emph{separate-pair ceiling} counts $p\in F$ whose sorted-gain prefix of $g_{ip}=z_{ip}-\ell_{ip}$ closes deficit $d_p=1-\sum_i\ell_{ip}$ in $\le k$ rows; the \emph{shared-list ceiling} ($B^*, F^*, E^*$) maximizes $\sum_{p\in F}h_p$ subject to $\sum_i x_i{=}k$ and $\sum_i g_{ip}x_i \ge d_p h_p$ ($x_i,h_p\in\{0,1\}$).
Pairing necessary condition $\TopSum_k((\sum_{p\in J}w_p G_{ip})_i)\ge\sum_{p\in J}w_p D_p$ ($w_p\ge 0$) with feasible $k$-row schedules proves exact ceilings on all 74 primary tasks for all three tiers (69+5, 69+5, 71+3), while relevant-variable analysis gives exact adaptive worst-case cost for retained finite-label merging (verified on 6,825 Bellman states; Appendix~\ref{app:proofs}, Table~\ref{tab:app-proofs}).

\section{Archive Coding Theory and Shared Planning}
\label{sec:method}

\subsection{Storage-Bounded Equality Archives}
\label{sec:coding}

Fix an ambiguous equal-score block of $n_b \ge 2$ models with $q \ge 2$ legal options ($q=3$ for a four-option wrong block).
An encoder maps $x \in [q]^{n_b}$ to a codeword; a decoder outputs certified equal pairs $D \subseteq E(x) = \{\{i,j\} : x_i=x_j\}$ using the codeword together with public old scores and block metadata.

\begin{proposition}[One-Bit Normal Form]
\label{prop:onebit-nf}
If every 2-coloring in $[q]^{n_b}$ is admissible, any sound one-bit code has at most one informative codeword and is weakly dominated pointwise by testing simultaneous unanimity of fixed disjoint subgroups.
\end{proposition}

Two codewords certifying edges $e_0, e_1$ form a 2-colorable graph, yielding a legal input that forces a false positive on whichever codeword is sent.
When models share an item propensity vector $P=(P_1,\dots,P_q)$ and answer i.i.d.\ given $P$~\citep{goel-etal-2025-great}:

\begin{proposition}[Single-Group Optimality]
\label{prop:single-group}
Under any mixture-i.i.d.\ prior with uniform pair weights, the maximum expected certified equal pairs for a sound one-bit code is
\begin{equation}
\max_{2 \le m \le n_b} F(m), \qquad F(m) = \binom{m}{2}\, \mathbb{E}\!\left[\sum_{a=1}^q P_a^m\right],
\end{equation}
attained by one unanimity bit on a fixed subgroup of size $m$. Under symmetric $\mathrm{Dirichlet}(\alpha)$, whole-block testing ($m=n_b$) is optimal for all $n_b$ whenever $(q-1)\alpha \le 2$.
\end{proposition}

Thus, optimal one-bit coding tests unanimity on a fixed subgroup, not necessarily the full block (e.g., under uniform errors on $n_b{=}4,q{=}3$, whole-block gives $2/9$ vs.\ $1/3$ for a pair; Appendix Table~\ref{tab:app-enum}); we default to whole-block unanimity under correlated errors without claiming universal optimality.
Appendix~\ref{app:proofs} proves Propositions~\ref{prop:onebit-nf}--\ref{prop:single-group}, the uniform weighted bound ($w_{\max}/q$), and the worst-case collision-witness bound ($\lceil\log_2 M\rceil$ bits, $M{=}\binom{q+1}{2}$ for $n_b{>}q$ or $\binom{n_b}{2}+1$ for $2{\le}n_b{\le}q$), all verified by exact rational enumeration over 40,976 symmetry-reduced encoders.

\paragraph{Lossless packets vs.\ 1-bit extension.}
In practice, \emph{Full equality} is recommended: selecting per nonempty task the shortest of four lossless modes (flat restricted-growth rank~\citep{lewenstein-etal-2013-succinct}, unary block-count rank, unanimity+rank, or mixed-radix; Appendix~\ref{app:algo}) encodes 100\% of equalities in 311--1,564~B/suite, while \emph{One-flag} offers the minimal 1-bit legacy upgrade.

\subsection{Shared-Budget Certificate Planning}
\label{sec:planner}

Resolving \emph{all} pairs admits an adaptive-submodular surrogate~\citep{deshpande-etal-2014-approximation,golovin-krause-2011-adaptive}, whereas counting \emph{confirmed reversals} is non-submodular (a pair needing gain 2 from two gain-1 rows scores 0 after one row and +1 after two).
Frozen 5\%-batch \texttt{pack\_width} bridges this in three stages (exact constants and pseudocode in Appendix~\ref{app:algo}, Figure~\ref{fig:alg-pack}):
(1) \emph{Empirical-Bayes projection} from old scores, decoded group mass, and paid rows estimates reversal probability $\pi_p$, surplus $e_p$, and deficit $\Delta_p=\max(-L_p(S)/1000,0)$;
(2) \emph{Greedy whole-certificate packing} ranks active pairs by $\pi_p/(1+\Delta_p)^\gamma$ and packs low-cost whole certificates fitting inside $k-|S|$ using half-width gain $\tilde{g}_{ip}=\frac{1}{2}(u_{ip}-\ell_{ip})/1000$ and score $\pi_p/(1+\mathrm{cost}_p)^\beta$;
(3) \emph{Decoupled verification} prioritizes packed rows over base coverage and hands paid rows to Eqs.~\eqref{eq:lower}--\eqref{eq:upper}, which alone govern all claims with zero leakage.

\paragraph{Zero-tuning simplification and sensitivity.}
Stripping every tuned weight and cap yields \texttt{EquiCert-Simple} ($\gamma{=}\beta{=}1$, two-stratum Laplace posterior, full active pool, unit bonus; Appendix~\ref{app:algo}), achieving \textbf{80.0$\pm$1.1} (MMLU), \textbf{43.2$\pm$0.6} (PlatinumBench, exceeding frozen 43.0), and \textbf{2.0} (ChaosNLI) over 10 seeds.
All 20 1D perturbations of pool cap, exponents, bonus, and batch size (1--10\%) remain in a flat \textbf{80--82} / \textbf{38--45} plateau at 0.22--1.63~s/seed CPU (Appendix Figure~\ref{fig:app-4pt}c, Table~\ref{tab:app-sens}).

\section{Experimental Setup}
\label{sec:exp}

\paragraph{Primary suites.}
We evaluate three suites at primary shared budget $k=\lceil 0.5n\rceil$ (plus 20\%, 75\%, 90\%), seeds 0--2, and strict $>1$~pp margins:
\textbf{MMLU-Redux}~\citep{gema-etal-2025-done} (57 subjects, 5,559 items, 14 LLMs, 4,360 pairs, 94 reversals);
\textbf{PlatinumBench}~\citep{vendrow-etal-2025-platinum} (14 tasks, 3,062 items, 24 models, 2,389 pairs, 104 reversals; 66/250 SQuAD items multi-reference);
and \textbf{ChaosNLI}~\citep{nie-etal-2020-learn} (SNLI, MNLI-m, $\alpha$NLI; 4,645 items, 5 checkpoints, 23 pairs, 2 reversals).

\paragraph{External domains and baselines.}
With \texttt{pack\_width} frozen, we audit six external domains:
(i) \textbf{WANLI}~\citep{liu-etal-2022-wanli} (fresh 5-model NLI, 4,835 items, 8 pairs, 0 full-board reversals);
(ii) \textbf{FOLIO/MALLS}~\citep{brunello-etal-2026-fixing} (275/100 items; 0/3 pairs, 0 reversals);
(iii) \textbf{Retrieval} (LLMJudge~\citep{rahmani-etal-2025-judging}, TREC DL19~\citep{parry-etal-2025-variations}, DL20/22/23~\citep{arabzadeh-clarke-2025-prompt}, DL21);
(iv) \textbf{Sentiment} (SemEval-16/17~\citep{nakov-etal-2016-semeval,rosenthal-etal-2017-semeval});
(v) \textbf{Relation extraction} (pre-registered TACREV~\citep{alt-etal-2020-tacred} / Re-TACRED~\citep{stoica-etal-2021-retacred}, 49 models, 42 classes);
and (vi) \textbf{Boundaries} (SummEval~\citep{ali2026judge}, WMT23 MQM, plus NQ301/MIFE-EN/IFBench probes).
All 26 adapted baselines---score selection~\citep{rodriguez-etal-2021-evaluation,holzmuller-etal-2023-framework,maia-polo-etal-2024-tinybenchmarks,vivek-etal-2024-anchor,li-xiong-2025-towards,zouhar-etal-2025-select,berrada-etal-2025-scaling,bowyer-etal-2026-efficient}, vote/model selection~\citep{sawade-etal-2012-active,hara-etal-2024-active,okanovic-etal-2025-models}, RL/NP~\citep{li-etal-2025-active}, and RSL/AIPW~\citep{zhang-etal-2025-benchmark}---plus 8 internal ablations/tiers pay once per row under the identical verifier (Appendix Table~\ref{tab:app-main}).

\section{Main Results and Mechanism Analysis}
\label{sec:results}

\begin{table}[t]
\centering
\renewcommand{\arraystretch}{0.94}
\resizebox{\linewidth}{!}{%
\begin{tabular}{@{}lrrrr@{}}
\toprule
 & \multicolumn{2}{c}{\textbf{MMLU-Redux}} & \multicolumn{2}{c}{\textbf{PlatinumBench}} \\
\cmidrule(lr){2-3}\cmidrule(lr){4-5}
\textbf{Selection rule (50\% cost)} & \textbf{Pos.$\uparrow$} & \textbf{All$\uparrow$} & \textbf{Pos.$\uparrow$} & \textbf{All$\uparrow$} \\
\midrule
\multicolumn{5}{@{}l}{\textit{Score-based external rules (full verifier)}} \\
Uniform & 0.0\sd{0.0} & 580.7 & 0.0\sd{0.0} & 465.0 \\
BestSample / Annealing (EMNLP 25) & 0.7 / 2.0 & 440 / 484 & 0.0 / 0.0 & 412 / 401 \\
MIQ (NeurIPS 26) / Fisher (ACL 21) & 8.0 / 0.0 & 2118 / 424 & 0.0 / 0.0 & 1124 / 1139 \\
Entropy-LURE (NeurIPS 25) & 41.3\sd{1.5} & 3554.7 & 13.3\sd{0.6} & 1683.7 \\
APW-hard (EACL 24) & 42.3\sd{2.5} & 3458.0 & 14.0\sd{0.0} & 1683.3 \\
Tiny IRT 5D (ICML 24) & 44.3\sd{2.1} & 3479.7 & 12.7\sd{1.5} & 1605.3 \\
Old-score disagreement & 48.0\sd{2.0} & 3796.7 & 13.3\sd{0.6} & 1701.7 \\
Mean (TACL 25) & 53.7\sd{0.6} & 3831.3 & 14.7\sd{1.2} & 1709.0 \\
\midrule
\multicolumn{5}{@{}l}{\textit{Vote \& model-selection external rules (full verifier)}} \\
VMA (ML 24) & 66.0\sd{1.0} & 3784.3 & 28.0\sd{0.0} & 1835.0 \\
QBC entropy & 71.3\sd{1.2} & 3989.7 & 29.0\sd{0.0} & \best{1897.3} \\
Answer disagreement & 71.7\sd{0.6} & \best{4000.0} & 29.0\sd{0.0} & \runner{1892.3} \\
Selector $\epsilon{=}.46$ (AISTATS 25) & 72.3\sd{0.6} & 3822.7 & --- & --- \\
QBC margin & 72.7\sd{0.6} & 3993.0 & 28.0\sd{0.0} & 1878.7 \\
\midrule
\multicolumn{5}{@{}l}{\textit{Internal planner ablations (full verifier)}} \\
Without joint planning & 81.0\sd{0.0} & 3875.0 & 39.0\sd{0.0} & 1888.0 \\
Predicted-gain plan & \best{83.0}\sd{0.0} & 3889.0 & 39.0\sd{0.0} & 1883.0 \\
EquiCert-Simple (zero-tuning) & 80.0\sd{1.0} & 3886.7 & \best{43.3}\sd{0.6} & 1880.3 \\
\midrule
\multicolumn{5}{@{}l}{\textit{Archive tiers under frozen \textnormal{\texttt{pack\_width}}}} \\
EquiCert: Scores only & 64.7\sd{1.2} & 3742.7 & 20.0\sd{0.0} & 1699.0 \\
EquiCert: One-flag & 78.0\sd{0.0} & 3882.0 & 31.3\sd{0.6} & 1861.0 \\
\rowcolor{frozenrow}\textbf{EquiCert: Full equality (frozen)} & \runner{82.0}\sd{0.0} & 3886.0 & \runner{43.0}\sd{0.0} & 1886.0 \\
\midrule
Hindsight ceilings ($B^* / F^* / E^*$) & \multicolumn{2}{c}{79 / 88 / 92 (of 94)} & \multicolumn{2}{c}{26 / 36 / 53 (of 104)} \\
\bottomrule
\end{tabular}%
}
\caption{Confirmed reversals (\textbf{Pos.}) and total decisions (\textbf{All}, of 4,360 MMLU and 2,389 Platinum pairs) at 50\% cost (3-seed means $\pm$ SD). On ChaosNLI (2 reversals / 23 pairs), One-flag and Full certify 2.0/2 (16.0/23 All) vs.\ 0.0/2 for Scores-only. All 34 primary configurations appear in Appendix Table~\ref{tab:app-main}.}
\label{tab:main}
\end{table}

\subsection{Planner Comparison Under the Same Archive}

Table~\ref{tab:main} separates same-archive planner comparisons (all using the Full equality verifier) from cross-archive tier comparisons.
Under the Full verifier at 50\% cost, frozen \texttt{pack\_width} certifies \textbf{82.0/94} reversals on MMLU-Redux (87.2\% recall, 89.1\% of $E^*=92$) and \textbf{43.0/104} on PlatinumBench (41.3\%, 81.1\% of $E^*=53$), plus 2/2 on ChaosNLI.

Three planner tradeoffs stand out.
First, score-approximation rules (BestSample, Annealing, MID, MIQ, Fisher) certify 0--8 reversals on MMLU and 0 on PlatinumBench even with Full verification, as representative subsets neglect boundary pairs.
Second, vs.\ the strongest adapted baselines (QBC margin 72.7 MMLU; QBC entropy/Answer dis.\ 29.0 Platinum), \texttt{pack\_width} adds +9.3 on MMLU (95\% CI [+1.47, +21.72]~pp; 5W/11T/0L) and +14.0 on Platinum (+13.46~pp, 2W/4T/0L, CI [0.00, +23.08]~pp; with $N{=}6$, $(4/6)^6{\approx}8.8\%$ of resamples draw only ties, leaving cross-revision magnitude uncertain from Platinum alone; Appendix Table~\ref{tab:app-ci}).
At 50\% budget across 31 positive tasks/panels (745 reversals), \texttt{pack\_width} records \textbf{13W/18T/0L} ($p{=}0.0002$) and \texttt{EquiCert-Simple} \textbf{12W/19T/0L} ($p{=}0.0005$) vs.\ QBC entropy; \texttt{pack\_width}'s micro-average recall gain falls from +27.47 to +8.28~pp when TREC DL20 is omitted, while macro-average gains are +12.17 and +10.33~pp (Appendix Table~\ref{tab:app-cross-gen}).
Third, \texttt{EquiCert-Simple} confirms robustness (\textbf{80.0$\pm$1.0} MMLU, \textbf{43.3$\pm$0.6} Platinum; 80.0/43.2 over 10 seeds, Appendix Table~\ref{tab:app-sens}), whereas \emph{Predicted-gain} trades MMLU (\textbf{83.0}) for Platinum (39.0) and QBC/Answer dis.\ exclude more negatives (\textbf{All}: 4,000/1,897 vs.\ 3,886/1,886).

\begin{figure*}[t]
\centering
\includegraphics[width=\textwidth]{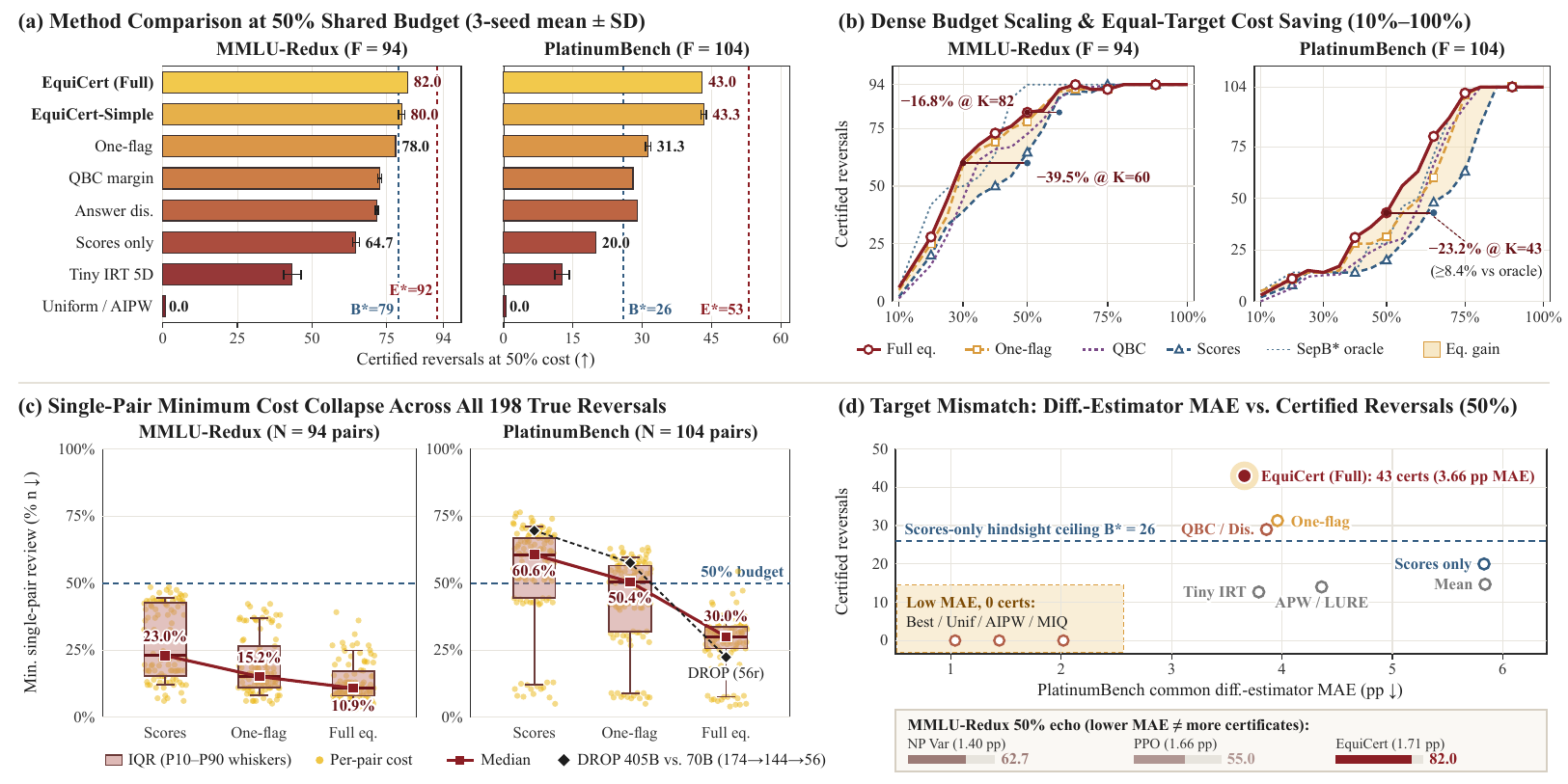}
\caption{Primary empirical results on MMLU-Redux and PlatinumBench. \textbf{(a)} Certified reversals at 50\% shared budget (3-seed mean $\pm$ SD), including zero-tuning \texttt{EquiCert-Simple} (80.0/43.3), vs.\ ceilings $B^*,E^*$. \textbf{(b)} Dense 5\%-grid scaling (10--100\%) with equal-target row-saving brackets ($-$39.5\% @ $K{=}60$, $-$16.8\% @ $K{=}82$ MMLU; $-$23.2\% @ $K{=}43$ Platinum, $\ge$8.4\% allocated quota vs.\ $\mathrm{Sep}B^*$ oracle). \textbf{(c)} Minimum single-pair costs across 198 reversals (DROP witness $174\to 144\to 56$). \textbf{(d)} Target mismatch: low-MAE estimators certify 0/104 PlatinumBench reversals. Extended diagnostics appear in Appendix Figures~\ref{fig:app-mechanism}--\ref{fig:app-4pt}.}
\label{fig:main-results}
\end{figure*}

\subsection{Ceilings, Equal-Target Cost, and Mechanism}

At half budget on PlatinumBench, EquiCert certifies \textbf{43/104} reversals on one shared list per task (Table~\ref{tab:storage-ceilings}, Figure~\ref{fig:main-results}a--c).
From old scores alone, only \textbf{28/104} are even individually certifiable by an omniscient auditor picking a separate list per pair: the +15 gap comes from eight DROP and seven SQuAD reversals where scorecards certify zero (Appendix Table~\ref{tab:app-per-task}).
Sharing one list lowers the Scores-only ceiling to $B^*{=}26$ via HotpotQA (14$\to$12, Appendix Table~\ref{tab:app-proofs}), while Full lifts separate feasibility to 103 ($E^*{=}53$), halves median min cost (151.5$\to$75.0), and stays 9--17 above $B^*$ under every leave-one-task-out.
On the evaluated grid at $K{=}43$ on PlatinumBench (Figure~\ref{fig:main-results}b, Appendix Table~\ref{tab:app-cost}), Full needs \textbf{1,532 rows} (50\%) vs.\ 1,994 (65\%, \textbf{23.2\%} saved) for online Scores and 1,839 (60\%, \textbf{16.7\%}) for QBC margin.
Under any common per-task budget fraction, Scores requires $\ge$\textbf{1,673} allocated rows for any 43 reversals ($\ge$\textbf{8.4\%} saved) and $\ge$\textbf{2,189} for the specific 43 certified by Full at seed~0 ($\ge$\textbf{30.0\%} saved; $\ge$2,207 / $\approx$30.6\% on a 1\% grid).
On MMLU-Redux, $K{=}60$ saves \textbf{39.5\%} vs.\ online Scores (30\% vs.\ 50\%; $\ge$\textbf{19.5\%} under any common fraction) and $K{=}82$ saves \textbf{16.8\%} (50\% vs.\ 60\%), though Full's +3 edge over $B^*{=}79$ relies on Virology (18 vs.\ 11; 64 vs.\ 68 without it).

\paragraph{Mechanism: threshold cliff, partial disclosure, and roster scaling.}
Upgrading only the verifier on Scores-planned rows adds +0.67 on MMLU (64.7$\to$65.3) and 0 on Platinum (20.0$\to$20.0), whereas replanning adds +17.33 and +23.00 (verifying Full-planned rows under Scores drops to 38.0 and 14.0).
Partial disclosure of 0--100\% of ambiguous blocks (10 repeats; Appendix Figure~\ref{fig:app-4pt}a) shows Proposition~\ref{prop:threshold}'s threshold cliff: Platinum \emph{Fixed-Full} stays flat at 14.0 through 75\% before jumping to 43.0 at 100\%, whereas \emph{Replanned} climbs smoothly ($20.0{\to}43.0$).
Across tested roster sizes ($M{=}4\text{--}24$ Platinum; $4\text{--}14$ MMLU; Appendix Figure~\ref{fig:app-4pt}b), Full improves mean recall over online Scores at every size on both suites (+22.1--70.1 / +13.4--19.1~pp) and exceeds the Scores-only separate-pair ceiling $\mathrm{Sep}B^*$ at every tested size on PlatinumBench (on MMLU-Redux, $\mathrm{Sep}B^*$ is already 100\%); post-hoc dual-group ablation on PlatinumBench (Appendix Table~\ref{tab:dual-group}) attributes 39/104 to wrong-answer partitions and +4 to SQuAD multi-reference hits.

\begin{table}[t]
\centering
\renewcommand{\arraystretch}{0.88}
\resizebox{\linewidth}{!}{%
\begin{tabular}{@{}lrrrrrr@{}}
\toprule
\textbf{Suite / Archive} & \textbf{Bytes} & \textbf{Edges} & \textbf{Med.} & \textbf{Sep.} & \textbf{Cap} & \textbf{Online} \\
\midrule
\multicolumn{7}{@{}l}{\textit{MMLU-Redux (5,559 rows; 94 rev.; flat = 2,124 B; 1,785 flags)}} \\
Scores only & 0 & 0.0\% & 22.5 & 94 & 79 & 64.7\sd{1.2} \\
One-flag (0.321 b/r) & 249 & 55.3\% & 15.0 & 94 & 88 & 78.0\sd{0.0} \\
\rowcolor{frozenrow}\textbf{Full packet} & \textbf{1,287} & \textbf{100.0\%} & \textbf{9.0} & \textbf{94} & \textbf{92} & \textbf{82.0}\sd{0.0} \\
\midrule
\multicolumn{7}{@{}l}{\textit{PlatinumBench (3,062 rows; 104 rev.; flat = 2,991 B; 920 flags)}} \\
Scores only & 0 & 0.0\% & 151.5 & 28 & 26 & 20.0\sd{0.0} \\
One-flag (0.300 b/r) & 122 & 45.4\% & 126.0 & 51 & 36 & 31.3\sd{0.6} \\
\rowcolor{frozenrow}\textbf{Full packet} & \textbf{1,564} & \textbf{100.0\%} & \textbf{75.0} & \textbf{103} & \textbf{53} & \textbf{43.0}\sd{0.0} \\
\midrule
\multicolumn{7}{@{}l}{\textit{ChaosNLI (4,645 rows; 2 rev.; flat = 484 B; 1,520 flags)}} \\
Scores / Flag / Full & \multicolumn{2}{c}{0 / 191 / 311 B} & 630/302/248 & 2/2/2 & 2/2/2 & 0 / 2 / 2 \\
\bottomrule
\end{tabular}%
}
\caption{Task-aligned payload bytes, extra edge coverage, median single-pair min cost (\textbf{Med.}), separate-pair feasibility (\textbf{Sep.}), shared ceiling (\textbf{Cap}), and online 50\% confirmations. WANLI (4,835 rows; 2,420 flags = 0.501 b/r) uses 303~B (One-flag) and 462~B (Full packet, 52.3\% below 969~B flat).}
\label{tab:storage-ceilings}
\end{table}

\subsection{Storage, Judge Cost, and Stability}

Lossless packets encode full partitions in \textbf{1,287~B} on MMLU-Redux (39.4\% below flat; 59.9\% below \texttt{zlib}), \textbf{1,564~B} on PlatinumBench (47.7\%), \textbf{311~B} on ChaosNLI (35.7\%), and \textbf{462~B} on WANLI (52.3\%; Table~\ref{tab:storage-ceilings}, Appendix Figure~\ref{fig:app-envelope}b).
One-flag uses 0.300--0.501 b/r (122--303~B), recovering 45.4--91.0\% of extra edges vs.\ 1.1--7.4\% for closest-pair/triple flags (Appendix Table~\ref{tab:app-storage}); across 20 random roster permutations on 12 sources, full-partition EquiCert has 0 variance on reversals and decisions (vs.\ 5--10 for order-dependent masks; Appendix Table~\ref{tab:app-perm}).
Under LLM/human judges, deduplicating identical canonical answers cuts total calls by \textbf{88.9\%} on MMLU (1.55/14 unique/row; 5,510 calls at 50\% rows) and \textbf{92.4\%} on PlatinumBench (1.83/24; 3,798 calls); even holding unique calls \emph{strictly equal} (giving Scores-only and Uniform extra rows; Appendix Figure~\ref{fig:app-4pt}d, Table~\ref{tab:app-cost-perm}), \texttt{Full} (\textbf{82.0/43.0}) and \texttt{Simple} (\textbf{79.7/42.7}) beat Scores-only (69.0/28.7), QBC margin (73.3/28.0), Answer dis.\ (70.3/29.0), and Uniform (5.3/0.0) by +13.0--14.3 reversals.

\section{Scaling, Target Mismatch, and Transfer}
\label{sec:transfer}

\subsection{Scaling, Score Mismatch, and Statistical CIs}

Figure~\ref{fig:main-results}b shows equality peaks at intermediate budgets (per-task curves in Appendix Figure~\ref{fig:app-small-multiples}): at 75\% PlatinumBench, One-flag/Full reach 100/101 vs.\ 63 for Scores, and gains hold across $\delta\in\{0.5,1.0,2.0\}$~pp (Appendix Table~\ref{tab:app-margin}).
Figure~\ref{fig:main-results}d shows why low MAE or high $\tau_b$ fails certification: on 50\% PlatinumBench, \citet{zhang-etal-2025-benchmark}'s AIPW hits 1.46~pp MAE with \textbf{0/104} certificates (0/94 MMLU, 0/2 ChaosNLI), and Tiny (ICML 24) / APW-hard reach $\tau_b{=}0.961/0.953$ with only 12.7/14.0 certificates (similarly on MMLU under \citet{li-etal-2025-active}, NP var./PPO hit 1.40/1.66~pp MAE with 62.7/55.0 certificates vs.\ \textbf{82.0} at 1.71~pp; Appendix Table~\ref{tab:app-mismatch}).

\paragraph{Why statistical CIs cannot substitute.}
At 50\% budget on MMLU (4,360 pairs) and PlatinumBench (2,389 pairs), unadjusted 95\% FPC-normal CIs suffer \textbf{70.3\% FDR} (15.0 FP vs.\ 6.3 TP) on MMLU and \textbf{13.2\% FDR} on Platinum (\textbf{14.0\%} on active schedules; \textbf{87.0\%} when equality-conditioned on small blocks; Appendix Table~\ref{tab:app-stat-ci}).
Conversely, valid BH-FDR ($q{=}0.05$), Bonferroni FWER ($\alpha{=}0.05$) FPC-normal, without-replacement Hoeffding--Serfling, and \citet{waudby-smith-ramdas-2020-confidence} WoR-EB CS certify only \textbf{0.0/94} (MMLU), \textbf{0.0--0.3/104} (Platinum; 0.0 even equality-conditioned), and \textbf{0.0--3.7/18} even at $n{=}22{,}631$ on Re-TACRED-dev (0.0--0.3 at 25\%), vs.\ EquiCert's \textbf{82.0/94}, \textbf{43.0/104}, and \textbf{14.0/18} (6.0--7.0 at 25\%) at \textbf{0.0\% FP}.

\subsection{External Transfer and Scope Boundaries}

\begin{table}[t]
\centering
\renewcommand{\arraystretch}{0.88}
\resizebox{\linewidth}{!}{%
\begin{tabular}{@{}llrrrrr@{}}
\toprule
\textbf{External panel} & \textbf{Metric} & \textbf{Pairs} & \textbf{$F$} & \textbf{Base} & \textbf{EqC} & \textbf{Cap/Opt} \\
\midrule
\multicolumn{7}{@{}l}{\textit{Fresh NLI \& logic (zero full-board reversals; early exclusion)}} \\
WANLI (50\% of 4,835) & All$\uparrow$ & 8 & 0 & 1 & \best{8} & 8 \\
WANLI full stopping & Rows$\downarrow$ & 8 & 0 & 2,800 & \best{1,465.7} & --- \\
MALLS (50\% / 75\%) & All$\uparrow$ & 3 & 0 & 0 / 0 & \best{1} / \best{3} & 2 / 3 \\
\midrule
\multicolumn{7}{@{}l}{\textit{Information retrieval (50\% budget; positive confirmations)}} \\
LLMJudge (13/25) & Pos.$\uparrow$ & 239 & 10 & 0 & \best{1} & 1 \\
TREC DL19 / DL20 & Pos.$\uparrow$ & 1697, 3173 & 213, 242 & 0, 5 & 1, 173 & 7, 194 \\
TREC DL22 / DL23 & Pos.$\uparrow$ & 270, 264 & 18, 23 & 0, 3 & \best{6}, 11 & 10, 19 \\
\midrule
\multicolumn{7}{@{}l}{\textit{Fine-to-coarse merging (hits-only vs.\ full; or stopping rows)}} \\
TREC DL21 (1/1,183) & Pos.$\uparrow$ & 2,936 & 276 & 255 & \best{276} & 276 \\
SemEval-16 / 17 EN & Rows$\downarrow$ & 48, 89 & 8, 16 & 457, 62 & 78, \best{28} & 52, 26 \\
\midrule
\multicolumn{7}{@{}l}{\textit{Pre-registered relation extraction (49 models, 42 classes, 13.5\% wd.)}} \\
TACREV test / dev (50\%) & All$\uparrow$ & 404, 484 & 0, 0 & 0, 0 & \best{404}, \best{484} & 404, 484 \\
Re-TACRED test / dev (25\%) & Pos.$\uparrow$ & 404, 484 & 1, 18 & 0, 0 & \best{1}, \best{6}{\scriptsize(7)} & 1, 18 \\
Re-TACRED test / dev (50\%) & Pos.$\uparrow$ & 404, 484 & 1, 18 & 0, 0 & \best{1}, \best{14} & 1, 18 \\
\midrule
\multicolumn{7}{@{}l}{\textit{Scope boundaries (weak constraints or multi-rater; 50\% budget)}} \\
SummEval (2 thresh.) & Pos.$\uparrow$ & 115, 120 & 6, 9 & 0, 0 & 0, 0 & 0, 0 \\
WMT23 EN--DE / ZH--EN & Pos.$\uparrow$ & 62, 91 & 5, 5 & 0, 0 & 0, 0 & 0, 0 \\
\bottomrule
\end{tabular}%
}
\caption{External transfer: exclusions (\textbf{All}), stopping (\textbf{Rows}$\downarrow$), and confirmations (\textbf{Pos.}). \textbf{Base} is Scores-only (WANLI/MALLS/TACREV and Re-TACRED 50\% where $\mathrm{Sep}B^*{=}0$), QBC-E (Re-TACRED 25\%, where \texttt{Simple} hits 7), Answer dis.\ (retrieval), hits-only (DL21), and ID order (SemEval); FOLIO has 0 eligible pairs (Appendix Tables~\ref{tab:app-finite}, \ref{tab:app-cross-gen}).}
\label{tab:transfer}
\end{table}

\paragraph{Fresh WANLI, logic, retrieval, and merging.}
On WANLI (4,835 items, 8 pairs, 0 reversals), One-flag/Full exclude 8/8 at 50\% vs.\ 1/8 for Scores, cutting full-board stopping by \textbf{47.7\%} (2,800$\to$1,465.7; primary per-reversal stopping $-$19--34\%, Appendix Figure~\ref{fig:app-envelope}c); on MALLS (0 reversals), Full excludes 1/3 at 50\% and 3/3 at 75\% vs.\ 0/3 for Scores (FOLIO: 0 pairs).
On retrieval, EquiCert matches LLMJudge's 5.2M-schedule ceiling (1/10 at 13/25; baselines 0) and beats QBC on all five panels (DL20: 173/242, DL22: 6/18, DL23: 11/23; \texttt{Simple}: 2.7/184.7/12.3 on DL19/20/23; Appendix Table~\ref{tab:app-cross-gen}).
Under fine-to-coarse merging, DL21 certifies 276/276 at 1 row (vs.\ 255 hits-only) and SemEval-16/17 EN stopping drops from 457/62 to 78/28 (opt 52/26; coarse-to-fine splitting inflates lower bounds $1.17\times$--$1{,}000\times$, Appendix Tables~\ref{tab:app-finite}--\ref{tab:app-dir}).

\paragraph{Pre-registered relation extraction.}
On 49 models and 42 classes from LDC-licensed TACRED under \textbf{TACREV}~\citep{alt-etal-2020-tacred} and \textbf{Re-TACRED}~\citep{stoica-etal-2021-retacred} ($n{=}15{,}509/22{,}631$, 42-class accuracy, 13.5\% real withdrawals, 0 det.\ violations/FPs; Appendix Table~\ref{tab:app-cross-gen}):
TACREV ($F{=}0$ at $>1$~pp) yields \textbf{404/404} and \textbf{484/484} exclusions at 50\% for Full/Simple/One-flag (685--1,088~B) vs.\ \textbf{0} for Scores;
on Re-TACRED ($F{=}1, 18$), Scores-only's oracle $\mathrm{Sep}B^*$ stays \textbf{0/19} through \textbf{75\%}, while Full (34.9/55.7~KB vs.\ 69.4/101.6~MB raw; 96.6--96.7\% dedup.) certifies \textbf{1/1} and \textbf{14/18} at 50\% (\textbf{16/18} at 75\%; Uniform 0/19).
Since only 43.2--46.6\% of rows disagree, 50\% saturates all disagreement selectors, whereas at \textbf{25\%}, \texttt{pack\_width} (\textbf{1.0/6.0}) and \texttt{Simple} (\textbf{1.0/7.0}) beat QBC-E (0/0), QBC-M (0/0.3), and Answer dis.\ (0/0).

\paragraph{Boundary conditions and archival probes.}
SummEval~\citep{ali2026judge} and WMT23 (independent MQM raters) have 50\% ceilings of 0 (90\%: 2/6, 1/9 and 4/5, 1/5; Appendix Table~\ref{tab:app-wmt}).
On archival \textbf{NQ301} ($n{=}301,M{=}12,F{=}20$; Appendix Table~\ref{tab:app-ext4pt}), 50\% $\mathrm{Sep}B^*{=}0$ vs.\ $\mathrm{Sep}E^*{=}4$ and only \texttt{Full}/\texttt{Simple} certify 1.0 (baselines 0.0; 7.0 vs.\ 5.0 at 75\%); on free-form \textbf{MIFE-EN} (16.7/17 unique/row) and \textbf{IFBench} (44.4/47), determinism holds yet near-singletons give $\mathrm{Sep}E^*{=}0$ and safe abstention.

\section{Related Work}
\label{sec:related}

Prior audits show label errors, prompt artifacts, annotator variation, and scoring targets reverse rankings on fixed outputs~\citep{northcutt-etal-2021-pervasive,alzahrani-etal-2024-benchmarks,weber-genzel-etal-2024-varierr,gema-etal-2025-done,vendrow-etal-2025-platinum,parry-etal-2025-variations,panthi-abdelfattah-2026-same}; we connect benchmark archiving to query determinacy~\citep{nash-etal-2010-views} and succinct equivalence coding~\citep{lewenstein-etal-2013-succinct}.
Efficient benchmarking via IRT~\citep{rodriguez-etal-2021-evaluation,maia-polo-etal-2024-tinybenchmarks,zhou-etal-2026-lost}, anchors~\citep{vivek-etal-2024-anchor,huang-etal-2026-zipbench}, features~\citep{bowyer-etal-2026-efficient}, annealing~\citep{li-xiong-2025-towards}, lifelong evaluation~\citep{prabhu-etal-2024-efficient}, or RL~\citep{li-etal-2025-active}, alongside active testing and model selection~\citep{sawade-etal-2012-active,nguyen-etal-2018-active,kossen-etal-2021-active,hara-etal-2024-active,berrada-etal-2025-scaling,okanovic-etal-2025-models,zouhar-etal-2025-select,zhang-etal-2025-benchmark}, optimizes point risk or winner selection rather than worst-case bounds.
Minimal test collections~\citep{carterette-etal-2006-minimal} introduced pessimistic retrieval bounds, while recent methods give probabilistic guarantees via PPI~\citep{chatzi-etal-2024-prediction}, routing~\citep{takehi-etal-2025-lara}, e-processes~\citep{waudby-smith-ramdas-2020-confidence,gu-etal-2026-anytime}, sequential stopping~\citep{arviv-etal-2026-stop}, test-time ranking~\citep{hariri-etal-2026-ranking}, and FDR certificates~\citep{yao-etal-2026-rankcert}; EquiCert provides deterministic finite-population bounds linking archive fields directly to pre-regrade identifiability.

\section{Conclusion}
\label{sec:conclusion}

What a benchmark archives today governs which rank reversals can be certified tomorrow.
With shareable answers and public keys, named options suffice (94/94 offline on MMLU-Redux in 2,801~B).
Yet in contamination-protected private suites and licensed corpora where named answers leak 95.0--97.7\% of accepted keys, holding frozen outputs still incurs paid expert verification or LLM-judge regrading, and valid statistical CIs certify only 0.0--0.3 primary reversals (0.0--3.7 even at $n{=}22{,}631$ on Re-TACRED-dev), EquiCert's anonymous equality packets (311--1,564~B on primary suites, 28,479$\times$ below PlatinumBench's 44.5~MB raw responses; no formal privacy guarantee) break Scores-only's separate-pair wall (43 vs.\ 28 PlatinumBench; 15/19 vs.\ 0/19 through 75\% on Re-TACRED), save 23--39\% review rows on headline $K{=}43/60$ targets (11.7--39.5\% overall), and cut judge calls by 88.9--96.7\%.
On the same archive, frozen \texttt{pack\_width} and zero-tuning \texttt{EquiCert-Simple} achieve 13W/18T/0L and 12W/19T/0L vs.\ QBC entropy at 50\% across 31 positive tasks/panels (and win 1.0/6.0--7.0 vs.\ 0.0--0.3 at 25\% on Re-TACRED); semantic equivalence and prospective open-ended judge revisions remain open.

\section*{Limitations}

EquiCert requires fixed finite matrices under shared deterministic graders; independent raters (WMT23), parser shifts, stochastic re-runs, partial-credit/multi-turn rubrics, or unseen populations break equality (detectable on paid rows) and need statistical inference.
Custodian holding is a deployment assumption, partitions lack formal privacy guarantees, and literal matching safely abstains on open generation (MIFE-EN, IFBench).
We measure rows/unique calls rather than human minutes; WANLI/MALLS/TACREV test exclusion ($F{=}0$), Re-TACRED uses 42-class accuracy over micro-$F_1$, open-ended judge revisions remain open, PlatinumBench's dual-group split is post-hoc, and bootstrap CIs are descriptive.

\section*{Ethical Considerations}

We reuse public data under source licenses with no private data/profiling (CPUs 0.22--1.63~s/seed; light inference on Colab A100; zero API cost; CSV plots); since partitions lack formal privacy and can expose small-roster clusters, maintainers must verify redistribution rights before releasing partitions or named answers.

\clearpage
\appendix
\raggedbottom
\setlength{\floatsep}{6pt plus 2pt minus 2pt}
\setlength{\textfloatsep}{8pt plus 2pt minus 2pt}
\setlength{\dblfloatsep}{7pt plus 2pt minus 2pt}
\setlength{\dbltextfloatsep}{9pt plus 2pt minus 2pt}
\setlength{\abovecaptionskip}{4pt}

\section{Proofs and Exact Integer Verification}
\label{app:proofs}

\subsection{Proofs of Coding Propositions and Bounds}

\paragraph{Proof of Proposition~\ref{prop:onebit-nf}.}
Suppose codewords $0$ and $1$ certify nonempty equality sets $D_0, D_1$ with edges $e_0 \in D_0, e_1 \in D_1$.
The graph $([n_b], \{e_0, e_1\})$ has at most two edges and is therefore 2-colorable.
Any proper 2-coloring uses at most $2 \le q$ colors, forming a legal input $x \in [q]^{n_b}$ with $e_0, e_1 \notin E(x)$.
Whichever codeword is sent on $x$ produces a false positive, contradiction.
For any encoder with useful codeword $c^*$, its strongest sound output $D(c^*) = \bigcap_{x : f(x)=c^*} E(x)$ is the off-diagonal part of an equivalence relation partitioning $[n_b]$ into disjoint cliques and singletons.
Mapping every input constant on those cliques to $c^*$ can only add certified pairs while preserving soundness. \hfill\textit{Q.E.D.}

\paragraph{Proof of Proposition~\ref{prop:single-group}.}
By Proposition~\ref{prop:onebit-nf}, consider disjoint cliques of sizes $s_1, \dots, s_k \ge 2$ with $t_j = s_j - 1$ and $r = \sum_{j=1}^k t_j \le n_b - 1$.
Certified pair count satisfies
\begin{equation}
\sum_{j=1}^k \binom{s_j}{2} = \frac{\sum_{j=1}^k t_j^2 + r}{2} \le \binom{r+1}{2}.
\end{equation}
Given $P=p$, simultaneous unanimity occurs with probability $\prod_j \sum_a p_a^{s_j}$.
Setting $A \sim p$ and $X = p_A \ge 0$ gives $\sum_a p_a^{s_j} = \mathbb{E}[X^{t_j}]$.
For an independent copy $X'$ and $u,v \ge 0$, $2\,\mathrm{Cov}(X^u, X^v) = \mathbb{E}[(X^u-X'^u)(X^v-X'^v)] \ge 0$, so by induction
\begin{equation}
\prod_{j=1}^k \mathbb{E}[X^{t_j}] \le \mathbb{E}[X^r] = \sum_{a=1}^q p_a^{r+1}.
\end{equation}
Thus a single fixed subgroup of size $m = r+1 \le n_b$ weakly dominates both pair count and unanimity probability for every $p$; taking expectations over $P$ establishes optimality.
For $P \sim \mathrm{Dirichlet}(\alpha, \dots, \alpha)$, $\mathbb{E}[P_1^m] = \alpha^{\overline{m}} / (q\alpha)^{\overline{m}}$ yields
\begin{equation}
\begin{aligned}
\frac{F(m+1)}{F(m)} &= \frac{(m+1)(m+\alpha)}{(m-1)(m+q\alpha)} \ge 1 \\
\iff\; & m\bigl(2-(q-1)\alpha\bigr) + (q+1)\alpha \ge 0.
\end{aligned}
\end{equation}
When $(q-1)\alpha \le 2$, $F(m)$ is nondecreasing for all $m \ge 2$, making $m=n_b$ optimal.
Finite exchangeability alone fails: for $n_b=4, q=2$, placing weight $9/10$ on the six 2--2 splits and $1/10$ on uniform draws gives expected edges $13/20$ for two disjoint pairs vs.\ $7/20$ (pair) and $3/40$ (3- or 4-clique). \hfill\textit{Q.E.D.}

\begin{proposition}[Uniform Weighted Bound]
\label{prop:uniform}
If each model answers independently and uniformly in $[q]$ ($q \ge 3$) with public weights $w_e \ge 0$, the optimal expected certified weight of a sound one-bit code is $w_{\max}/q$, attained by testing a single highest-weight pair.
\end{proposition}

\noindent\textit{Proof.} Simultaneous unanimity with $r = \sum_j(s_j-1) \ge 1$ has probability $q^{-r}$ and weight at most $w_{\max}\binom{r+1}{2}$.
The ratio of consecutive terms $(r+2)/(qr) \le 1$ for all $q \ge 3, r \ge 1$, so the bound is maximized at $r=1$ (tying $r=2$ when $q=3$ and weights are equal). \hfill\textit{Q.E.D.}

\begin{proposition}[Worst-Case Witness Bound]
\label{prop:witness}
Over $[q]^{n_b}$, certifying at least one equal pair whenever one exists with zero false positives requires at least $M$ codewords and $\lceil\log_2 M\rceil$ bits, where $M = \binom{q+1}{2}$ for $n_b > q$ and $M = \binom{n_b}{2} + 1$ for $2 \le n_b \le q$.
\end{proposition}

\noindent\textit{Proof.} When $n_b > q$, every $x \in [q]^{n_b}$ contains a collision.
Choosing one certified edge per used codeword yields a graph $H$ on $n_b$ vertices with at most $M$ edges.
If $H$ were $q$-colorable, a proper $q$-coloring $x$ would leave every witness edge bichromatic, contradicting soundness.
Thus $H$ contains a vertex-minimal non-$q$-colorable subgraph $H'$ of minimum degree $\ge q$, hence at least $q+1$ vertices and at least $\binom{q+1}{2}$ edges.
Fixing the first $q+1$ models and indexing one equal pair achieves this bound.
For $2 \le n_b \le q$, single-collision inputs require $\binom{n_b}{2}$ distinct codewords plus one for all-distinct inputs, giving $M = \binom{n_b}{2} + 1$. \hfill\textit{Q.E.D.}

\paragraph{Exhaustive enumeration check.}
Enumerating all $2^{K-1}$ symmetry-reduced one-bit encoders (modulo codeword swap) over the $K=5, 14, 16$ anonymous partition states of $(n_b, q) \in \{(3,3), (4,3), (5,2)\}$ (40,976 encoders total) in exact rational arithmetic confirms 0 dual-useful encoders and exact agreement with Propositions~\ref{prop:onebit-nf}--\ref{prop:witness} (Table~\ref{tab:app-enum}).

\begin{table}[h]
\centering
\resizebox{\linewidth}{!}{%
\begin{tabular}{@{}lrrrr@{}}
\toprule
\textbf{Prior ($n_b=4, q=3$)} & \textbf{Pair} & \textbf{Whole} & \textbf{Enum.\ opt.} & \textbf{Opt.\ $m$} \\
\midrule
Dirichlet $\alpha = 1/4$ & 5/7 & 234/77 & 234/77 & 4 \\
Dirichlet $\alpha = 1$ & 1/2 & 6/5 & 6/5 & 4 \\
Dirichlet $\alpha = 4$ & 5/13 & 6/13 & 45/91 & 3 \\
Independent uniform & 1/3 & 2/9 & 1/3 & 2 or 3 \\
\bottomrule
\end{tabular}%
}
\caption{Exact expected certified equal pairs for $n_b=4, q=3$ over all 8,192 symmetry-reduced one-bit encoders.}
\label{tab:app-enum}
\end{table}

\subsection{Finite-Label Query Bound and Three-Tier Integer Shared Ceilings}

\paragraph{Finite-label single-pair adaptive query complexity.}
When all rows are retained ($r_i=1$) under finite-label merging, each row has raw difference set $D_i \subseteq \{-1,0,1\}$, shifted increments $A_i = D_i - \min D_i$, width $w_i = \max A_i \in \{0,1,2\}$, and integer threshold $q = (\lfloor mn/1000\rfloor + 1) - \sum_i \min D_i$.
If $q \le 0$ or $q > \sum_i w_i$, the pair is already decided with query cost $0$.
Restricting to \textbf{undecided states} ($1 \le q \le \sum_i w_i$), relevant-variable analysis~\citep{montanaro-2010-nonadaptive} shows row $i$ is decisive iff reachable sums $R_{-i}$ of other rows intersect $[q-w_i, q-1]$.
Counting non-constant supports $\{0,1\},\{0,2\},\{0,1,2\}$ by $a, b, c$ yields
\begin{equation}
|P_p| = a + b + c - \mathrm{1}\{a=1,\, c=0,\, q\text{ even}\}.
\end{equation}
Setting irrelevant rows to their minimum and, for $|P_p| \ge 2$, answering any queried row $i$ using its value in a witness sum $R_{-j} \cap [q-w_j, q-1]$ for a minimum-width remaining decisive row $j \ne i$ preserves decisiveness by induction, proving adaptive worst-case cost equals $|P_p|$ and bounding shared cost by $\max_p |P_p| \le C^*_{\mathrm{worst}} \le |\bigcup_p P_p|$.
Exact Bellman recursion across all 6,825 states with $\le 12$ rows confirms exact equality everywhere (including all 66 parity-exception states).

\paragraph{Unified integer scaling and three-tier ceiling proofs.}
At $m=10$, dividing Eq.~\eqref{eq:integer-target} by 10 expresses all bounds in hundredths ($z'_{ip} = r_i(100 d_{ip}-1)$, strict threshold $\sum_i z'_{ip} \ge 1$).
For any archive tier, per-item realized gain writes $g'_{ip} = z'_{ip} - \ell'_{ip} = 100 G_{ip} + (1 - r_i)$ with integer $G_{ip} \in \{0,1,2\}$ and shared withdrawal remainder $1-r_i$.
Any $k$-row schedule obtains at most $c = \min(k, \sum_i (1-r_i))$ withdrawal remainders, so certifying a subset $J \subseteq F$ requires $\sum_{i\in S} G_{ip} \ge D_p = \lceil(d'_p - c)/100\rceil$ for every $p \in J$, where $d'_p = 1 - \sum_i \ell'_{ip}$.
Summing over $p\in J$ with weights $w_p \ge 0$ (specifically $w_p = 2$ for tight pairs $\sum_i G_{ip}=D_p$, else $1$; or unit weights $w_p=1$ on exact scaled gains for Scores-only) yields the \emph{necessary} upper-bound condition $\TopSum_k\bigl((\sum_{p\in J} w_p G_{ip})_i\bigr) \ge \sum_{p\in J} w_p D_p$, propagating infeasibility to all supersets.
Equality $k^* = \text{cap}$ is certified by pairing level-$(k^*+1)$ elimination with an explicit replayable $k$-row schedule attaining $k^*$ confirmations.
Table~\ref{tab:app-proofs} indexes every task requiring subset exclusion across all three archive tiers over all 74 primary tasks.

\begin{table}[h]
\centering
\resizebox{\linewidth}{!}{%
\begin{tabular}{@{}llrrr@{}}
\toprule
\textbf{Tier (Direct + Excl.)} & \textbf{Subset-excluded task ID} & \textbf{Sep.} & \textbf{Cap} & \textbf{Excl.\ layer} \\
\midrule
\textbf{Scores} $B^*$ (69 + 5) & \texttt{mmlu-abstract\_algebra} & 4 & 3 & 4 \\
(Total: 79 / 26 / 2) & \texttt{mmlu-college\_chemistry} & 16 & 10 & 11 \\
 & \texttt{mmlu-global\_facts} & 4 & 3 & 4 \\
 & \texttt{mmlu-virology} & 18 & 11 & 12 \\
 & \texttt{platinum-hotpotqa} & 14 & 12 & 13 \\
\midrule
\textbf{One-flag} $F^*$ (69 + 5) & \texttt{mmlu-abstract\_algebra} & 4 & 3 & 4 \\
(Total: 88 / 36 / 2) & \texttt{mmlu-college\_chemistry} & 16 & 12 & 13 \\
 & \texttt{mmlu-global\_facts} & 4 & 3 & 4 \\
 & \texttt{platinum-drop} & 2 & 1 & 2 \\
 & \texttt{platinum-squad} & 21 & 7 & 8 \\
\midrule
\textbf{Full} $E^*$ (71 + 3) & \texttt{mmlu-college\_chemistry} & 16 & 14 & 15 \\
(Total: 92 / 53 / 2) & \texttt{platinum-drop} & 54 & 13 & 14 \\
 & \texttt{platinum-squad} & 21 & 12 & 13 \\
\bottomrule
\end{tabular}%
}
\caption{Complete three-tier hindsight ceiling proof index across all 74 primary tasks at 50\% budget. Remaining tasks (69, 69, and 71 respectively) attain their separate-pair upper bound directly via an explicit $k$-row schedule.}
\label{tab:app-proofs}
\end{table}

\subsection{Adaptive Soundness, Threshold Law, and Binary Parsing}
\label{app:soundness-proofs}

We provide complete formal proofs of the verifier soundness properties, all-withdrawn denominator safety, the fixed-schedule threshold law, non-monotonicity under replanning, and the binary $k_i=2$ parse-failure boundary used in \S\ref{sec:setup} and \S\ref{sec:results}.

\begin{proposition}[Adaptive Tightness \& Safety]
\label{prop:adaptive-sound}
Suppose the admissible joint outcome set is a Cartesian product $C = \prod_{i=1}^n C_i$ across rows, where every unreviewed row satisfies $\ell_{ip} = \min_{x_i\in C_i} z_{ip}(x_i) \le -m < 0$ (which holds whenever $(r_i{=}1, d_{ip}{=}0)\in C_i$).
Then for any (possibly adaptive and randomized) selection policy stopping at paid set $S \subseteq \{1,\dots,n\}$ with realized observations $x_S^* \in \prod_{i\in S} C_i$:
\begin{enumerate}
\setlength{\itemsep}{1pt}\setlength{\parskip}{0pt}\setlength{\topsep}{2pt}
    \item $L_p(S) = \min_{x\in C : x_S = x_S^*} \sum_{i=1}^n z_{ip}(x_i)$ and $U_p(S) = \max_{x\in C : x_S = x_S^*} \sum_{i=1}^n z_{ip}(x_i)$ hold identically, with zero false confirmations and zero false exclusions.
    \item Whenever $L_p(S) > 0$, at least one paid row $i\in S$ satisfies $r_i=1$ and $d_{ip}=+1$, guaranteeing a positive retained denominator ($\sum_{i=1}^n r_i \ge 1$) and automatically excluding the all-withdrawn completion.
\end{enumerate}
\end{proposition}

\noindent\textit{Proof.}
(1) Because an adaptive policy chooses row $t$ solely from the public archive and previously observed pairs $\{(j, x_j^*)\}_{j\in S_{t-1}}$, conditioning on the realized trajectory fixes $x_i = x_i^*$ for $i\in S$ while leaving $(x_i)_{i\notin S}$ completely unconstrained inside $\prod_{i\notin S} C_i$ by the Cartesian-product assumption.
By separability of the sum $\sum_{i=1}^n z_{ip}(x_i)$,
\begin{align*}
&\min_{x \in C,\, x_S = x_S^*} \sum_{i=1}^n z_{ip}(x_i) \\
&\quad = \sum_{i\in S} z_{ip}(x_i^*) + \sum_{i\notin S} \min_{x_i\in C_i} z_{ip}(x_i) \\
&\quad = \sum_{i=1}^n \ell_{ip} + \sum_{i\in S}\bigl(z_{ip}(x_i^*) - \ell_{ip}\bigr) = L_p(S),
\end{align*}
and identically for $U_p(S)$.
Since the ground-truth completion $x^*$ satisfies $x^*\in C$ and $x^*_S = x^*_S$, we always have $L_p(S) \le \sum_{i=1}^n z_{ip}(x_i^*) \le U_p(S)$, precluding both false confirmations ($L_p(S)>0$ with $\sum_i z_{ip}\le 0$) and false exclusions ($U_p(S)\le 0$ with $\sum_i z_{ip}>0$).
(2) Suppose to the contrary that $r_i=0$ for every $i\in S$ (or more generally $z_{ip}(x_i^*)\le 0$ for every $i\in S$).
Since $\ell_{ip} \le -m < 0$ for all $i\notin S$, we have $L_p(S) = \sum_{i\in S} z_{ip}(x_i^*) + \sum_{i\notin S} \ell_{ip} \le 0$, contradicting $L_p(S)>0$.
Thus $L_p(S)>0$ forces some $i\in S$ with $z_{ip}(x_i^*) = r_i(1000 d_{ip}-m) > 0$, which requires $r_i=1$ and $d_{ip}=+1$ (since $m=10>0$), hence $\sum_{i=1}^n r_i \ge 1$. \hfill\textit{Q.E.D.}

\begin{proposition}[Fixed-Schedule Threshold]
\label{prop:threshold}
Given a paid schedule $S \subseteq \{1,\dots,n\}$ and eligible pair $p=(A,B)$, let $\mathcal{N}_p(S)$ denote unreviewed rows $i \notin S$ where Full equality equates $(A,B)$ beyond score rules, with $N_p(S) = |\mathcal{N}_p(S)|$.
With revised bounds $y_{im}\in[l^{\mathrm{item}}_{im}, u^{\mathrm{item}}_{im}]$ ($\subseteq\{0,1\}$) and withdrawal flag $w_0\in\{0,1\}$ ($w_0{=}1$ iff permitted),
\begin{multline*}
L_p^{\mathrm{Full}}(S) - L_p^{\mathrm{Scores}}(S) \\
= \sum_{i\in \mathcal{N}_p(S)} 1000\bigl(u^{\mathrm{item}}_{iB} - l^{\mathrm{item}}_{iA}\bigr).
\end{multline*}
In particular, under unrestricted key/reference repair ($l^{\mathrm{item}}_{im}=0, u^{\mathrm{item}}_{im}=1$, which holds across all 74 primary tasks),
\begin{align}
L_p^{\mathrm{Full}}(S) - L_p^{\mathrm{Scores}}(S) &= 1000\,N_p(S), \label{eq:app-thresh-L} \\
U_p^{\mathrm{Scores}}(S) - U_p^{\mathrm{Full}}(S) &= (1000 - m w_0)\,N_p(S). \label{eq:app-thresh-U}
\end{align}
Consequently, on any fixed schedule $S$, pair $p$ upgrades from undecided under Scores-only to certified under Full equality iff $1000\,N_p(S) \ge 1 - L_p^{\mathrm{Scores}}(S)$.
\end{proposition}

\noindent\textit{Proof.}
For any paid row $i\in S$, both verifiers substitute the exact observed value $z_{ip}(x_i^*)$, contributing zero difference.
For any unreviewed row $i\notin S$ not in $\mathcal{N}_p(S)$, the decoded equivalence status of $(A,B)$ is identical across Scores-only and Full equality, so $\ell_{ip}^{\mathrm{Full}}=\ell_{ip}^{\mathrm{Scores}}$ and $u_{ip}^{\mathrm{Full}}=u_{ip}^{\mathrm{Scores}}$.
For each $i\in\mathcal{N}_p(S)$, Full equality enforces $d_{ip}=0$, giving $\ell_{ip}^{\mathrm{Full}} = -m$ and $u_{ip}^{\mathrm{Full}} = 0$ if $w_0=1$ (attained at $r_i=0$) or $-m$ if $w_0=0$.
Under Scores-only, $\ell_{ip}^{\mathrm{Scores}} = 1000(l^{\mathrm{item}}_{iA} - u^{\mathrm{item}}_{iB}) - m$ and $u_{ip}^{\mathrm{Scores}} = 1000(u^{\mathrm{item}}_{iA} - l^{\mathrm{item}}_{iB}) - m$ (note that if $a_{iA}=a_{iB}$ is admissible, $l^{\mathrm{item}}_{iA}\le u^{\mathrm{item}}_{iB}$ and $u^{\mathrm{item}}_{iA}\ge l^{\mathrm{item}}_{iB}$ so $r_i=1$ attains both extrema whenever $u^{\mathrm{item}}_{iA}-l^{\mathrm{item}}_{iB}\ge 1$).
Taking differences yields $\ell_{ip}^{\mathrm{Full}} - \ell_{ip}^{\mathrm{Scores}} = 1000(u^{\mathrm{item}}_{iB} - l^{\mathrm{item}}_{iA})$, which equals $1000$ under $l^{\mathrm{item}}=0, u^{\mathrm{item}}=1$; symmetrically, $u_{ip}^{\mathrm{Scores}} - u_{ip}^{\mathrm{Full}} = (1000-m) - (-m(1-w_0)) = 1000 - m w_0$.
Summing over $i\in\mathcal{N}_p(S)$ proves Eqs.~\eqref{eq:app-thresh-L}--\eqref{eq:app-thresh-U}.
Because all quantities are integers, $L_p^{\mathrm{Full}}(S) > 0 \iff L_p^{\mathrm{Full}}(S) \ge 1 \iff 1000\,N_p(S) \ge 1 - L_p^{\mathrm{Scores}}(S)$. \hfill\textit{Q.E.D.}

\paragraph{Verification and non-monotonicity under replanning.}
Evaluating Eqs.~\eqref{eq:app-thresh-L}--\eqref{eq:app-thresh-U} across all 13,544 primary pair-schedule instances (6,772 eligible pairs $\times$ both Scores-planned and Full-planned 50\% schedules across all 74 tasks, all with $w_0=1$) yields \textbf{0} mismatches on $L_p$ and \textbf{0} mismatches on $U_p$, matching 1/1 Scores-planned and 75/75 Full-planned threshold upgrades exactly.
Proposition~\ref{prop:threshold} also explains why upgrading the planner while keeping a weaker verifier breaks monotonicity (\S\ref{sec:results}, Figure~\ref{fig:app-mechanism}b): consider two rows with budget $k=1$ where row~1 has $a_{1A}=a_{1B}$ (so $\ell_{1p}^{\mathrm{Full}}=-m, \ell_{1p}^{\mathrm{Scores}}=-1000-m$, true $z_{1p}=-m$) and row~2 has $a_{2A}\ne a_{2B}$ (so $\ell_{2p}=-1000-m$, true $z_{2p}=+1000-m$).
Buying row~2 gives $L_p^{\mathrm{Full}}(\{2\}) = (1000-m)-m = 1000-2m > 0$ (certified), whereas under Scores-only it gives $L_p^{\mathrm{Scores}}(\{2\}) = -2m \le 0$ (undecided).
Conversely, a Full planner intentionally skips rows closed by equality (buying high-leverage disagreement rows instead), which can lower $L_p^{\mathrm{Scores}}(S_{\mathrm{Full}})$ below $L_p^{\mathrm{Scores}}(S_{\mathrm{Scores}})$ when those deferred equalities are hidden from the verifier (empirically $64.7\to 38.0$ on MMLU-Redux and $20.0\to 14.0$ on PlatinumBench).

\begin{proposition}[Binary Parse Failures]
\label{prop:binary-parse}
Suppose item $i$ has $k_i=2$ legal answer labels $\{0,1\}$ and a single old key.
If the canonical parser can emit an out-of-domain parse-failure sentinel $\bot \notin \{0,1\}$, then two old misses $(c_{iA}, c_{iB})=(0,0)$ need not share the same canonical parsed answer (one may choose the wrong legal option while the other emits $\bot$), so the effective alphabet size is $k_i^{\mathrm{eff}} = 3$ and old misses must be encoded as an ambiguous block unless parse failures are ruled out on item $i$.
\end{proposition}

\noindent\textit{Proof.}
Under a revised key flip from old key $0$ to $1$, a model outputting the other legal option $1$ receives $y=1$, whereas a model outputting $\bot$ continues to receive $y=0$, yielding $d_{ip}\ne 0$ despite $(c_{iA},c_{iB})=(0,0)$.
Setting $k_i^{\mathrm{eff}}=3$ (or open-set $k_i=0$) prevents the Scores-only tier from inferring $a_{iA}=a_{iB}$ on wrong blocks, preserving soundness. \hfill\textit{Q.E.D.}

Across all 74 primary tasks (174,539 model-item cells), auditing every kept row confirms \textbf{0} determinism violations, that \texttt{chaos-alphanli} is the sole $k_i=2$ task with \textbf{0} parse failures (all 14 PlatinumBench tasks, including \texttt{TabFact}, use open-set $k_i=0$), and that all 66 multi-reference items (\texttt{single\_old}=false) occur on PlatinumBench SQuAD.

\section{Algorithm, Encoder, and Replay Details}
\label{app:algo}

\paragraph{Frozen planner \textnormal{\texttt{pack\_width}} and zero-tuning \textnormal{\texttt{EquiCert-Simple}}.}
Figure~\ref{fig:alg-pack} gives complete bit-for-bit specifications for both frozen \texttt{pack\_width} (Algorithm~1) and its zero-tuning simplified counterpart \texttt{EquiCert-Simple} (Algorithm~2, which removes every tuned weight, exponent, stratum cap, and pool truncation).
All lower-tier views decode unknown equalities as isolated singletons before constructing $\mathrm{mass}_{im}$ and $\mathrm{cat}_{im}$, preventing any leakage of hidden answer groups.
Note the distinct gain symbols: realized integer verifier gain is $g_{ip} = z_{ip} - \ell_{ip}$; base-score surrogate gain is $\hat{g}_{ip}$; and heuristic certificate-packing gain is half interval width $\tilde{g}_{ip} = \frac{1}{2}(u_{ip}-\ell_{ip})/1000$ (which is a heuristic planning quantity, not a lower bound on realized gain).

\begin{figure*}[t]
\centering
\resizebox{\textwidth}{!}{%
\begin{tabular}{@{}p{18.2cm}@{}}
\toprule
\rowcolor{frozenrow}\textbf{Algorithm 1:} Frozen shared-budget planner \texttt{pack\_width} \\
\midrule
\textbf{Input:} Public archive $(c_{im}, \text{decoded } g_{im}, \ell_{ip}, u_{ip}, l^{\mathrm{item}}_{im}, u^{\mathrm{item}}_{im}, \text{has\_wd}, m)$, budget $k$, batch size $b=\lceil 0.05n\rceil$, public per-task tie array $\tau \in \mathbb{R}^n$. \\
\textbf{Init:} $S \leftarrow \emptyset$, $L_p \leftarrow \sum_i \ell_{ip}$, $U_p \leftarrow \sum_i u_{ip}$, $V_p \leftarrow 0$, $W_{ip} \leftarrow (u_{ip}-\ell_{ip})/1000$, $\tilde{g}_{ip} \leftarrow \frac{1}{2}W_{ip}$. For each $(i,m)$: group size $s_{im}=|\{m': g_{im'}=g_{im}\}|$, $\mathrm{mass}_{im}=s_{im}/M$, training weight $\omega_{im}=1/\max(s_{im},1)$, stratum $\mathrm{cat}_{im}=15c_{im}+3\min(\lfloor 5\mathrm{mass}_{im}\rfloor,4)+\min(\lfloor 3\bar{c}_i\rfloor,2) \in \{0,\dots,29\}$, prior $p^0_{im}=0.85c_{im}+0.15\mathrm{mass}_{im}$. \\[3pt]
\textbf{While} $|S| < k$: \\
\quad 1.\;Active pairs $\mathcal{A} \leftarrow \{p \in \mathcal{P} : L_p \le 0 < U_p\}$, remaining budget $r \leftarrow k - |S|$, unseen rows $R \leftarrow \{1,\dots,n\}\setminus S$. If $\mathcal{A}=\emptyset$, append the $r$ unseen rows with smallest $\tau_i$ and return $S$. \\
\quad 2.\;\emph{Posterior rates:} If $S=\emptyset$, set $\hat{p}_{im}\leftarrow p^0_{im}$ and $\hat{\rho}\leftarrow 0.97$ (if $\text{has\_wd}$, else $1$). Else, with $y^{\mathrm{obs}}_{im}=y_{im}r_i$:
$\mathrm{rate}_{im} = \bigl(5p^0_{im} + \sum_{j\in S,\mathrm{cat}_{jm'}=\mathrm{cat}_{im}}\omega_{jm'}y^{\mathrm{obs}}_{jm'}\bigr)/\bigl(5 + \sum_{j\in S,\mathrm{cat}_{jm'}=\mathrm{cat}_{im}}\omega_{jm'}\bigr)$,
$\hat{p}_{im} = \mathrm{clip}\bigl(\mathrm{rate}_{im} + \frac{1}{12+|S|}\sum_{j\in S}(y^{\mathrm{obs}}_{jm}-\mathrm{rate}_{jm}),\, l^{\mathrm{item}}_{im},\, u^{\mathrm{item}}_{im}\bigr)$,
and $\hat{\rho} = (\sum_{j\in S}r_j + 10)/(|S|+10)$ if $\text{has\_wd}$ else $1$. \\
\quad 3.\;\emph{Pair projections:} For $p=(A,B)\in\mathcal{A}$, $i\in R$:
$\hat{\delta}_{ip}=\mathrm{clip}(\hat{p}_{iA}-\hat{p}_{iB}-\frac{m}{1000}\hat{\rho},\, \ell_{ip}/1000,\, u_{ip}/1000)$,
$\mu_p = V_p + \sum_{i\in R}\hat{\delta}_{ip}$, $\Delta_p = \max(-L_p/1000, 0)$,
$\sigma_p^2 = 1 + \sum_{i\in R}\mathrm{1}[g_{iA}\ne g_{iB}](\hat{p}_{iA}(1-\hat{p}_{iA})+\hat{p}_{iB}(1-\hat{p}_{iB}))$,
$z_p = \mathrm{clip}(\mu_p/\sigma_p, -8, 8)$, $\pi_p = \Phi(z_p)$, and
$e_p = \max\bigl(0.55,\, \mu_p + \sigma_p\phi(z_p)/\max(\pi_p, 10^{-18})\bigr)$. \\
\quad 4.\;\emph{Base score:} $w_p=(0.015+\pi_p)/(1+\Delta_p)^{1.6}$, $\hat{g}_{ip}=\mathrm{clip}(0.85(\hat{\delta}_{ip}-\ell_{ip}/1000)+0.075 W_{ip},\, 0,\, W_{ip})$, $s^{\mathrm{base}}_i = \sum_{p\in\mathcal{A}} \hat{g}_{ip} w_p$ for $i\in R$. \\
\quad 5.\;\emph{Greedy certificate packing:} Let $\mathcal{Q}$ be the top $\min(48, |\mathcal{A}|)$ pairs by $-w_p$ (stable), $\tilde{s}_i = s^{\mathrm{base}}_i / (\max_{j\in R} s^{\mathrm{base}}_j + 10^{-15})$, and $\mathrm{need}_p = \max(\sum_{i\in R}\tilde{g}_{ip} - e_p, 0)$. For each $p\in\mathcal{Q}$, order $R$ stably by $-\bigl(\tilde{g}_{ip}(1+0.18\tilde{s}_i) + 10^{-10}(|R|-\tau_i)/\max(|R|,1)\bigr)$. Initialize $C\leftarrow\emptyset$, $\mathrm{cov}_p\leftarrow\text{false}$. While $|C|<r$: set $\mathrm{rem}_p = \mathrm{need}_p - \sum_{i\in C}\tilde{g}_{ip}$; mark $\mathrm{cov}_p\leftarrow\text{true}$ if $\mathrm{rem}_p \le 10^{-9}$; for each uncovered $p$, find shortest prefix of unused rows in $p$'s order whose $\tilde{g}_{ip}$ sum $\ge \mathrm{rem}_p - 10^{-9}$ with marginal count $\mathrm{cost}_p \le r - |C|$; if none, break; pick $p^*$ maximizing $\pi_p/(1+\mathrm{cost}_p)^{1.3}$, add its prefix rows to $C$, set $\mathrm{cov}_{p^*}\leftarrow\text{true}$. \\
\quad 6.\;\emph{Batch purchase:} If $C\ne\emptyset$ and $\exists p\in\mathcal{Q}$ with $\mathrm{cov}_p$, set $s^{\mathrm{cov}}_i = \sum_{p\in\mathcal{Q},\mathrm{cov}_p}\tilde{g}_{ip}w_p$ and $s_i = s^{\mathrm{base}}_i/(\max s^{\mathrm{base}}+10^{-15}) + s^{\mathrm{cov}}_i/(\max s^{\mathrm{cov}}+10^{-15}) + 3\cdot\mathrm{1}[i\in C]$; else $s_i = s^{\mathrm{base}}_i$. Sort $R$ lexicographically by $(-s_i, \tau_i)$, buy the top $\min(r, b)$ rows $B$, observe $(r_i, y_{i\cdot})$, update $S\leftarrow S\cup B$, $L_p, U_p$, and $V_p \leftarrow V_p + \frac{1}{1000}\sum_{i\in B} z_{ip}$. \\
\midrule
\rowcolor{softrow}\textbf{Algorithm 2:} Zero-tuning simplified planner \texttt{EquiCert-Simple} (exact 6 simplifications of Algorithm~1) \\
\midrule
Identical loop and decoupled exact verifier as Algorithm~1, replacing all tuned constants with unit/Laplace defaults:
(1) \emph{Two-stratum Laplace posterior}: at $S=\emptyset$, $\hat{p}_{im}=\mathrm{clip}(0.75 c_{im}+0.25(1-c_{im}), l^{\mathrm{item}}_{im}, u^{\mathrm{item}}_{im})$ and $\hat{\rho}=1$; for $S\ne\emptyset$, $\hat{p}_{im}=\mathrm{clip}\bigl((1+\sum_{j\in S,m':c_{jm'}=c_{im}} y^{\mathrm{obs}}_{jm'})/(2+\sum_{j\in S,m':c_{jm'}=c_{im}} 1),\, l^{\mathrm{item}}_{im},\, u^{\mathrm{item}}_{im}\bigr)$ and $\hat{\rho}=(1+\sum_{j\in S} r_j)/(2+|S|)$ if $\mathrm{has\_wd}$ else $1$;
(2) \emph{No excess floor}: $e_p = \max(0,\, \mu_p + \sigma_p\phi(z_p)/\max(\pi_p,10^{-18}))$;
(3) \emph{Unit priority weight and unblended gain}: $w_p = \pi_p/(1+\Delta_p)$ and $\hat{g}_{ip} = \tilde{g}_{ip} = \frac{1}{2}W_{ip}$;
(4) \emph{Full active pool}: $\mathcal{Q}=\mathcal{A}$ (no top-48 cap);
(5) \emph{Unblended ordering and unit cost exponent}: order $R$ by $-\tilde{g}_{ip}$ (no $0.18\tilde{s}_i$ term) and pick $p^*$ maximizing $\pi_p/(1+\mathrm{cost}_p)$;
(6) \emph{Unit packing bonus}: replace $+3\cdot\mathrm{1}[i\in C]$ with $+1\cdot\mathrm{1}[i\in C]$. \\
\bottomrule
\end{tabular}%
}
\caption{Complete pseudocode of frozen \texttt{pack\_width} (Algorithm~1) and its zero-tuning simplified counterpart \texttt{EquiCert-Simple} (Algorithm~2; achieves 80.0/94 MMLU-Redux and 43.2/104 PlatinumBench over 10 seeds).}
\label{fig:alg-pack}
\end{figure*}

\paragraph{Lossless packet encoder.}
For every nonempty task, ambiguous equal-score blocks (enumerated in deterministic item/score order from public old scores, \texttt{single\_old}, and option count $k_i$) are encoded under four lossless modes:
(0) flat bounded restricted-growth rank per block;
(1) distinct-group count $h$ coded in unary ($h-1$ ones followed by a zero when $h < \min(n_b,q)$) plus conditional rank within $h$-block partitions;
(2) one unanimity bit ($0$ if unanimous, else $1$ plus rank over non-unanimous partitions); and
(3) a single cross-block mixed-radix integer packing all ambiguous block ranks together (selected on one MMLU-Redux subject, \texttt{high\_school\_government\_and\_politics}).
The encoder chooses the shortest bitstream, prepends a 2-bit mode header, and pads each task to a byte boundary.
Decoding reads the mode header and reconstructs exact anonymous partitions using the bitstream together with public old scores and block metadata.

\paragraph{Independent replay verification.}
Replaying prepared old scores, revised grades, retention masks, and purchased row schedules across all 31,104 logged schedules and three archive verifiers (93,312 verification units) evaluated 8,229,096 pair positions, issuing 5,553,083 conclusive decisions (including 79,257 confirmations) with zero false confirmations and zero false exclusions.
Note that evaluated positions include repeated pairs across schedules/verifiers as well as undecided states; soundness rests on the admissible-set specification in \S\ref{sec:setup}.

\section{Extended Visual Diagnostics and Mechanism Breakdown}
\label{app:visuals}

\begin{figure*}[t]
\centering
\includegraphics[width=\textwidth]{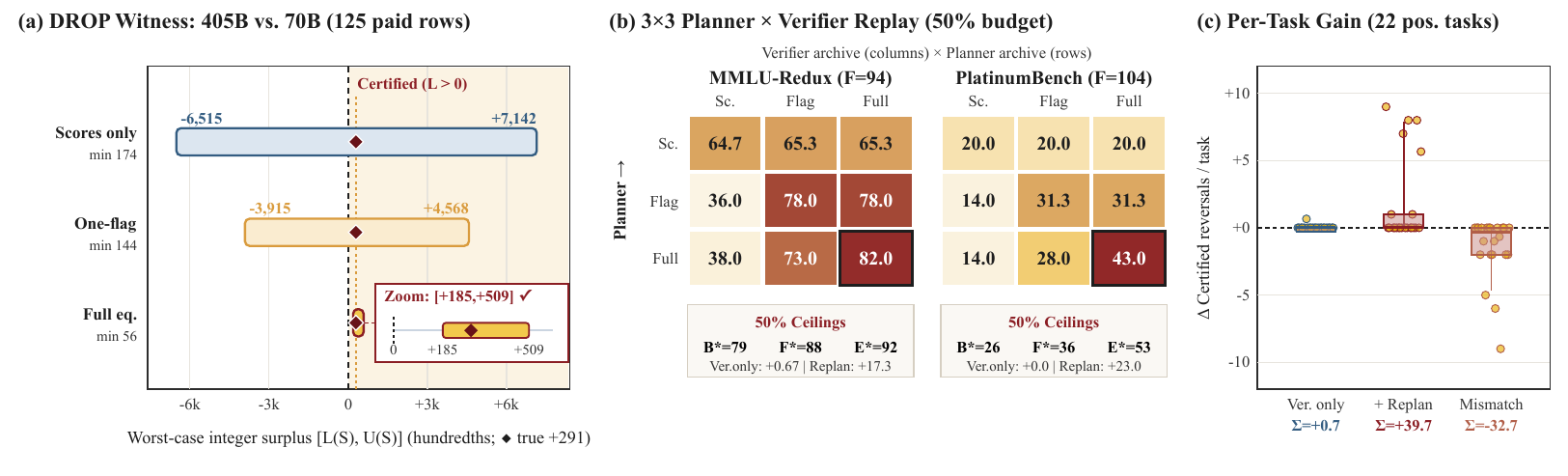}
\caption{Extended mechanism diagnostics. \textbf{(a)} Exact integer intervals $[L(S), U(S)]$ for the Platinum-DROP witness (125 paid rows) with a zoomed inset on Full equality ($[+185,+509]$, true $+291$). \textbf{(b)} Complete 3$\times$3 Planner $\times$ Verifier replay at 50\% budget on identical paid rows with exact ceilings $B^*, F^*, E^*$. \textbf{(c)} Per-task confirmation deltas across all 22 positive tasks comparing Verifier-only upgrade ($\Sigma=+0.7$), equality replanning ($\Sigma=+39.7$), and Planner/Verifier mismatch ($\Sigma=-32.7$).}
\label{fig:app-mechanism}
\end{figure*}

\begin{figure*}[t]
\centering
\includegraphics[width=\textwidth]{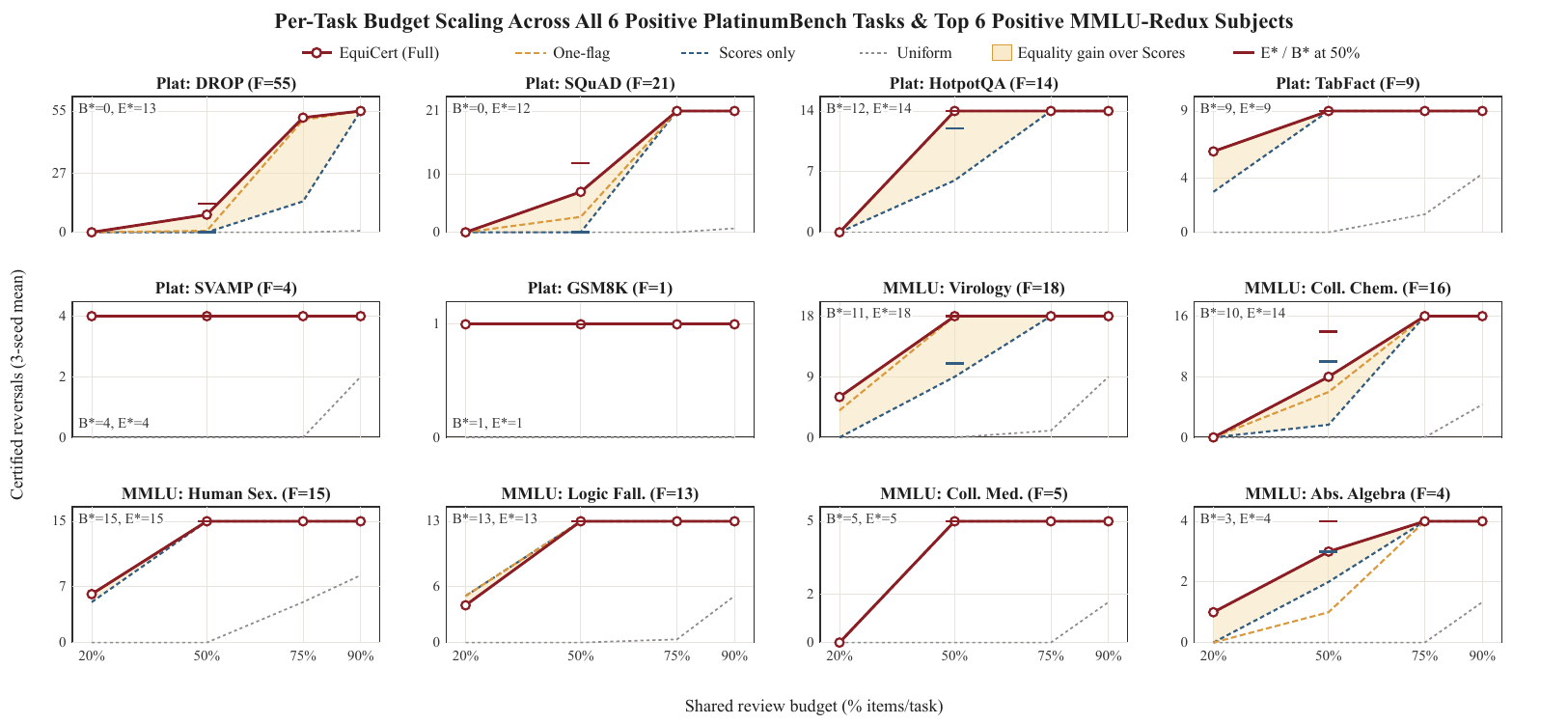}
\caption{Per-task budget scaling small multiples across all 6 positive PlatinumBench tasks and the top 6 positive MMLU-Redux subjects (3-seed means across 20\%--90\% budgets). Shaded cream regions highlight Full equality's certification gain over Scores-only; ticks at 50\% mark exact per-task hindsight ceilings $B^*$ and $E^*$.}
\label{fig:app-small-multiples}
\end{figure*}

\begin{figure*}[t]
\centering
\includegraphics[width=\textwidth]{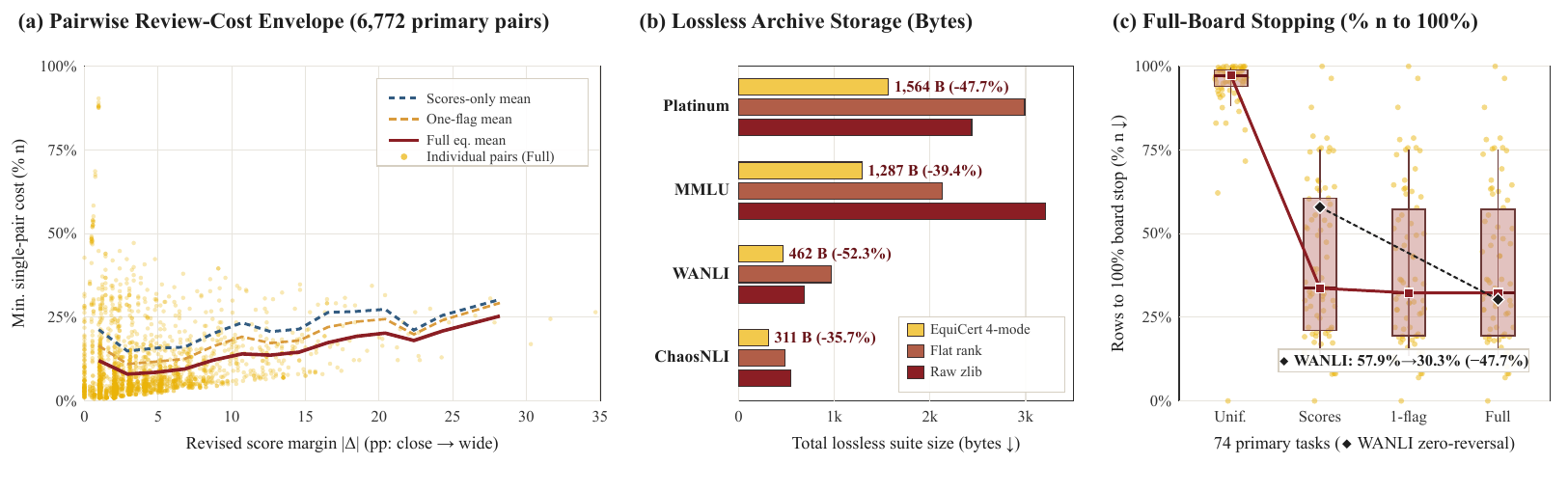}
\caption{Population-level cost, storage, and stopping diagnostics. \textbf{(a)} Minimum single-pair review fraction vs.\ revised score margin across all 6,772 primary eligible pairs (individual Full-equality dots plus binned mean envelopes for Scores-only, One-flag, and Full). \textbf{(b)} Total lossless suite storage comparing EquiCert's 4-mode packet against flat rank coding and raw \texttt{zlib}. \textbf{(c)} Full-board stopping fraction (\texttt{to100}/$n$) across 74 primary tasks (IQR boxes + per-task dots) overlaid with zero-reversal WANLI ($57.9\%\to 30.3\%$, $-47.7\%$).}
\label{fig:app-envelope}
\end{figure*}

To keep the main text focused while preserving complete empirical transparency, Figures~\ref{fig:app-mechanism}--\ref{fig:app-envelope} provide high-density diagnostics across individual pairs, tasks, storage packets, and full-board stopping trajectories directly computed from the frozen replay artifacts.

\paragraph{Mechanism decomposition (Figure~\ref{fig:app-mechanism}).}
Panel~(a) zooms into the exact worst-case integer interval $[L(S), U(S)]$ for the Platinum-DROP witness (Llama-3.1-405B vs.\ 70B) on the same 125-row schedule: Scores-only ($[-6{,}515,+7{,}142]$) and One-flag ($[-3{,}915,+4{,}568]$) both straddle zero and safely abstain, whereas Full equality collapses the interval to $[+185,+509]$ (true surplus $+291$) and certifies the reversal.
Panel~(b) displays the complete 3$\times$3 Planner$\times$Verifier replay across identical paid schedules at 50\% cost, while Panel~(c) decomposes per-task gains across all 22 positive tasks (16 MMLU-Redux + 6 PlatinumBench): upgrading the verifier alone on Scores-planned rows sums to $+0.7$ confirmations overall, whereas replanning with equality sums to $+39.7$, and mismatched planning (Full planner verified under Scores-only) drops $-32.7$ reversals because equality-planned schedules intentionally prioritize rows whose bounds close only when equalities are decoded.
Table~\ref{tab:dual-group} further reports the complete post-hoc dual-group ablation on PlatinumBench, separating extra wrong-answer partitions (39/104) from ambiguous multi-reference old-correct partitions (+4 on SQuAD, reaching 43/104) and showing why fixed-schedule re-verification (0/0/0/7 on SQuAD) and replanning (0/3/3/7) do not decompose additively.

\begin{table}[h]
\centering
\resizebox{\linewidth}{!}{%
\begin{tabular}{@{}lrrrr@{}}
\toprule
\textbf{Extra partition beyond old rules} & \textbf{Fixed Full} & \textbf{Replanned} & \textbf{SQuAD} & \textbf{All} \\
\midrule
None (rule-implied only) & 14 & 20 & 0/21 & 1,699 \\
Extra wrong-group only & 36 & 39 & 3/21 & 1,854 \\
Extra correct-group only & 14 & 23 & 3/21 & 1,720 \\
\rowcolor{frozenrow}\textbf{Both groups (Full equality)} & \textbf{43} & \textbf{43} & \textbf{7/21} & \textbf{1,886} \\
\bottomrule
\end{tabular}%
}
\caption{Post-hoc dual-group diagnostic on PlatinumBench (14 tasks, 1,532/3,062 paid rows, 104 reversals, 2,389 eligible pairs, seeds 0--2 identical). \textbf{Fixed Full} re-verifies Full's paid rows; \textbf{Replanned} re-runs \texttt{pack\_width} on each view (also showing SQuAD Pos.\ and suite All). The two columns answer different questions and do not decompose additively.}
\label{tab:dual-group}
\end{table}

\paragraph{Per-task scaling small multiples (Figure~\ref{fig:app-small-multiples}).}
Figure~\ref{fig:app-small-multiples} disaggregates suite-level scaling into all 6 positive PlatinumBench tasks and the top 6 positive MMLU-Redux subjects across 20\%--90\% budgets.
On DROP ($F=55$) and SQuAD ($F=21$), the Scores-only hindsight ceiling is strictly $B^*=0$ at 50\% budget, yet Full equality certifies 8 and 7 reversals online (and reaches 52/55 and 21/21 by 75\% budget).
On MMLU Virology ($F=18$), Full equality hits 18/18 at 50\% cost vs.\ $B^*=11$, accounting for the $+3$ suite-level margin over $B^*=79$.

\paragraph{All-pair cost envelope, storage, and stopping (Figure~\ref{fig:app-envelope}).}
Panel~(a) plots the exact minimum single-pair review fraction (\texttt{earliest}/$n$) against revised score margin $|\Delta|$ across all 6,772 eligible primary pairs (MMLU-Redux 4,360, PlatinumBench 2,389, ChaosNLI 23): Full equality shifts the entire empirical review-cost envelope downward across both tight and wide margins.
Panel~(b) compares suite-wide lossless storage payloads, confirming EquiCert's 4-mode packet saves 35.7--52.3\% over flat ranking and up to 59.9\% over raw \texttt{zlib}.
Panel~(c) summarizes full-board 100\% stopping fractions across all 74 primary tasks alongside zero-reversal WANLI (cutting stopping rows by 47.7\%, from 57.9\% to 30.3\% of the 4,835-item benchmark).

\section{Complete Primary Results and Uncertainty}
\label{app:full-results}

Table~\ref{tab:app-main} reports all 34 primary selection configurations (32 rows: 26 adapted external rules and 8 internal ablations/archive tiers) at 50\% shared review cost across MMLU-Redux, PlatinumBench, and ChaosNLI.
Table~\ref{tab:app-ci} gives paired task-level bootstrap contrasts across 5,000 resamples, and Table~\ref{tab:app-per-task} breaks down every positive task against exact hindsight shared ceilings $B^*$ and $E^*$.

\begin{table*}[t]
\centering
\footnotesize
\setlength{\tabcolsep}{4.0pt}
\renewcommand{\arraystretch}{0.96}
\begin{tabular}{@{}lrrrrrr@{}}
\toprule
 & \multicolumn{2}{c}{\textbf{MMLU-Redux (94 / 4,360)}} & \multicolumn{2}{c}{\textbf{PlatinumBench (104 / 2,389)}} & \multicolumn{2}{c}{\textbf{ChaosNLI (2 / 23)}} \\
\cmidrule(lr){2-3}\cmidrule(lr){4-5}\cmidrule(lr){6-7}
\textbf{Selection rule (50\% budget)} & \textbf{Pos.$\uparrow$} & \textbf{All$\uparrow$} & \textbf{Pos.$\uparrow$} & \textbf{All$\uparrow$} & \textbf{Pos.$\uparrow$} & \textbf{All$\uparrow$} \\
\midrule
Uniform & 0.0\sd{0.0} & 580.7\sd{6.1} & 0.0\sd{0.0} & 465.0\sd{54.1} & 0.0\sd{0.0} & 0.0\sd{0.0} \\
Old-score disagreement & 48.0\sd{2.0} & 3796.7\sd{8.0} & 13.3\sd{0.6} & 1701.7\sd{2.9} & 1.0\sd{0.0} & 12.7\sd{0.6} \\
Answer disagreement & 71.7\sd{0.6} & \runner{4000.0}\sd{2.6} & 29.0\sd{0.0} & 1892.3\sd{0.6} & \best{2.0}\sd{0.0} & 13.7\sd{0.6} \\
MaxDist~\citep{holzmuller-etal-2023-framework} & 41.3\sd{4.0} & 3474.3\sd{11.5} & 12.0\sd{1.0} & 1570.7\sd{32.9} & 0.0\sd{0.0} & 0.0\sd{0.0} \\
Mean~\citep{zouhar-etal-2025-select} & 53.7\sd{0.6} & 3831.3\sd{2.1} & 14.7\sd{1.2} & 1709.0\sd{3.6} & 0.0\sd{0.0} & 6.7\sd{0.6} \\
Variance~\citep{zouhar-etal-2025-select} & 49.0\sd{1.7} & 3802.3\sd{8.7} & 13.3\sd{0.6} & 1685.7\sd{1.2} & 1.0\sd{0.0} & 14.0\sd{0.0} \\
Consistency $\rho$~\citep{zouhar-etal-2025-select} & 4.0\sd{0.0} & 2893.7\sd{29.9} & 0.0\sd{0.0} & 1554.3\sd{7.8} & 0.0\sd{0.0} & 5.0\sd{0.0} \\
Consistency $\tau_c$~\citep{zouhar-etal-2025-select} & 4.0\sd{0.0} & 2896.7\sd{29.8} & 0.0\sd{0.0} & 1554.3\sd{7.8} & 0.0\sd{0.0} & 5.0\sd{0.0} \\
LCMD~\citep{holzmuller-etal-2023-framework} & 41.3\sd{4.7} & 3437.0\sd{9.5} & 12.0\sd{1.0} & 1570.7\sd{32.9} & 0.0\sd{0.0} & 0.0\sd{0.0} \\
Tiny correctness~\citep{maia-polo-etal-2024-tinybenchmarks} & 43.3\sd{2.9} & 3534.3\sd{11.4} & 12.7\sd{1.5} & 1605.3\sd{9.5} & 0.0\sd{0.0} & 0.0\sd{0.0} \\
Tiny IRT 2D / 5D (MAP) & 43.7 / 44.3 & 3479.0 / 3479.7 & 12.7 / 12.7 & 1605.3 / 1605.3 & 0.0 / 0.0 & 0.0 / 0.0 \\
APW-hard~\citep{vivek-etal-2024-anchor} & 42.3\sd{2.5} & 3458.0\sd{14.7} & 14.0\sd{0.0} & 1683.3\sd{6.1} & 0.0\sd{0.0} & 10.3\sd{0.6} \\
BestSample~\citep{li-xiong-2025-towards} & 0.7\sd{0.6} & 439.7\sd{59.1} & 0.0\sd{0.0} & 411.7\sd{58.4} & 0.0\sd{0.0} & 0.0\sd{0.0} \\
Annealing~\citep{li-xiong-2025-towards} & 2.0\sd{1.0} & 484.0\sd{39.3} & 0.0\sd{0.0} & 400.7\sd{85.5} & 0.0\sd{0.0} & 0.0\sd{0.0} \\
MID / MIQ~\citep{bowyer-etal-2026-efficient} & 1.0 / 8.0 & 807.0 / 2118.0 & 0.0 / 0.0 & 447.0 / 1124.0 & 0.0 / 0.0 & 0.0 / 0.0 \\
Entropy-LURE~\citep{berrada-etal-2025-scaling} & 41.3\sd{1.5} & 3554.7\sd{69.5} & 13.3\sd{0.6} & 1683.7\sd{4.0} & 1.0\sd{0.0} & 12.0\sd{0.0} \\
Fisher~\citep{rodriguez-etal-2021-evaluation} & 0.0\sd{0.0} & 424.0\sd{1.7} & 0.0\sd{0.0} & 1139.0\sd{0.0} & 0.0\sd{0.0} & 0.0\sd{0.0} \\
\midrule
QBC entropy & 71.3\sd{1.2} & 3989.7\sd{9.7} & 29.0\sd{0.0} & \best{1897.3}\sd{11.0} & \best{2.0}\sd{0.0} & 14.0\sd{0.0} \\
QBC margin & 72.7\sd{0.6} & 3993.0\sd{11.0} & 28.0\sd{0.0} & 1878.7\sd{5.7} & \best{2.0}\sd{0.0} & 14.0\sd{0.0} \\
VMA~\citep{hara-etal-2024-active} & 66.0\sd{1.0} & 3784.3\sd{15.9} & 28.0\sd{0.0} & 1835.0\sd{0.0} & \best{2.0}\sd{0.0} & 13.7\sd{0.6} \\
Root disagreement & 66.0\sd{1.0} & 3716.3\sd{13.7} & 24.3\sd{6.4} & 1825.3\sd{16.7} & \best{2.0}\sd{0.0} & 13.7\sd{0.6} \\
Sawade transfer~\citep{sawade-etal-2012-active} & 63.3\sd{1.5} & 3601.7\sd{95.3} & 14.0\sd{3.0} & 1715.0\sd{17.7} & 0.0\sd{0.0} & 11.0\sd{0.0} \\
AMC transfer & 66.0\sd{1.0} & 3746.0\sd{21.0} & 26.3\sd{1.2} & 1827.3\sd{4.9} & \runner{1.7}\sd{0.6} & 13.3\sd{0.6} \\
Selector $\epsilon=.46$~\citep{okanovic-etal-2025-models} & 72.3\sd{0.6} & 3822.7\sd{4.0} & --- & --- & 0.0\sd{0.0} & 0.0\sd{0.0} \\
\midrule
Unresolved width & 71.0\sd{0.0} & \best{4008.0}\sd{1.7} & 29.0\sd{0.0} & \runner{1893.0}\sd{0.0} & \best{2.0}\sd{0.0} & 15.0\sd{0.0} \\
Directional score & 48.0\sd{1.7} & 3324.3\sd{25.5} & 24.7\sd{2.1} & 1721.7\sd{32.3} & 0.0\sd{0.0} & 2.7\sd{1.2} \\
No direction & 78.0\sd{0.0} & 3978.0\sd{0.0} & 37.0\sd{0.0} & 1888.0\sd{0.0} & \best{2.0}\sd{0.0} & 15.0\sd{0.0} \\
Forecast & 80.0\sd{0.0} & 3913.0\sd{0.0} & \runner{42.0}\sd{0.0} & 1879.0\sd{0.0} & \best{2.0}\sd{0.0} & \runner{15.7}\sd{0.6} \\
Predicted-gain plan & \best{83.0}\sd{0.0} & 3889.0\sd{0.0} & 39.0\sd{0.0} & 1883.0\sd{0.0} & \best{2.0}\sd{0.0} & \runner{15.7}\sd{0.6} \\
Scores only (both stages) & 64.7\sd{1.2} & 3742.7\sd{2.9} & 20.0\sd{0.0} & 1699.0\sd{0.0} & 0.0\sd{0.0} & 6.7\sd{1.2} \\
One-flag (both stages) & 78.0\sd{0.0} & 3882.0\sd{1.7} & 31.3\sd{0.6} & 1861.0\sd{1.7} & \best{2.0}\sd{0.0} & \best{16.0}\sd{0.0} \\
\rowcolor{frozenrow}\textbf{EquiCert (frozen, full equality)} & \runner{82.0}\sd{0.0} & 3886.0\sd{0.0} & \best{43.0}\sd{0.0} & 1886.0\sd{0.0} & \best{2.0}\sd{0.0} & \best{16.0}\sd{0.0} \\
\bottomrule
\end{tabular}
\caption{Complete 34-configuration primary comparison (26 external/adapted rules and 8 internal ablations/archive tiers) at 50\% shared review budget across MMLU-Redux, PlatinumBench, and ChaosNLI (3-seed means $\pm$ sample SD). Selector assumes a single correct class and is omitted on multi-reference PlatinumBench.}
\label{tab:app-main}
\end{table*}

\begin{table}[!b]
\centering
\resizebox{\linewidth}{!}{%
\begin{tabular}{@{}lrrrr@{}}
\toprule
\textbf{Paired contrast (Ours minus)} & \textbf{Micro} & \textbf{95\% CI} & \textbf{Macro} & \textbf{W/T/L} \\
\midrule
\multicolumn{5}{@{}l}{\textit{MMLU-Redux (16 positive tasks; 5,000 resamples)}} \\
Scores only & +18.44 & [+1.39, +33.04] & +9.24 & 4/12/0 \\
QBC margin & +9.93 & [+1.47, +21.72] & +9.77 & 5/11/0 \\
Answer disagreement & +10.99 & [+1.96, +23.50] & +12.37 & 5/11/0 \\
Verifier alone (Scores rows) & +0.71 & [0.00, +2.05] & +0.26 & 1/15/0 \\
Replan after upgrade & +17.73 & [+1.39, +32.24] & +8.98 & 4/12/0 \\
\midrule
\multicolumn{5}{@{}l}{\textit{PlatinumBench (6 positive tasks; 5,000 resamples)}} \\
Scores only & +22.12 & [0.00, +44.44] & +17.50 & 3/3/0 \\
QBC entropy / Ans.\ disagr. & +13.46 & [0.00, +23.08] & +7.19 & 2/4/0 \\
Verifier alone (Scores rows) & 0.00 & [0.00, 0.00] & 0.00 & 0/6/0 \\
Replan after upgrade & +22.12 & [0.00, +44.44] & +17.50 & 3/3/0 \\
\bottomrule
\end{tabular}%
}
\caption{Paired task-level bootstrap contrasts in confirmation recall (pp) and positive-task win/tie/loss counts.}
\label{tab:app-ci}
\end{table}

\begin{table}[t]
\centering
\renewcommand{\arraystretch}{0.88}
\resizebox{\linewidth}{!}{%
\begin{tabular}{@{}lrrrrrr@{}}
\toprule
\textbf{Positive task (50\%)} & \textbf{Paid} & \textbf{$F$} & \textbf{Bits} & \textbf{$B^*$} & \textbf{Full} & \textbf{$E^*$} \\
\midrule
\multicolumn{7}{@{}l}{\textit{MMLU-Redux (nontrivial subjects of 16 positive)}} \\
Abstract Algebra & 49 & 4 & 2.0 & 3 & 3.0 & 4 \\
College Chemistry & 49 & 16 & 1.7 & 10 & 8.0 & 14 \\
Global Facts & 48 & 4 & 1.0 & 3 & 1.0 & 4 \\
Professional Law & 50 & 3 & 2.0 & 3 & 3.0 & 3 \\
Virology & 50 & 18 & 9.0 & 11 & \textbf{18.0} & 18 \\
Other 11 positive subj. & 521 & 49 & 49.0 & 49 & 49.0 & 49 \\
\rowcolor{softrow}\textbf{MMLU Total} & 767 & 94 & 64.7 & 79 & \textbf{82.0} & 92 \\
\midrule
\multicolumn{7}{@{}l}{\textit{PlatinumBench (all 6 positive tasks of 14)}} \\
DROP & 125 & 55 & 0.0 & 0 & \textbf{8.0} & 13 \\
GSM8K & 150 & 1 & 1.0 & 1 & 1.0 & 1 \\
HotpotQA & 125 & 14 & 6.0 & 12 & \textbf{14.0} & 14 \\
SQuAD & 125 & 21 & 0.0 & 0 & \textbf{7.0} & 12 \\
SVAMP & 150 & 4 & 4.0 & 4 & 4.0 & 4 \\
TabFact & 100 & 9 & 9.0 & 9 & 9.0 & 9 \\
\rowcolor{softrow}\textbf{Platinum Total} & 775 & 104 & 20.0 & 26 & \textbf{43.0} & 53 \\
\bottomrule
\end{tabular}%
}
\caption{Per-task breakdown of positive confirmations against exact hindsight shared ceilings $B^*$ and $E^*$ at 50\% cost. Bold denotes online Full equality strictly exceeding $B^*$.}
\label{tab:app-per-task}
\end{table}

\section{Storage Allocation and Roster Stability}
\label{app:storage}

Tables~\ref{tab:app-storage}--\ref{tab:app-perm} report empirical one-bit target comparisons across the evaluated suites (consistent with correlated distractor errors under Proposition~\ref{prop:single-group}) and confirmation stability across 20 sampled random permutations of public system order.
While confirmed reversals and total decision counts have zero variance for full-partition EquiCert across all 12 sources, exact tie-broken purchased row sets differ on two zero-reversal PlatinumBench tasks (4 distinct sets on BBH Navigate, 2 on BBH Object Counting).

\begin{table}[t]
\centering
\renewcommand{\arraystretch}{0.88}
\resizebox{\linewidth}{!}{%
\begin{tabular}{@{}lrrrrrr@{}}
\toprule
 & \multicolumn{2}{c}{\textbf{MMLU}} & \multicolumn{2}{c}{\textbf{Platinum}} & \multicolumn{2}{c}{\textbf{WANLI}} \\
\cmidrule(lr){2-3}\cmidrule(lr){4-5}\cmidrule(lr){6-7}
\textbf{One-bit flag target} & \textbf{Edges} & \textbf{Pos.} & \textbf{Edges} & \textbf{Pos.} & \textbf{Edges} & \textbf{All} \\
\midrule
Closest pair & 3.8\% & 60.7 & 1.1\% & 20.3 & 16.5\% & 2.0 \\
Up to three systems & 7.4\% & 65.0 & 1.7\% & 20.0 & 42.8\% & 3.0 \\
Eligible endpoints & 55.3\% & 78.0 & 45.4\% & 31.3 & 91.0\% & 8.0 \\
\rowcolor{frozenrow}\textbf{Whole block} & \textbf{55.3\%} & \textbf{78.0} & \textbf{45.4\%} & \textbf{31.3} & \textbf{91.0\%} & \textbf{8.0} \\
Complete equality & 100.0\% & 82.0 & 100.0\% & 43.0 & 100.0\% & 8.0 \\
\bottomrule
\end{tabular}%
}
\caption{Empirical subgroup target comparison at the identical one-bit budget per ambiguous block (50\% review cost).}
\label{tab:app-storage}
\end{table}

\begin{table}[t]
\centering
\renewcommand{\arraystretch}{0.94}
\resizebox{\linewidth}{!}{%
\begin{tabular}{@{}lrrrr@{}}
\toprule
 & \multicolumn{2}{c}{\textbf{MMLU-Redux}} & \multicolumn{2}{c}{\textbf{PlatinumBench}} \\
\cmidrule(lr){2-3}\cmidrule(lr){4-5}
\textbf{Archive mask (20 perms)} & \textbf{Mean$\pm$SD} & \textbf{Range} & \textbf{Mean$\pm$SD} & \textbf{Range} \\
\midrule
First group (order-dep.) & 80.15\sd{1.27} & [78, 83] & 40.70\sd{2.23} & [35, 45] \\
Largest group & 79.75\sd{0.44} & [79, 80] & 41.35\sd{0.49} & [41, 42] \\
Highest old-score group & 81.35\sd{0.59} & [80, 82] & 43.00\sd{0.00} & [43, 43] \\
\rowcolor{frozenrow}\textbf{Full partition (frozen)} & \textbf{82.00}\sd{0.00} & \textbf{[82, 82]} & \textbf{43.00}\sd{0.00} & \textbf{[43, 43]} \\
\bottomrule
\end{tabular}%
}
\caption{Confirmation-count stability across 20 sampled random permutations of public system order at 50\% cost.}
\label{tab:app-perm}
\end{table}

\section{Target Mismatch, Stopping, and Boundaries}
\label{app:extra}

Tables~\ref{tab:app-mismatch}--\ref{tab:app-wmt} detail score-estimation MAE mismatch~\citep{zhang-etal-2025-benchmark}, realized SemEval full-board stopping costs, and WMT23 multi-rater boundaries.
On ChaosNLI, probability-aware rules (APW-prob/logit, PE, CE) likewise attain 0.89--2.60~pp native MAE (2D/5D IRT 0.94~pp common MAE) at 50\% cost with 0/2 certificates, while tinyBenchmarks degenerates under small rosters with duplicate rows (2,386/2,418 padded on WANLI).

\begin{table}[t]
\centering
\renewcommand{\arraystretch}{0.94}
\resizebox{\linewidth}{!}{%
\begin{tabular}{@{}lrrrr@{}}
\toprule
\textbf{Estimator (50\% MAE, pp)} & \textbf{MMLU} & \textbf{Plat.} & \textbf{Chaos} & \textbf{WANLI} \\
\midrule
\multicolumn{5}{@{}l}{\textit{Uniform random rows (0 / 0 / 0 positive certificates)}} \\
Sample mean & 2.92 & 1.68 & 0.92 & 0.47 \\
RSL~\citep{zhang-etal-2025-benchmark} & 2.77 & 4.01 & 2.69 & 1.76 \\
AIPW~\citep{zhang-etal-2025-benchmark} & 2.06 & 1.46 & 0.78 & 0.51 \\
Common diff.\ estimator & 1.44 & 1.44 & 0.96 & 0.86 \\
\midrule
\multicolumn{5}{@{}l}{\textit{Frozen \textnormal{\texttt{pack\_width}} rows (82 / 43 / 2 positive certificates)}} \\
Sample mean & 11.78 & 9.72 & 8.45 & 6.03 \\
RSL~\citep{zhang-etal-2025-benchmark} & 2.35 & 3.65 & 2.95 & 1.74 \\
AIPW~\citep{zhang-etal-2025-benchmark} & 3.50 & 4.86 & 4.78 & 5.56 \\
Common diff.\ estimator & 1.39 & 3.66 & 1.47 & 0.96 \\
\bottomrule
\end{tabular}%
}
\caption{Score-estimation MAE (pp) on identical 50\% row subsets comparing uniform draws (0 certificates) against \texttt{pack\_width} (82/43/2 certificates).}
\label{tab:app-mismatch}
\end{table}

\begin{table}[t]
\centering
\renewcommand{\arraystretch}{0.94}
\resizebox{\linewidth}{!}{%
\begin{tabular}{@{}lrrrr@{}}
\toprule
\textbf{Stopping rule (rows $\downarrow$)} & \textbf{16 EN} & \textbf{17 EN} & \textbf{17 AR} & \textbf{17 EN-R} \\
\midrule
ID without skipping & 457 & 62 & 371 & 64 \\
ID with dynamic skipping & 97 & 35 & 371 & 43 \\
Random & 100.0 & 37.0 & 383.3 & 39.7 \\
Disagreement / QBC entropy & 96.0 / 95.0 & 34.3 / 35.0 & 383.3 & 32.7 / 31.3 \\
Consistency $\tau_c$ & \best{75.0} & 37.7 & 328.7 & 31.0 \\
Interval width & 78.0 & \runner{30.0} & \runner{326.0} & \runner{27.0} \\
\rowcolor{frozenrow}\textbf{Expected product drop} & 80.0 & \best{28.0} & \best{325.0} & \best{23.0} \\
Hindsight minimum (realized opt.) & 52 & 26 & 323 & 20 \\
\bottomrule
\end{tabular}%
}
\caption{Paid rows to settle all eligible comparisons on realized fine-to-coarse SemEval merging. DL20, DL21, and LLMJudge need 1, 1, and 0 rows under every policy.}
\label{tab:app-finite}
\end{table}

\begin{table}[t]
\centering
\renewcommand{\arraystretch}{0.88}
\resizebox{\linewidth}{!}{%
\begin{tabular}{@{}lrrrrrr@{}}
\toprule
 & \multicolumn{2}{c}{\textbf{50\%}} & \multicolumn{2}{c}{\textbf{75\%}} & \multicolumn{2}{c}{\textbf{90\%}} \\
\cmidrule(lr){2-3}\cmidrule(lr){4-5}\cmidrule(lr){6-7}
\textbf{WMT23 rule (10 / 153)} & \textbf{Pos.} & \textbf{All} & \textbf{Pos.} & \textbf{All} & \textbf{Pos.} & \textbf{All} \\
\midrule
Unigram Dice & 0.0 & 0.0 & 0.0 & 67.0 & 2.0 & 126.0 \\
MiniLM ARM INT8 & 0.0 & 1.0 & 0.0 & 73.0 & 3.0 & 128.0 \\
Variance & 0.0 & 0.0 & 0.0 & 14.0 & 0.0 & 106.0 \\
\rowcolor{frozenrow}\textbf{EquiCert (no eq.\ shortcut)} & 0.0 & \best{12.0} & \best{2.0} & \best{110.0} & \best{5.0} & \best{145.7} \\
\bottomrule
\end{tabular}%
}
\caption{WMT23 EN--DE + ZH--EN translation severity relaxation without the equality shortcut.}
\label{tab:app-wmt}
\end{table}

\section{Margin Sensitivity and Directional Asymmetry}
\label{app:sensitivity}

Table~\ref{tab:app-margin} confirms EquiCert's gains across strict margins $\delta \in \{0.5, 1.0, 2.0\}$~pp at 50\% cost.
Table~\ref{tab:app-dir} contrasts the worst-case single-pair finite-label lower bound (\textbf{Hard}, distinct from the realized full-board minimum in Table~\ref{tab:app-finite}) between fine-to-coarse merging and coarse-to-fine splitting on identical items: merging preserves decisive old-error constraints, whereas splitting removes them and eliminates all free certificates.
In a negative forecasting ablation, excluding fixed-gap pairs from calibration on relaxation-only suites lowered DL20 ($188\to 176$) and DL23 ($15\to 10$) at 50\% cost, so the frozen planner retains full calibration.
Finally, exact enumeration gives uniform 50\% expected confirmations of $2.2\times 10^{-5}$ (LLMJudge, 113/5,200,300), $1.6\times 10^{-3}$ (DL19), and $1.8\times 10^{-3}$ (DL22).

\begin{table}[t]
\centering
\renewcommand{\arraystretch}{0.88}
\resizebox{\linewidth}{!}{%
\begin{tabular}{@{}lrrrrrrrrr@{}}
\toprule
 & \multicolumn{3}{c}{\textbf{0.5 pp}} & \multicolumn{3}{c}{\textbf{1.0 pp}} & \multicolumn{3}{c}{\textbf{2.0 pp}} \\
\cmidrule(lr){2-4}\cmidrule(lr){5-7}\cmidrule(lr){8-10}
\textbf{Source (50\%)} & \textbf{$F$} & \textbf{Dis.} & \textbf{EqC} & \textbf{$F$} & \textbf{Dis.} & \textbf{EqC} & \textbf{$F$} & \textbf{Dis.} & \textbf{EqC} \\
\midrule
MMLU-Redux & 104 & 79.3 & \best{87.0} & 94 & 71.7 & \best{82.0} & 35 & 24.0 & \best{28.0} \\
PlatinumBench & 236 & 126.0 & \best{145.0} & 104 & 29.0 & \best{43.0} & 22 & 0.0 & \best{3.0} \\
ChaosNLI & 3 & 3.0 & 3.0 & 2 & 2.0 & 2.0 & 1 & 1.0 & 1.0 \\
LLMJudge & 10 & 0.0 & \best{1.0} & 10 & 0.0 & \best{1.0} & 10 & 0.0 & 0.0 \\
TREC DL19 & 213 & 0.0 & \best{1.0} & 213 & 0.0 & \best{1.0} & 213 & 0.0 & 0.0 \\
TREC DL20 & 242 & 5.0 & \best{173.0} & 242 & 5.0 & \best{173.0} & 20 & 0.0 & \best{10.0} \\
TREC DL22 & 18 & 0.0 & \best{4.0} & 18 & 0.0 & \best{6.0} & 9 & 0.0 & \best{4.0} \\
TREC DL23 & 23 & 3.0 & \best{11.0} & 23 & 3.0 & \best{11.0} & 10 & 0.0 & \best{4.0} \\
\bottomrule
\end{tabular}%
}
\caption{Confirmed reversals across strict margins $\delta \in \{0.5, 1.0, 2.0\}$~pp at 50\% budget, comparing Answer disagreement (\textbf{Dis.}) and frozen EquiCert (\textbf{EqC}) under the full verifier. SummEval and WMT23 remain 0 across all three margins at 50\% cost.}
\label{tab:app-margin}
\end{table}

\begin{table}[tb]
\centering
\resizebox{\linewidth}{!}{%
\begin{tabular}{@{}lrrrrrrr@{}}
\toprule
 & \multicolumn{3}{c}{\textbf{Panel}} & \multicolumn{2}{c}{\textbf{Fine$\to$Coarse}} & \multicolumn{2}{c}{\textbf{Coarse$\to$Fine}} \\
\cmidrule(lr){2-4}\cmidrule(lr){5-6}\cmidrule(lr){7-8}
\textbf{Panel} & \textbf{Rows} & \textbf{Sys.} & \textbf{$F$} & \textbf{Free} & \textbf{Hard$\downarrow$} & \textbf{Free} & \textbf{Hard$\downarrow$} \\
\midrule
TREC DL20 & 1,176 & 81 & 178 & 178 & 1 & 0 & 1,040 \\
TREC DL21 & 1,183 & 81 & 276 & 273 & 1 & 0 & 993 \\
LLMJudge & 4,423 & 33 & 27 & 27 & 0 & 0 & 3,169 \\
SemEval-16 EN & 20,632 & 11 & 8 & 7 & 145 & 0 & 7,517 \\
SemEval-17 EN & 9,400 & 15 & 16 & 15 & 33 & 0 & 3,875 \\
SemEval-17 EN-R & 12,379 & 15 & 20 & 18 & 42 & 0 & 4,645 \\
SemEval-17 AR & 6,100 & 2 & 0 & 0 & 1,044 & 0 & 1,219 \\
\bottomrule
\end{tabular}%
}
\caption{Directional asymmetry on identical panels: reversals certified at zero cost (\textbf{Free}) and hardest single-pair worst-case finite-label query lower bound (\textbf{Hard}) under fine-to-coarse merging vs.\ coarse-to-fine splitting.}
\label{tab:app-dir}
\end{table}

\clearpage
\makeatletter\@colroom\@colht\makeatother
\section{Sensitivity, Cost Bounds, Scaling, and Judge Cost}
\label{app:4pt}

\begin{figure*}[t]
\centering
\includegraphics[width=\textwidth]{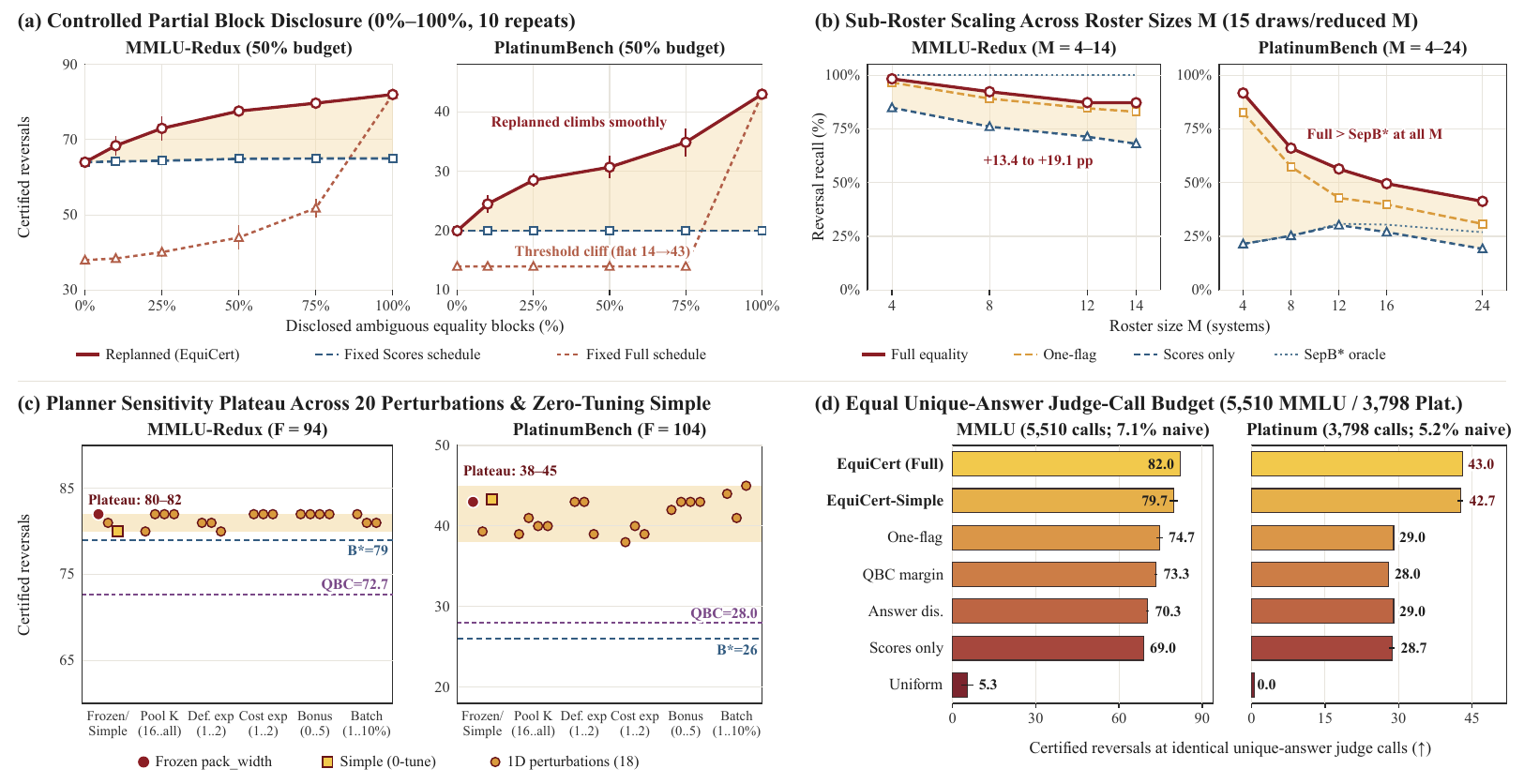}
\caption{Extended robustness, mechanism, and judge-cost diagnostics. \textbf{(a)} Controlled partial disclosure of 0--100\% of ambiguous equality blocks (10 repeats): \emph{Fixed-Full} exhibits the fixed-schedule threshold cliff (Proposition~\ref{prop:threshold}, flat at 14 through 75\% on PlatinumBench before jumping to 43), while \emph{Replanned} climbs smoothly. \textbf{(b)} Mean recall by roster size at 50\% budget: Full exceeds online Scores on both suites and the separate-pair Scores ceiling ($\mathrm{Sep}B^*$) on PlatinumBench only. \textbf{(c)} 1D hyperparameter sensitivity plateau across 20 perturbations plus zero-tuning \texttt{EquiCert-Simple}, all sitting well above QBC and PlatinumBench $B^*$. \textbf{(d)} Certified reversals under identical deduplicated unique-answer judge calls (5,510 MMLU; 3,798 PlatinumBench).}
\label{fig:app-4pt}
\end{figure*}

This section provides the full quantitative tables accompanying Figure~\ref{fig:app-4pt}: equal-target review cost bounds and the fixed-43 per-task breakdown (Table~\ref{tab:app-cost}), archival external probes plus the primary soundness audit summary (Table~\ref{tab:app-ext4pt}), all 20 1D sensitivity configurations and 10-seed stability runs (Table~\ref{tab:app-sens}), the release-permission matrix and 4-suite unique-answer judge-call analysis (Table~\ref{tab:app-cost-perm}), and complete controlled partial-disclosure and sub-roster scaling trajectories (Table~\ref{tab:app-partial-roster}).
All planner runs execute locally on single-threaded CPUs in 0.22--1.63~s/seed across all 74 primary tasks.

\paragraph{Equal-target review cost bounds and fixed-43 control.}
Let $b\in(0,1]$ be a common per-task budget fraction allocating $R(b)=\sum_j\lceil b n_j\rceil$ total rows across tasks under uniform per-task quota billing (without cross-task budget transfer or early-stopping billing).
Table~\ref{tab:app-cost} inverts the evaluated 5\% online budget grid (10--100\%) into minimum uniform per-task cost $C_m(K)$ needed to certify at least $K$ reversals, alongside exact 1\%-grid separate-pair Scores-only lower bounds ($\mathrm{Sep}B^*$).
On PlatinumBench at $K{=}43$, Full reaches 43 confirmations with 50\% (1,532 rows) vs.\ 65\% (1,994) for online Scores-only (\textbf{23.2\%} / 462 rows saved) and 60\% (1,839) for QBC margin (\textbf{16.7\%} / 307 rows saved).
Under any real-valued common fraction $b$, certifying any 43 PlatinumBench reversals from scorecards requires $b>136/250$ ($54.4\%$), yielding $\ge$\textbf{1,673} allocated rows ($\ge$141 rows, $\ge$\textbf{8.4\%} saved; $\ge$55\% / 1,687 rows / $\approx$9.2\% on the 1\% grid); similarly, any 60 MMLU-Redux reversals require $b>36/97$, yielding $\ge$\textbf{2,099} rows ($\ge$410 rows, $\ge$\textbf{19.5\%} saved; $\ge$38\% / 2,133 rows / $\approx$20.8\% on the 1\% grid).
Controlling for the \emph{exact same 43 reversals} certified by Full at seed~0 (Table~\ref{tab:app-cost} bottom), the hardest DROP pair requires 179 of 250 rows (71.6\% of DROP; SQuAD requires 137/250).
With per-task quotas rounded up, this requires a common budget fraction strictly above $178/250$ (71.2\%), yielding a necessary lower bound of $\ge$\textbf{2,189} allocated rows across all 14 tasks ($\ge$657 rows, $\ge$\textbf{30.0\%} saved), or $\ge$2,207 rows ($\ge$675 rows, $\approx$30.6\% saved) when restricted to whole percentage points ($\ge$72\%; evaluating at the specific point $b{=}71.6\%$ gives 2,199 rows).
Individual feasibility is necessary for any shared schedule.

\begin{table}[!b]
\centering
\resizebox{\linewidth}{!}{%
\begin{tabular}{@{}llrrrrrr@{}}
\toprule
\textbf{Suite} & \textbf{Target $K$} & \textbf{Full} & \textbf{Simple} & \textbf{QBC} & \textbf{Scores} & \textbf{$\mathrm{Sep}B^*$(1\%)} & \textbf{Save vs.\ Sc} \\
\midrule
MMLU & $K\ge 60$ & \textbf{30\%} & \textbf{30\%} & 35\% & 50\% & $\ge$38\% & \textbf{39.5\%} {\scriptsize(1,102r)} \\
MMLU & $K\ge 82$ & \textbf{50\%} & 55\% & 60\% & 60\% & $\ge$43\% & \textbf{16.8\%} {\scriptsize(564r)} \\
\midrule
Plat. & $K\ge 29$ & \textbf{40\%} & \textbf{40\%} & 55\% & 60\% & $\ge$51\% & \textbf{33.3\%} {\scriptsize(613r)} \\
Plat. & $K\ge 43$ & \textbf{50\%} & \textbf{50\%} & 60\% & 65\% & $\ge$55\% & \textbf{23.2\%} {\scriptsize(462r)} \\
Plat. & $K\ge 80$ & \textbf{65\%} & 70\% & 70\% & 80\% & $\ge$68\% & \textbf{18.7\%} {\scriptsize(458r)} \\
Plat. & $K\ge 101$ & \textbf{75\%} & \textbf{75\%} & 80\% & 85\% & $\ge$75\% & \textbf{11.7\%} {\scriptsize(306r)} \\
\rowcolor{softrow}Plat. & Exact 43 (s0) & \textbf{50\%} & --- & --- & --- & $\ge$72\% & \textbf{$\approx$30.6\%} {\scriptsize($\ge$675r)} \\
\midrule
\multicolumn{8}{@{}l}{\textit{Individual necessary Scores-only lower bounds per task (Full's seed-0 exact 43 set)}} \\
\multicolumn{2}{@{}l}{DROP (8 cert.; $n{=}250$)} & 125 & \multicolumn{3}{r}{Scores min.\ rows:} & \textbf{179} & 71.6\% \\
\multicolumn{2}{@{}l}{SQuAD (7 cert.; $n{=}250$)} & 125 & \multicolumn{3}{r}{Scores min.\ rows:} & \textbf{137} & 54.8\% \\
\multicolumn{2}{@{}l}{HotpotQA (14 cert.; $n{=}250$)} & 125 & \multicolumn{3}{r}{Scores min.\ rows:} & 111 & 44.4\% \\
\multicolumn{2}{@{}l}{TabFact / SVAMP / GSM8K} & 400 & \multicolumn{3}{r}{Scores min.\ rows:} & 26 / 26 / 15 & 13 / 9 / 5\% \\
\bottomrule
\end{tabular}%
}
\caption{Equal-target minimum uniform review budget $C_m(K)$ (evaluated 5\% online grid; QBC = QBC margin; $\mathrm{Sep}B^*$ on 1\% integer grid). Under any real-valued common fraction $b$ ($R(b)=\sum_j\lceil b n_j\rceil$), Scores-only requires $\ge$1,673 allocated rows ($\ge$8.4\% saved) for any 43 PlatinumBench reversals, $\ge$2,189 ($\ge$30.0\%, $\ge$657r) for Full's exact seed-0 43 set ($b>178/250$), and $\ge$2,099 ($\ge$19.5\%) for any 60 MMLU reversals. Bottom rows show individual necessary per-task lower bounds (necessary for any shared schedule).}
\label{tab:app-cost}
\end{table}

\paragraph{Archival external probes and soundness summary.}
Table~\ref{tab:app-ext4pt} details our three archival external probes (\texttt{NQ301}, \texttt{MIFE-EN}, \texttt{IFBench}) alongside the complete determinism and binary-$k_i{=}2$ soundness audit.
On \texttt{NQ301} (multi-reference QA, $n{=}301, M{=}12, 4.55$ unique answers/row, 57 eligible pairs, $F{=}20$), 50\% $\mathrm{Sep}B^*{=}0$ while $\mathrm{Sep}E^*{=}4$, and only \texttt{Full} and \texttt{EquiCert-Simple} certify a reversal (1.0 each vs.\ 0.0 for all baselines; 7.0 vs.\ 5.0 at 75\%).
On free-form instruction following (\texttt{MIFE-EN}: 16.71/17 unique/row, 98.3\%; \texttt{IFBench}: 44.42/47, 94.5\%), determinism holds (0 violations), yet literal string equality degenerates to near-singletons so $\mathrm{Sep}E^*{=}0$ at 50\% (verified on \texttt{IFBench} under both unrestricted and monotone $0{\to}1$ relaxation bounds) and EquiCert safely abstains with 0 false decisions.
Finally, on WMT23, removing source-issue spans keeps both 50\% ceilings at 0 while shifting minimum single-pair proof cost from 254 to 255/460 on EN--DE and 856 to 854/1,177 on ZH--EN ($F: 5\to 4$).

\begin{table}[!b]
\centering
\resizebox{\linewidth}{!}{%
\begin{tabular}{@{}lrrrrrr@{}}
\toprule
\textbf{Archival external panel} & \textbf{$n$ / $M$} & \textbf{Uniq./row} & \textbf{$F$} & \textbf{Budget} & \textbf{Scores / QBC} & \textbf{Full / Simp.} \\
\midrule
NQ301 (multi-ref.\ QA) & 301 / 12 & 4.55 & 20 & 50\% & 0.0 / 0.0 & \textbf{1.0} / \textbf{1.0} \\
NQ301 & 301 / 12 & 4.55 & 20 & 75\% & 5.0 / 5.3 & \textbf{7.0} / \textbf{7.0} \\
NQ301 & 301 / 12 & 4.55 & 20 & 90\% & 15.7 / 16.3 & \textbf{16.7} / 15.0 \\
\midrule
MIFE-EN (open gen.) & 541 / 17 & 16.71 & 3 & 50\% & 0.0 / 0.0 & 0.0 / 0.0 \\
IFBench (open gen.) & 294 / 47 & 44.42 & 21 & 50\% & 0.0 / 0.0 & 0.0 / 0.0 \\
\midrule
\multicolumn{7}{@{}l}{\textit{Primary soundness audit (74 tasks; 174,539 cells): 0 det.\ violations; 1 binary task}} \\
\multicolumn{7}{@{}l}{\textit{(\textnormal{\texttt{chaos-alphanli}}, 0 parse failures); 14 open-set tasks ($k{=}0$); 66 multi-ref.\ SQuAD items.}} \\
\bottomrule
\end{tabular}%
}
\caption{Archival external probes (3-seed means; 0 determinism violations and 0 false decisions across all panels; verified $\mathrm{Sep}E^*{=}0$ at 50\% on IFBench under both unrestricted and monotone bounds) and primary soundness audit summary.}
\label{tab:app-ext4pt}
\end{table}

\paragraph{Complete sensitivity sweep and 10-seed stability.}
Table~\ref{tab:app-sens} lists every configuration tested in our zero-tuning and 1D sensitivity audit (seeds 0--2) alongside full 10-seed stability (seeds 0--9).
Stripping all tuned weights, exponents, and caps (\texttt{EquiCert-Simple}, Algorithm~2) achieves \textbf{80.0$\pm$1.05} (MMLU-Redux) and \textbf{43.2$\pm$0.63} (PlatinumBench, slightly exceeding frozen 43.0) over 10 seeds.
Every one of the 20 perturbations across pool cap ($16\text{--}\text{all}$), deficit exponent ($1.0\text{--}2.0$), cost exponent ($1.0\text{--}2.0$), packing bonus ($0\text{--}5$), and batch size ($1\text{--}10\%$) remains inside a flat \textbf{80--82} / \textbf{38--45} plateau (ChaosNLI 2.0 everywhere)---at least +7.3 above QBC on MMLU and +9.0 above QBC (+12.0 above $B^*=26$) on PlatinumBench.
Notably, coarser 10\% batching runs in just 0.22~s/seed while reaching 81.0 / 45.0, confirming robustness to batch granularity as well.

\paragraph{Custodian--auditor deployment protocol and four-condition co-occurrence.}
EquiCert targets evaluation ecosystems where four real-world constraints co-occur:
\textbf{(1)~Why raw or named answers remain withheld:} releasing named canonical answers alongside public old scores deterministically exposes plaintext accepted answers on every item solved by at least one model---\textbf{96.4\%} of MMLU-Redux (5,361/5,559), \textbf{95.0\%} of PlatinumBench (2,910/3,062), \textbf{86.2\%} of ChaosNLI (4,003/4,645), \textbf{70.3\%} of WANLI (3,401/4,835), and \textbf{97.3--97.7\%} of TACRED---permanently contaminating private held-out test sets such as \emph{Humanity's Last Exam} private splits~\citep{phan-etal-2026-hle}, \emph{FrontierMath}~\citep{glazer-etal-2025-frontiermath}, \emph{LiveBench}~\citep{white-etal-2025-livebench}, and Scale AI SEAL leaderboards; licensed corpora (e.g., LDC-licensed TACRED; \citealp{alt-etal-2020-tacred,stoica-etal-2021-retacred}) and commercial API terms further restrict bulk output redistribution, while raw caches weigh \textbf{44.54~MB} on PlatinumBench (28,479$\times$ larger than the 1,564~B Full packet) and \textbf{9.11~MB} on MMLU-Redux.
\textbf{(2)~Why holding frozen responses still incurs paid regrading:} retaining raw completions avoids \emph{re-generating} model outputs, \emph{not} paying for item verification, reference repair, or judge re-execution. In expert-curated revisions such as \emph{HLE-Verified}~\citep{zhai-etal-2026-hle-verified}, PlatinumBench, MMLU-Redux, TACREV/Re-TACRED, and TREC/NIST relevance pooling, domain experts must inspect each audited item and adjudicate uncredited answers to determine revised validity $r_i$ and grades $y_{im}$; EquiCert lets custodians audit only $S\subset[n]$ (saving 23.2--39.5\% of reviewed rows on headline $K{=}43/60$ targets, and 11.7--39.5\% across Table~\ref{tab:app-cost}) rather than re-annotating all $n$ items up front. Likewise, short-answer LLM judges (e.g., HLE judge models, rubric-based clinical/QA judges, and judge-version upgrades; \citealp{ali2026judge}) incur paid API calls per distinct answer even on frozen responses, where EquiCert's canonical deduplication eliminates 88.9--96.7\% of naive $M{\times}n$ calls.
\textbf{(3)~Why deterministic certificates beat statistical CIs:} on finite domain benchmarks with hundreds to thousands of model pairs, Table~\ref{tab:app-stat-ci} shows statistical CIs fail on \emph{both} error rate and recall---unadjusted 95\% CIs emit severe false reversals (70.3\% FDR MMLU; 13.2--14.0\% PlatinumBench; 87.0\% when asymptotic normal CIs are conditioned on small unequal-row blocks), while valid BH-FDR ($q{=}0.05$) and Bonferroni FWER ($\alpha{=}0.05$) bounds (FPC-normal, exact without-replacement Hoeffding--Serfling, and \citealp{waudby-smith-ramdas-2020-confidence} WoR-EB confidence sequences) certify only \textbf{0.0/94} on MMLU, \textbf{0.0--0.3/104} on PlatinumBench, and \textbf{0.0--3.7/18} even on $n{=}22{,}631$ Re-TACRED-dev (0.0--0.3 at 25\%), because random sampling cannot exploit zero-variance equality constraints or deterministic active targeting.
\textbf{(4)~Co-occurrence and protocol:} conditions (1)--(3) hold jointly on private frontier leaderboards undergoing expert verification or judge upgrades (HLE private split / HLE-Verified, Scale SEAL, FrontierMath) and licensed/regulated corpus audits (LDC-TACRED / Re-TACRED, NIST/TREC). Concretely, the custodian publishes a versioned public bundle (item IDs, roster order, old scorecard $c_{im}$, \texttt{single\_old}, $k_i$, canonicalizer version, plus One-flag or lossless Full packet); external auditors run Algorithm~1 or~2 locally to request batch $B$, the custodian regrades only distinct answers on $i\in B$ and returns $(r_i, y_{i1},\dots,y_{iM})$, and the decoupled verifier updates $(L_p, U_p)$ while asserting zero determinism violations. Whenever answer identities may be shared and revised keys are public, named options (2,801~B $\to$ 94/94 offline on MMLU-Redux) should be preferred; anonymous partitions provide no formal privacy guarantee.

\paragraph{Release-permission matrix and unique-answer judge cost.}
Table~\ref{tab:app-cost-perm} contrasts all five archival disclosure levels by payload size, plaintext gold-answer exposure, offline public-key errata recovery, and half-budget online recall, alongside the complete 4-suite unique-answer judge-call deduplication audit.
Across MMLU-Redux ($M{=}14$), PlatinumBench ($M{=}24$), ChaosNLI ($M{=}5$), and WANLI ($M{=}5$), items average only 1.55, 1.83, 1.66, and 1.39 distinct canonical answers per row---cutting naive $M{\times}n$ grading by \textbf{88.9\%}, \textbf{92.4\%}, \textbf{66.7\%}, and \textbf{72.2\%}.
At 50\% paid rows, EquiCert actually incurs \emph{fewer} unique judge calls than both QBC margin and Answer disagreement (5,510 vs.\ 5,544 / 5,569 on MMLU; 3,798 vs.\ 3,847 / 3,866 on PlatinumBench), and when every method is strictly matched to EquiCert's unique-call budget (allowing Scores-only and Uniform to purchase extra rows), \texttt{EquiCert (Full)} and \texttt{EquiCert-Simple} retain a +13.0 to +14.3 reversal advantage over Scores-only.

\paragraph{Controlled partial disclosure and sub-roster scaling.}
Table~\ref{tab:app-partial-roster} gives exact numerical trajectories for Figure~\ref{fig:app-4pt}a--b.
Under controlled random disclosure of ambiguous equality blocks (0--100\%, 10 repeats), \emph{Fixed-Scores} barely moves on MMLU ($64.0\to 65.0$) and is identically stuck at $20.0$ on PlatinumBench, while \emph{Fixed-Full} exhibits Proposition~\ref{prop:threshold}'s sharp threshold cliff---staying flat at $14.0$ on PlatinumBench all the way through 75\% disclosure before jumping to $43.0$ at 100\%.
Only \emph{Replanned} extracts smooth gains at every disclosure level ($64.0\to 82.0$ and $20.0\to 43.0$).
Across tested roster sizes, mean recall gains of Full equality over online Scores range from +22.1 to +70.1~pp on PlatinumBench and from +13.4 to +19.1~pp on MMLU-Redux; Full also exceeds the separate-pair ceiling $\mathrm{Sep}B^*$ at every tested size on PlatinumBench (whereas $\mathrm{Sep}B^*$ is already 100\% on MMLU-Redux). At the complete roster sizes ($M{=}24$ and $M{=}14$), the recall gaps between Full and One-flag are 10.5 and 4.2~pp, respectively.

\begin{table*}[t]
\centering
\footnotesize
\setlength{\tabcolsep}{5.0pt}
\renewcommand{\arraystretch}{0.94}
\resizebox{\textwidth}{!}{%
\begin{tabular}{@{}lrrrrrr@{}}
\toprule
\textbf{Configuration (50\% shared budget)} & \textbf{MMLU Pos.$\uparrow$} & \textbf{MMLU All$\uparrow$} & \textbf{Plat.\ Pos.$\uparrow$} & \textbf{Plat.\ All$\uparrow$} & \textbf{Chaos Pos.} & \textbf{CPU (s/seed)} \\
\midrule
\multicolumn{7}{@{}l}{\textit{Part A: Complete 20-configuration zero-tuning \& 1D hyperparameter sensitivity sweep (seeds 0--2; mean $\pm$ SD)}} \\
\rowcolor{frozenrow}\texttt{pack\_width} \textbf{(frozen: $K{=}48, \gamma{=}1.6, \beta{=}1.3, +3, 5\%$)} & \textbf{82.00}\sd{0.00} & 3886.0 & \textbf{43.00}\sd{0.00} & 1886.0 & 2.0 & 0.39 \\
\texttt{pack\_unit\_exponents} (unit $\gamma{=}\beta{=}1$, no cap/shift/floor, $+1$) & 81.00\sd{0.00} & 3883.0 & 39.33\sd{2.89} & 1882.7 & 2.0 & 0.62 \\
\rowcolor{softrow}\texttt{EquiCert-Simple} \textbf{(Algorithm~2: zero tuned constants)} & \textbf{80.00}\sd{1.00} & 3886.7 & \textbf{43.33}\sd{0.58} & 1880.3 & 2.0 & 0.68 \\
Pool cap $K=16$ & 80.00\sd{0.00} & 3887.0 & 39.00\sd{0.00} & 1886.0 & 2.0 & 0.27 \\
Pool cap $K=24$ & 82.00\sd{0.00} & 3885.0 & 41.00\sd{0.00} & 1888.0 & 2.0 & 0.29 \\
Pool cap $K=96$ & 82.00\sd{0.00} & 3886.0 & 40.00\sd{0.00} & 1883.0 & 2.0 & 0.50 \\
Pool cap $K=\text{all}$ (no truncation) & 82.00\sd{0.00} & 3886.0 & 40.00\sd{0.00} & 1883.0 & 2.0 & 0.59 \\
Deficit exponent $\gamma=1.0$ & 81.00\sd{0.00} & 3898.0 & 43.00\sd{0.00} & 1888.0 & 2.0 & 0.40 \\
Deficit exponent $\gamma=1.3$ & 81.00\sd{0.00} & 3884.0 & 43.00\sd{0.00} & 1887.0 & 2.0 & 0.38 \\
Deficit exponent $\gamma=2.0$ & 80.00\sd{0.00} & 3867.0 & 39.00\sd{0.00} & 1883.0 & 2.0 & 0.38 \\
Cost exponent $\beta=1.0$ & 82.00\sd{0.00} & 3891.0 & 38.00\sd{0.00} & 1881.0 & 2.0 & 0.37 \\
Cost exponent $\beta=1.6$ & 82.00\sd{0.00} & 3887.0 & 40.00\sd{0.00} & 1890.0 & 2.0 & 0.38 \\
Cost exponent $\beta=2.0$ & 82.00\sd{0.00} & 3878.0 & 39.00\sd{0.00} & 1887.0 & 2.0 & 0.40 \\
Packing bonus $+0$ & 82.00\sd{0.00} & 3889.0 & 42.00\sd{0.00} & 1889.0 & 2.0 & 0.38 \\
Packing bonus $+1$ & 82.00\sd{0.00} & 3886.0 & 43.00\sd{0.00} & 1887.0 & 2.0 & 0.38 \\
Packing bonus $+2$ & 82.00\sd{0.00} & 3886.0 & 43.00\sd{0.00} & 1886.0 & 2.0 & 0.38 \\
Packing bonus $+5$ & 82.00\sd{0.00} & 3886.0 & 43.00\sd{0.00} & 1886.0 & 2.0 & 0.39 \\
Batch size $1\%$ ($b=\lceil 0.01n\rceil$) & 82.00\sd{0.00} & 3872.0 & 44.00\sd{0.00} & 1892.0 & 2.0 & 1.63 \\
Batch size $2\%$ ($b=\lceil 0.02n\rceil$) & 81.00\sd{0.00} & 3882.0 & 41.00\sd{0.00} & 1890.0 & 2.0 & 0.87 \\
Batch size $10\%$ ($b=\lceil 0.10n\rceil$) & 81.00\sd{0.00} & 3853.0 & \textbf{45.00}\sd{0.00} & 1878.0 & 2.0 & 0.22 \\
\midrule
\multicolumn{7}{@{}l}{\textit{Part B: 10-seed stability verification (seeds 0--9; mean $\pm$ SD [min, max]; tasks with varying tie-broken row sets)}} \\
\rowcolor{frozenrow}\textbf{EquiCert: Full (frozen)} & \textbf{82.00}\sd{0.00} {\scriptsize[82,82]} & {\scriptsize 43/57 var.} & \textbf{43.00}\sd{0.00} {\scriptsize[43,43]} & {\scriptsize 12/14 var.} & 2.0 & 0.39 \\
\textbf{EquiCert-Simple (0-tune)} & 80.00\sd{1.05} {\scriptsize[79,82]} & {\scriptsize 50/57 var.} & \textbf{43.20}\sd{0.63} {\scriptsize[42,44]} & {\scriptsize 14/14 var.} & 2.0 & 0.68 \\
EquiCert: One-flag & 77.10\sd{1.45} {\scriptsize[75,78]} & {\scriptsize 45/57 var.} & 31.50\sd{0.97} {\scriptsize[30,33]} & {\scriptsize 14/14 var.} & 2.0 & 0.37 \\
EquiCert: Scores only & 65.00\sd{1.05} {\scriptsize[64,66]} & {\scriptsize 46/57 var.} & 20.00\sd{0.00} {\scriptsize[20,20]} & {\scriptsize 11/14 var.} & 0.0 & 0.35 \\
QBC margin & 72.30\sd{0.48} {\scriptsize[72,73]} & {\scriptsize 54/57 var.} & 28.00\sd{0.00} {\scriptsize[28,28]} & {\scriptsize 14/14 var.} & 2.0 & --- \\
Answer disagreement & 71.60\sd{0.52} {\scriptsize[71,72]} & {\scriptsize 52/57 var.} & 29.00\sd{0.00} {\scriptsize[29,29]} & {\scriptsize 13/14 var.} & 2.0 & --- \\
\bottomrule
\end{tabular}%
}
\caption{Complete 20-configuration 1D hyperparameter sensitivity sweep (Part~A) and 10-seed stability verification (Part~B) across all 74 primary tasks (single-threaded CPU runtime per seed).}
\label{tab:app-sens}
\end{table*}

\begin{table*}[t]
\centering
\footnotesize
\setlength{\tabcolsep}{4.0pt}
\renewcommand{\arraystretch}{0.94}
\resizebox{\textwidth}{!}{%
\begin{tabular}{@{}lrrrrr|lrrrr@{}}
\toprule
\multicolumn{6}{@{}c|}{\textbf{Release-Permission Matrix (50\% rows; MMLU offline errata)}} & \multicolumn{5}{c@{}}{\textbf{Unique-Answer Judge-Call Deduplication \& Matched Budget}} \\
\cmidrule(r){1-6}\cmidrule(l){7-11}
\textbf{Archival tier} & \textbf{MMLU Pos.} & \textbf{MMLU B} & \textbf{Plat.\ Pos.} & \textbf{Plat.\ B} & \textbf{Gold leak / Offl.} & \textbf{Method / Metric} & \textbf{MMLU} & \textbf{Platinum} & \textbf{ChaosNLI} & \textbf{WANLI} \\
\midrule
Scores only & 64.7 & 0 & 20.0 & 0 & 0\% / 12 & Naive $M{\times}n$ evals & 77,826 & 73,488 & 23,225 & 24,175 \\
One-flag (1-bit min.) & 78.0 & 249 & 31.3 & 122 & 0\% / --- & Mean uniq.\ ans./row & 1.55 / 14 & 1.83 / 24 & 1.66 / 5 & 1.39 / 5 \\
\rowcolor{frozenrow}\textbf{Full eq.\ (recommended)} & \textbf{82.0} & \textbf{1,287} & \textbf{43.0} & \textbf{1,564} & \textbf{0\% / 30} & Dedup.\ judge saving & \textbf{88.9\%} & \textbf{92.4\%} & \textbf{66.7\%} & \textbf{72.2\%} \\
Named canon.\ answers & 82.0 & 2,801 & 43.0 & open str. & 96.4/95.0\% / 94 & 50\%-row calls: Full & \textbf{5,510} {\scriptsize(7.1\%)} & \textbf{3,798} {\scriptsize(5.2\%)} & 4,846 & 4,248 \\
Raw model outputs & 82.0 & 9.11~MB & 43.0 & 44.54~MB & 96.4/95.0\% / 94 & 50\%-row calls: QBC / Ans. & 5,544 / 5,569 & 3,847 / 3,866 & 4,904 & 4,300 \\
\cmidrule(r){1-6}\cmidrule(l){7-11}
\multicolumn{6}{@{}l|}{\textit{Gold leak = fraction of items with $\ge 1$ old hit (accepted plaintext exposed if named);}} & Matched Pos.: Uniform & 5.3\sd{2.1} & 0.0\sd{0.0} & --- & --- \\
\multicolumn{6}{@{}l|}{\textit{86.2\% ChaosNLI, 70.3\% WANLI. Raw Platinum = 44.54~MB (28,479$\times$ Full packet).}} & Matched Pos.: Sc / QBC / Ans. & 69.0 / 73.3 / 70.3 & 28.7 / 28.0 / 29.0 & --- & --- \\
\multicolumn{6}{@{}l|}{\textit{MMLU named wrong-answer payload: 22,238 bits = 2,801~B; matched judge calls: 5,510 / 3,798.}} & \cellcolor{softrow}\textbf{Matched Pos.: Full / Simp.} & \cellcolor{softrow}\textbf{82.0} / \textbf{79.7} & \cellcolor{softrow}\textbf{43.0} / \textbf{42.7} & \cellcolor{softrow}--- & \cellcolor{softrow}--- \\
\bottomrule
\end{tabular}%
}
\caption{Release-permission tradeoff across archival disclosure tiers (left) and complete 4-suite unique-answer judge-call deduplication and strictly matched judge-call comparison (right).}
\label{tab:app-cost-perm}
\end{table*}

\begin{table*}[t]
\centering
\footnotesize
\setlength{\tabcolsep}{3.8pt}
\renewcommand{\arraystretch}{0.95}
\resizebox{\textwidth}{!}{%
\begin{tabular}{@{}lrrrrr|lrrrrrr@{}}
\toprule
\multicolumn{6}{@{}c|}{\textbf{Controlled Partial Block Disclosure (50\% budget; 10 repeats)}} & \multicolumn{7}{c@{}}{\textbf{Sub-Roster Scaling (50\% budget; 15 draws/reduced $M$)}} \\
\cmidrule(r){1-6}\cmidrule(l){7-13}
\textbf{Suite / Frac.} & \textbf{Edge\%} & \textbf{Fix.\ Sc} & \textbf{Fix.\ Full} & \textbf{Replan.} & \textbf{$\Delta$ Rep.} & \textbf{Suite / $M$} & \textbf{$\bar{F}$} & \textbf{Scores} & \textbf{$\mathrm{Sep}B^*$} & \textbf{1-flag} & \textbf{Full} & \textbf{$\Delta$ vs.\ Sc} \\
\midrule
MMLU 0\% & 0.0\% & 64.0\sd{0.0} & 38.0\sd{0.0} & 64.0\sd{0.0} & +0.0 & Plat.\ $M{=}4$ & 2.7 & 21.5\% & 21.5\% & 82.7\% & \textbf{91.7\%}\sd{16.7} & +70.1~pp \\
MMLU 10\% & 9.9\% & 64.2\sd{0.4} & 38.4\sd{0.7} & 68.4\sd{2.6} & +4.2 & Plat.\ $M{=}8$ & 11.1 & 25.3\% & 25.3\% & 57.4\% & \textbf{66.1\%}\sd{19.8} & +40.8~pp \\
MMLU 25\% & 24.7\% & 64.4\sd{0.5} & 40.1\sd{1.2} & 73.0\sd{3.1} & +8.6 & Plat.\ $M{=}12$ & 25.7 & 30.3\% & 30.9\% & 42.9\% & \textbf{56.4\%}\sd{7.6} & +26.1~pp \\
MMLU 50\% & 49.8\% & 64.9\sd{0.3} & 44.0\sd{3.2} & 77.6\sd{1.1} & +12.7 & Plat.\ $M{=}16$ & 45.5 & 27.0\% & 30.5\% & 39.9\% & \textbf{49.6\%}\sd{6.6} & +22.7~pp \\
MMLU 75\% & 74.9\% & 65.0\sd{0.0} & 51.8\sd{2.4} & 79.7\sd{1.4} & +14.7 & Plat.\ $M{=}24$ & 104.0 & 19.2\% & 26.9\% & 30.8\% & \textbf{41.3\%}\sd{0.0} & +22.1~pp \\
MMLU 100\% & 100.0\% & 65.0\sd{0.0} & \textbf{82.0}\sd{0.0} & \textbf{82.0}\sd{0.0} & +17.0 & \multicolumn{7}{c@{}}{\rule{0pt}{0pt}\hrulefill} \\
\cmidrule(r){1-6}
Plat.\ 0\% & 0.0\% & 20.0\sd{0.0} & 14.0\sd{0.0} & 20.0\sd{0.0} & +0.0 & MMLU $M{=}4$ & 5.8 & 84.9\% & 100.0\% & 96.6\% & \textbf{98.3\%}\sd{4.5} & +13.4~pp \\
Plat.\ 10\% & 9.5\% & 20.0\sd{0.0} & 14.0\sd{0.0} & 24.5\sd{1.6} & +4.5 & MMLU $M{=}8$ & 28.7 & 76.1\% & 100.0\% & 89.1\% & \textbf{92.3\%}\sd{3.5} & +16.2~pp \\
Plat.\ 25\% & 25.1\% & 20.0\sd{0.0} & 14.0\sd{0.0} & 28.5\sd{1.1} & +8.5 & MMLU $M{=}12$ & 68.2 & 71.4\% & 100.0\% & 84.6\% & \textbf{87.3\%}\sd{2.9} & +15.8~pp \\
Plat.\ 50\% & 49.6\% & 20.0\sd{0.0} & 14.0\sd{0.0} & 30.7\sd{1.9} & +10.7 & MMLU $M{=}14$ & 94.0 & 68.1\% & 100.0\% & 83.0\% & \textbf{87.2\%}\sd{0.0} & +19.1~pp \\
Plat.\ 75\% & 75.5\% & 20.0\sd{0.0} & 14.0\sd{0.0} & 34.9\sd{2.4} & +14.9 & \multicolumn{7}{l@{}}{\textit{\scriptsize Full > online Scores at all $M$ on both suites;}} \\
Plat.\ 100\% & 100.0\% & 20.0\sd{0.0} & \textbf{43.0}\sd{0.0} & \textbf{43.0}\sd{0.0} & +23.0 & \multicolumn{7}{l@{}}{\textit{\scriptsize Full > $\mathrm{Sep}B^*$ on Platinum only (MMLU $\mathrm{Sep}B^*{=}100\%$).}} \\
\bottomrule
\end{tabular}%
}
\caption{Complete controlled partial ambiguous-block disclosure trajectories (left; 10 repeats, mean $\pm$ SD) and sub-roster scaling across roster sizes $M$ (right; mean reversal recall \%). We sampled 15 sub-rosters per reduced size and averaged recall over draws with at least one reversal (13 of 15 at $M{=}4$ on PlatinumBench); each complete roster ($M{=}24$ and $M{=}14$) was evaluated once.}
\label{tab:app-partial-roster}
\end{table*}

\paragraph{Cross-domain generalization and pre-registered relation-extraction audit.}
To test whether EquiCert's gains generalize beyond primary MCQ/QA/NLI suites without tuning, Table~\ref{tab:app-cross-gen} reports an apple-to-apple 3-seed comparison of strictly frozen \texttt{pack\_width} and zero-tuning \texttt{EquiCert-Simple} against QBC entropy, QBC margin, Answer disagreement, and Uniform (all scored by the same Full equality verifier) across:
(i) all six non-primary archival positive-reversal panels (\texttt{LLMJudge}, \texttt{TREC DL19/20/22/23}, \texttt{NQ301}; 526 reversals, 0 determinism violations), and
(ii) a brand-new, strictly pre-registered relation-extraction audit on 49 real NLP models across 42 relation classes from LDC-licensed TACRED~\citep{alt-etal-2020-tacred} under two independent published revisions: \textbf{TACREV} (936 test / 1,590 dev label repairs, 0 withdrawals) and \textbf{Re-TACRED}~\citep{stoica-etal-2021-retacred} (3,741 test / 4,988 dev label repairs plus 2,091 / 3,047 real item withdrawals, 13.5\%, mapping the four renamed relation tags \texttt{org:*\_of\_headquarters}$\to$\texttt{org:*\_of\_branch} and \texttt{per:alternate\_names}$\to$\texttt{per:identity}).
Whereas Alt et al.\ and Stoica et al.\ primarily report micro-$F_1$ excluding \texttt{no\_relation}, we evaluate exact 42-class per-item match accuracy to directly test EquiCert's linear additive model ($m{=}10$, strict $>1$~pp margin; 0 determinism violations and 0 false decisions across all runs).
Across the 49 models, raw prediction logs weigh 69.4~MB (test) and 101.6~MB (dev) and publishing named answers alongside old scores leaks plaintext gold labels on 97.7\% and 97.3\% of items; lossless Full equality packets take 34.9~KB / 55.7~KB (1,823--1,990$\times$ smaller), One-flag takes just 685~B / 1,088~B, and canonical deduplication averages 1.61 / 1.66 unique answers per row (96.6--96.7\% judge-call saving).
On TACREV ($F{=}0$ at $>1$~pp), Full, Simple, and One-flag exclude all 404/404 and 484/484 eligible pairs at 50\% vs.\ 0 for Scores-only.
On Re-TACRED ($F{=}1$ test, $18$ dev), Scores-only's omniscient separate-pair oracle ($\mathrm{Sep}B^*$) remains \textbf{0/19} through 75\% budget (0/404 and 0/484 pairs decided online), whereas Full and One-flag certify 15/19 at 50\% and 17/19 at 75\% (Uniform stays 0/19 throughout).
Because 56.8\% of TACRED test and 53.4\% of dev rows are unanimous across all 49 models (leaving only 43.2\% / 46.6\% non-unanimous rows), 50\% budget allows every disagreement-biased selector on Full equality to buy all non-unanimous rows and saturate at 15/19; in the genuinely budget-constrained \textbf{25\%} regime below that threshold, frozen \texttt{pack\_width} (1.0 test, 6.0 dev) and zero-tuning \texttt{EquiCert-Simple} (1.0 test, 7.0 dev) beat QBC-E (0.0, 0.0), QBC-M (0.0, 0.3), and Answer disagreement (0.0, 0.0).
Pooled at 50\% budget across all 31 positive tasks/panels spanning six domains (745 reversals; Table~\ref{tab:app-cross-gen}, Part~C), \texttt{pack\_width} achieves \textbf{13W/18T/0L} (+27.47~pp micro, +12.17~pp macro, 95\% CI [+3.93, +52.18], sign $p{=}0.00024$) and \texttt{EquiCert-Simple} achieves \textbf{12W/19T/0L} (+28.95~pp micro, +11.35~pp macro, CI [+4.01, +55.38], $p{=}0.00049$) vs.\ QBC entropy, with zero losses on any task or panel.
TREC DL20 contributes 163 of the 204.67 additional confirmations (79.6\%).
In a post-hoc sensitivity analysis (Table~\ref{tab:app-cross-gen}, Part~C), omitting DL20 leaves a micro-average gain of +8.28~pp (95\% task-bootstrap interval [+3.07, +19.05]; macro +10.33~pp; \texttt{Simple} +8.15~pp, macro +9.32~pp), and omitting all five retrieval panels leaves +10.74~pp [+3.85, +16.93] (macro +8.90~pp; \texttt{Simple} +10.04~pp).
Across all 31 single-task omissions, the micro gain spans 8.28--38.28~pp for \texttt{pack\_width} and 8.15--40.04~pp for \texttt{Simple}; across all six leave-one-source-out removals (Table~\ref{tab:app-loso}, grouping panels that share data or rosters), it spans 10.74--29.80~pp for \texttt{pack\_width} and 10.04--31.80~pp for \texttt{Simple} (omitting DL20 from the eight external panels alone yields +5.61~pp [+0.84, +27.27], $N{=}7, F{=}303$).

\begin{table}[!h]
\centering
\resizebox{\linewidth}{!}{%
\begin{tabular}{@{}lrrr@{}}
\toprule
\textbf{Omitted source group} & \textbf{Rem.\ $N$ / $F$} & \textbf{\textnormal{\texttt{pack\_width}} $\Delta$} & \textbf{\textnormal{\texttt{Simple}} $\Delta$} \\
\midrule
MMLU-Redux (16 tasks) & 15 / 651 & +29.80~pp & +31.80~pp \\
PlatinumBench (6 tasks) & 25 / 641 & +29.75~pp & +31.41~pp \\
ChaosNLI (1 task) & 30 / 743 & +27.55~pp & +29.03~pp \\
\rowcolor{softrow}Retrieval (5 panels) & 26 / 239 & +10.74~pp & +10.04~pp \\
NQ301 (1 panel) & 30 / 725 & +28.09~pp & +29.61~pp \\
Re-TACRED (test + dev) & 29 / 726 & +28.19~pp & +29.71~pp \\
\bottomrule
\end{tabular}%
}
\caption{Post-hoc leave-one-source-out sensitivity at 50\% budget (micro-average recall gain vs.\ QBC entropy, 3-seed means; retrieval drops LLMJudge and TREC DL19/20/22/23 together).}
\label{tab:app-loso}
\end{table}

\begin{table*}[t]
\centering
\footnotesize
\setlength{\tabcolsep}{3.5pt}
\renewcommand{\arraystretch}{0.93}
\resizebox{\textwidth}{!}{%
\begin{tabular}{@{}lrrrrrrrrrrrr@{}}
\toprule
\textbf{Panel / Revision} & \textbf{$n$ / $M$} & \textbf{Elig. / $F$} & \textbf{Bud.} & \textbf{$\mathrm{Sep}B^*$} & \textbf{$\mathrm{Sep}E^*$} & \textbf{Full} & \textbf{Simple} & \textbf{1-flag} & \textbf{Scores} & \textbf{QBC-E} & \textbf{QBC-M} & \textbf{Ans. / Unif.} \\
\midrule
\multicolumn{13}{@{}l}{\textit{Part A: All six non-primary archival positive-reversal panels (3-seed means; 0 determinism violations, 0 false decisions)}} \\
LLMJudge (IR) & 25 / 24 & 239 / 10 & 50\% / 75\% & 0 / 0 & 3 / 10 & \textbf{1.0} / \textbf{4.0} & 0.0 / 0.7 & --- & --- & 0.0 / 3.0 & 0.0 / 2.0 & 0.0,0.0 / 2.7,0.3 \\
TREC DL19 (IR) & 43 / 61 & 1697 / 213 & 50\% / 75\% & 0 / 10 & 58 / 213 & 1.0 / 31.0 & \textbf{2.7} / 24.7 & --- & --- & 0.0 / 31.0 & 0.0 / 27.0 & 0.0,0.0 / \textbf{34.0},4.3 \\
TREC DL20 (IR) & 54 / 83 & 3173 / 242 & 50\% / 75\% & 240 / 241 & 242 / 242 & 173.0 / 232.0 & \textbf{184.7} / \textbf{232.7} & --- & --- & 10.0 / 77.0 & 0.0 / 107.3 & 5.0,0.3 / 141.0,9.3 \\
TREC DL22 (IR) & 76 / 24 & 270 / 18 & 50\% / 75\% & 18 / 18 & 18 / 18 & \textbf{6.0} / 14.0 & 5.0 / \textbf{14.7} & --- & --- & 0.0 / 2.0 & 0.0 / 2.0 & 0.0,0.0 / 2.0,0.7 \\
TREC DL23 (IR) & 82 / 24 & 264 / 23 & 50\% / 75\% & 23 / 23 & 23 / 23 & 11.0 / \textbf{23.0} & \textbf{12.3} / \textbf{23.0} & --- & --- & 3.0 / 8.0 & 2.0 / 14.3 & 3.0,0.0 / 16.0,1.0 \\
NQ301 (QA) & 301 / 12 & 57 / 20 & 50\% / 75\% & 0 / 1 & 4 / 17 & \textbf{1.0} / \textbf{7.0} & \textbf{1.0} / \textbf{7.0} & --- & --- & 0.0 / 6.0 & 0.0 / 5.7 & 0.0,0.0 / 6.7,0.0 \\
\midrule
\multicolumn{13}{@{}l}{\textit{Part B: Pre-registered independent relation-extraction validation (TACRED $\to$ TACREV \& Re-TACRED; 42 classes, 13.5\% wd., 3 seeds)}} \\
TACREV-test (All$\uparrow$) & 15509 / 49 & 404 / 0 & 50\% & 0 & 0 & \textbf{404.0} & \textbf{404.0} & \textbf{404.0} & 0.0 & 404.0* & 404.0* & 404.0* / 0.0 \\
TACREV-dev (All$\uparrow$) & 22631 / 49 & 484 / 0 & 50\% & 0 & 0 & \textbf{484.0} & \textbf{484.0} & \textbf{484.0} & 0.0 & 484.0* & 484.0* & 484.0* / 0.0 \\
\rowcolor{softrow}Re-TACRED-test & 15509 / 49 & 404 / 1 & 25\% & 0 & 1 & \textbf{1.0} & \textbf{1.0} & \textbf{1.0} & 0.0 & 0.0 & 0.0 & 0.0 / 0.0 \\
Re-TACRED-test & 15509 / 49 & 404 / 1 & 50\% / 75\% & 0 / 0 & 1 / 1 & \textbf{1.0} / \textbf{1.0} & \textbf{1.0} / \textbf{1.0} & \textbf{1.0} / \textbf{1.0} & 0.0 / 0.0 & 1.0 / 1.0 & 1.0 / 1.0 & 1.0,0.0 / 1.0,0.0 \\
\rowcolor{frozenrow}Re-TACRED-dev & 22631 / 49 & 484 / 18 & 25\% & 0 & 18 & 6.0 & \textbf{7.0} & 5.0 & 0.0 & 0.0 & 0.3 & 0.0 / 0.0 \\
Re-TACRED-dev & 22631 / 49 & 484 / 18 & 50\% / 75\% & 0 / 0 & 18 / 18 & \textbf{14.0} / \textbf{16.0} & \textbf{14.0} / \textbf{16.0} & \textbf{14.0} / \textbf{16.0} & 0.0 / 0.0 & 14.0 / 16.0 & 14.0 / 16.0 & 14.0,0.0 / 16.0,0.0 \\
\midrule
\multicolumn{13}{@{}l}{\textit{Part C: Paired task-level meta-analysis at 50\% budget (\textnormal{\texttt{pack\_width}} / \textnormal{\texttt{Simple}} vs.\ QBC entropy; 5,000-resample task bootstrap; exact two-sided sign $p$)}} \\
\textbf{Group ($N$ pos.\ tasks)} & \textbf{Total $F$} & \multicolumn{2}{r}{\textbf{$\Delta$Pos.}} & \multicolumn{2}{r}{\textbf{Micro $\Delta$ (pp)}} & \multicolumn{2}{c}{\textbf{95\% CI (pp)}} & \multicolumn{2}{r}{\textbf{Macro $\Delta$ (pp)}} & \textbf{W/T/L} & \multicolumn{2}{r}{\textbf{Sign-test $p$}} \\
\midrule
MMLU-Redux ($N{=}16$) & 94 & \multicolumn{2}{r}{+10.7 / +8.7} & \multicolumn{2}{r}{+11.35 / +9.22} & \multicolumn{2}{c}{[+1.69, +24.19] / [+1.69, +19.56]} & \multicolumn{2}{r}{+11.46 / +9.90} & 5/11/0 & \multicolumn{2}{r}{0.0625 / 0.0625} \\
PlatinumBench ($N{=}6$) & 104 & \multicolumn{2}{r}{+14.0 / +14.3} & \multicolumn{2}{r}{+13.46 / +13.78} & \multicolumn{2}{c}{[0.00, +21.82] / [0.00, +25.45]} & \multicolumn{2}{r}{+7.19 / +7.78} & 2/4/0 & \multicolumn{2}{r}{0.5000 / 0.5000} \\
Primary combined ($N{=}23$) & 200 & \multicolumn{2}{r}{+24.7 / +23.0} & \multicolumn{2}{r}{+12.33 / +11.50} & \multicolumn{2}{c}{[+4.64, +19.71] / [+4.19, +18.61]} & \multicolumn{2}{r}{+9.85 / +8.91} & 7/16/0 & \multicolumn{2}{r}{0.0156 / 0.0156} \\
Archival external ($N{=}6$) & 526 & \multicolumn{2}{r}{+180.0 / +192.7} & \multicolumn{2}{r}{+34.22 / +36.63} & \multicolumn{2}{c}{[+1.88, +64.06] / [+2.18, +68.53]} & \multicolumn{2}{r}{+25.16 / +24.46} & 6/0/0\,;\,5/1/0 & \multicolumn{2}{r}{0.0312 / 0.0625} \\
All external ($N{=}8$) & 545 & \multicolumn{2}{r}{+180.0 / +192.7} & \multicolumn{2}{r}{+33.03 / +35.35} & \multicolumn{2}{c}{[+1.81, +62.56] / [+2.06, +66.83]} & \multicolumn{2}{r}{+18.87 / +18.35} & 6/2/0\,;\,5/3/0 & \multicolumn{2}{r}{0.0312 / 0.0625} \\
\rowcolor{frozenrow}\textbf{All 6 domains ($N{=}31$)} & \textbf{745} & \multicolumn{2}{r}{\textbf{+204.7 / +215.7}} & \multicolumn{2}{r}{\textbf{+27.47 / +28.95}} & \multicolumn{2}{c}{\textbf{[+3.93, +52.18] / [+4.01, +55.38]}} & \multicolumn{2}{r}{\textbf{+12.17 / +11.35}} & \textbf{13/18/0\,;\,12/19/0} & \multicolumn{2}{r}{\textbf{0.00024 / 0.00049}} \\
\rowcolor{softrow}Excl.\ DL20$^{\dagger}$ ($N{=}30$) & 503 & \multicolumn{2}{r}{+41.7 / +41.0} & \multicolumn{2}{r}{\textbf{+8.28} / +8.15} & \multicolumn{2}{c}{[+3.07, +19.05] / [+3.24, +18.46]} & \multicolumn{2}{r}{+10.33 / +9.32} & 12/18/0\,;\,11/19/0 & \multicolumn{2}{r}{0.00049 / 0.00098} \\
\rowcolor{softrow}Excl.\ retrieval$^{\dagger}$ ($N{=}26$) & 239 & \multicolumn{2}{r}{+25.7 / +24.0} & \multicolumn{2}{r}{\textbf{+10.74} / +10.04} & \multicolumn{2}{c}{[+3.85, +16.93] / [+3.54, +16.17]} & \multicolumn{2}{r}{+8.90 / +8.08} & 8/18/0\,;\,8/18/0 & \multicolumn{2}{r}{0.00781 / 0.00781} \\
\bottomrule
\end{tabular}%
}
\caption{Complete cross-domain generalization audit (Parts~A--B, 3-seed means; all external baselines evaluated with the Full equality verifier; *TACREV All$\uparrow$ shows total exclusions out of 404/484 with 0 false positives) and paired task-level meta-analysis at 50\% budget (\texttt{pack\_width} / \texttt{EquiCert-Simple} vs.\ QBC entropy; Part~C; vs.\ QBC margin: +215.3 / +226.3 reversals, 13/18/0 and 12/19/0, $p{=}0.00024 / 0.00049$). $^{\dagger}$The bottom two Part~C rows (\emph{Excl.\ DL20} and \emph{Excl.\ retrieval}, dropping LLMJudge and TREC DL19/20/22/23) are post-hoc sensitivity analyses. Zero losses occur on any task or panel.}
\label{tab:app-cross-gen}
\end{table*}

\begin{table*}[t]
\centering
\footnotesize
\setlength{\tabcolsep}{4.0pt}
\renewcommand{\arraystretch}{0.94}
\resizebox{\textwidth}{!}{%
\begin{tabular}{@{}lrrrrrrrrrr@{}}
\toprule
 & \multicolumn{3}{c}{\textbf{MMLU-Redux (94 / 4,360)}} & \multicolumn{3}{c}{\textbf{PlatinumBench (104 / 2,389)}} & \multicolumn{2}{c}{\textbf{Chaos (2 / 23)}} & \multicolumn{2}{c}{\textbf{Re-TACRED-dev ($n{=}22{,}631$, 18)}} \\
\cmidrule(lr){2-4}\cmidrule(lr){5-7}\cmidrule(lr){8-9}\cmidrule(l){10-11}
\textbf{Method (50\% budget unless noted; 3-seed means)} & \textbf{TP$\uparrow$} & \textbf{FP$\downarrow$} & \textbf{FDR} & \textbf{TP$\uparrow$} & \textbf{FP$\downarrow$} & \textbf{FDR} & \textbf{TP$\uparrow$} & \textbf{FP$\downarrow$} & \textbf{25\% TP (FP)} & \textbf{50\% TP (FP)} \\
\midrule
\multicolumn{11}{@{}l}{\textit{Statistical CIs on valid uniform sampling without replacement}} \\
Unadjusted 95\% FPC-Normal CI ($\alpha{=}0.05$) & 6.3 & 15.0 & 70.3\% & 15.3 & 2.3 & 13.2\% & 0.7 & 0.0 & 4.7 (0.0) & 7.3 (0.0) \\
BH-FDR ($q{=}0.05$) FPC-Normal CI & 0.0 & 0.0 & 0.0\% & 0.3 & 0.0 & 0.0\% & 0.0 & 0.0 & 0.3 (0.0) & 3.7 (0.0) \\
Bonferroni FWER ($\alpha{=}0.05$) FPC-Normal CI & 0.0 & 0.0 & 0.0\% & 0.3 & 0.0 & 0.0\% & 0.0 & 0.0 & 0.3 (0.0) & 3.0 (0.0) \\
Bonferroni WoR Hoeffding--Serfling (non-asymp.) & 0.0 & 0.0 & 0.0\% & 0.0 & 0.0 & 0.0\% & 0.0 & 0.0 & 0.0 (0.0) & 0.0 (0.0) \\
Unadjusted WoR-EB CS (\citealp{waudby-smith-ramdas-2020-confidence}, $\alpha{=}0.05$) & 0.0 & 0.0 & 0.0\% & 0.0 & 0.0 & 0.0\% & 0.0 & 0.0 & 2.0 (0.0) & 4.7 (0.0) \\
Bonferroni WoR-EB CS (\citealp{waudby-smith-ramdas-2020-confidence}, FWER $0.05$) & 0.0 & 0.0 & 0.0\% & 0.0 & 0.0 & 0.0\% & 0.0 & 0.0 & 0.0 (0.0) & 1.7 (0.0) \\
\midrule
\multicolumn{11}{@{}l}{\textit{Naive statistical CIs on active EquiCert schedules (invalid due to selection bias)}} \\
Active + Unadjusted 95\% FPC-Normal CI & 10.0 & 1.0 & 9.1\% & 37.0 & 6.0 & 14.0\% & 2.0 & 0.0 & --- & --- \\
Active + BH-FDR ($q{=}0.05$) / Bonf.\ FPC-Normal CI & 0.0 / 0.0 & 0.0 & 0.0\% & 10.0 / 5.0 & 0.0 & 0.0\% & 2.0 / 1.0 & 0.0 & --- & --- \\
\midrule
\multicolumn{11}{@{}l}{\textit{Equality-conditioned uniform CIs (given Full equality partition; uniform over unequal rows)}} \\
Eq.-cond.\ Uniform + Bonf.\ FPC-Normal CI & 1.0 & 6.7 & 87.0\% & 0.3 & 0.0 & 0.0\% & 0.0 & 0.0 & --- & --- \\
Eq.-cond.\ Uniform + Bonf.\ WoR-EB CS / Serfling & 0.0 / 0.0 & 0.0 & 0.0\% & 0.0 / 0.0 & 0.0 & 0.0\% & 0.0 / 0.0 & 0.0 & --- & --- \\
\midrule
\rowcolor{frozenrow}\textbf{EquiCert (Full equality, deterministic)} & \textbf{82.0} & \textbf{0.0} & \textbf{0.0\%} & \textbf{43.0} & \textbf{0.0} & \textbf{0.0\%} & \textbf{2.0} & \textbf{0.0} & \textbf{6.0 (0.0)} & \textbf{14.0 (0.0)} \\
\rowcolor{softrow}\textbf{EquiCert-Simple (Algorithm~2, deterministic)} & \textbf{80.0} & \textbf{0.0} & \textbf{0.0\%} & \textbf{43.3} & \textbf{0.0} & \textbf{0.0\%} & \textbf{2.0} & \textbf{0.0} & \textbf{7.0 (0.0)} & \textbf{14.0 (0.0)} \\
\bottomrule
\end{tabular}%
}
\caption{Head-to-head comparison of EquiCert's deterministic certificates vs.\ statistical confidence intervals and without-replacement confidence sequences at 50\% shared budget (plus 25\% on $n{=}22{,}631$ Re-TACRED-dev; 3-seed means). Unadjusted or active-schedule asymptotic CIs incur 9.1--87.0\% FDR, whereas valid multiplicity-controlled CIs (BH-FDR, Bonferroni FPC, exact Serfling, and \citealp{waudby-smith-ramdas-2020-confidence} WoR-EB CS) certify only 0.0--0.3 reversals on primary suites and 0.0--3.7 even at $n{=}22{,}631$.}
\label{tab:app-stat-ci}
\end{table*}


\begin{thebibliography}{53}
\small\setlength{\itemsep}{1.2pt plus 0.5pt}\setlength{\parsep}{0pt}
\providecommand{\natexlab}[1]{#1}

\bibitem[{Ali(2026)}]{ali2026judge}
Ogous~Chan Ali. 2026.
\newblock \href {https://ogous.dev/publications/llm-judge-under-version-change}
  {{LLM-as-a-Judge Under Version Change: Recalibrate or Re-judge?}}
\newblock Preprint; study package DOI 10.5281/zenodo.23358200.

\bibitem[{Alt et~al.(2020)Alt, Gabryszak, and Hennig}]{alt-etal-2020-tacred}
Christoph Alt, Aleksandra Gabryszak, and Leonhard Hennig. 2020.
\newblock \href {https://doi.org/10.18653/v1/2020.acl-main.142} {{{TACRED}
  Revisited: A Thorough Evaluation of the {TACRED} Relation Extraction Task}}.
\newblock In \emph{Proceedings of the 58th Annual Meeting of the Association
  for Computational Linguistics}, pages 1558--1569. Association for
  Computational Linguistics.

\bibitem[{Alzahrani et~al.(2024)Alzahrani, Alyahya, Alnumay, AlRashed,
  Alsubaie, Almushayqih, Mirza, Alotaibi, Al-Twairesh, Alowisheq, Bari, and
  Khan}]{alzahrani-etal-2024-benchmarks}
Norah Alzahrani, Hisham Alyahya, Yazeed Alnumay, Sultan AlRashed, Shaykhah
  Alsubaie, Yousef Almushayqih, Faisal Mirza, Nouf Alotaibi, Nora Al-Twairesh,
  Areeb Alowisheq, M~Saiful Bari, and Haidar Khan. 2024.
\newblock \href {https://doi.org/10.18653/v1/2024.acl-long.744} {{When
  Benchmarks are Targets: Revealing the Sensitivity of Large Language Model
  Leaderboards}}.
\newblock In \emph{Proceedings of the 62nd Annual Meeting of the Association
  for Computational Linguistics (Volume 1: Long Papers)}, pages 13787--13805.
  Association for Computational Linguistics.

\bibitem[{Arabzadeh and Clarke(2025)}]{arabzadeh-clarke-2025-prompt}
Negar Arabzadeh and Charles L.~A. Clarke. 2025.
\newblock \href {https://doi.org/10.1145/3726302.3730159} {{A Human-AI
  Comparative Analysis of Prompt Sensitivity in LLM-Based Relevance Judgment}}.
\newblock In \emph{Proceedings of the 48th International ACM SIGIR Conference
  on Research and Development in Information Retrieval}, pages 2784--2788. ACM.

\bibitem[{Arviv et~al.(2026)Arviv, Greenewald, Perlitz, Mulian,
  Shmueli-Scheuer, and Choshen}]{arviv-etal-2026-stop}
Ofir Arviv, Kristjan Greenewald, Yotam Perlitz, Hadar Mulian, Michal
  Shmueli-Scheuer, and Leshem Choshen. 2026.
\newblock \href {https://doi.org/10.18653/v1/2026.findings-acl.43} {{Stop
  Guessing When to Stop Testing: Efficient Model Evaluation with Just Enough
  Data}}.
\newblock In \emph{Findings of the Association for Computational Linguistics:
  ACL 2026}, pages 871--881. Association for Computational Linguistics.

\bibitem[{Berrada et~al.(2025)Berrada, Kossen, Bickford~Smith, Razzak, Gal, and
  Rainforth}]{berrada-etal-2025-scaling}
Gabrielle Berrada, Jannik Kossen, Freddie Bickford~Smith, Muhammed Razzak,
  Yarin Gal, and Tom Rainforth. 2025.
\newblock \href
  {https://proceedings.neurips.cc/paper_files/paper/2025/hash/fdb11be1acf5e3724737dd585e590146-Abstract-Conference.html}
  {{Scaling Up Active Testing to Large Language Models}}.
\newblock In \emph{Advances in Neural Information Processing Systems},
  volume~38. Curran Associates, Inc.

\bibitem[{Bowyer et~al.(2026)Bowyer, Locatelli, and
  Cao}]{bowyer-etal-2026-efficient}
Sam Bowyer, Acyr Locatelli, and Kris Cao. 2026.
\newblock \href {https://neurips.cc/virtual/2026/poster/139637} {{Efficient
  Benchmarking Is Just Feature Selection and Multiple Regression}}.
\newblock In \emph{Advances in Neural Information Processing Systems}.

\bibitem[{Brunello et~al.(2026)Brunello, Curaba, Geatti, Mignani, Montanari,
  and Saccomanno}]{brunello-etal-2026-fixing}
Andrea Brunello, Cristian Curaba, Luca Geatti, Michele Mignani, Angelo
  Montanari, and Nicola Saccomanno. 2026.
\newblock \href {https://arxiv.org/abs/2606.02837} {{Fixing {FOLIO} and
  {MALLS}: Verified Annotations and an {LLM}-assisted Framework to Focus Human
  Relabeling}}.
\newblock In \emph{Proceedings of the 2026 Conference on Empirical Methods in
  Natural Language Processing}. Association for Computational Linguistics.

\bibitem[{Carterette et~al.(2006)Carterette, Allan, and
  Sitaraman}]{carterette-etal-2006-minimal}
Ben Carterette, James Allan, and Ramesh Sitaraman. 2006.
\newblock \href {https://doi.org/10.1145/1148170.1148219} {{Minimal Test
  Collections for Retrieval Evaluation}}.
\newblock In \emph{Proceedings of the 29th Annual International ACM SIGIR
  Conference on Research and Development in Information Retrieval}, pages
  268--275. ACM.

\bibitem[{Chatzi et~al.(2024)Chatzi, Straitouri, Thejaswi, and
  Rodriguez}]{chatzi-etal-2024-prediction}
Ivi Chatzi, Eleni Straitouri, Suhas Thejaswi, and Manuel~Gomez Rodriguez. 2024.
\newblock \href {https://doi.org/10.52202/079017-3594} {{Prediction-Powered
  Ranking of Large Language Models}}.
\newblock In \emph{Advances in Neural Information Processing Systems},
  volume~37, pages 113096--113133. Curran Associates, Inc.

\bibitem[{Deshpande et~al.(2014)Deshpande, Hellerstein, and
  Kletenik}]{deshpande-etal-2014-approximation}
Amol Deshpande, Lisa Hellerstein, and Devorah Kletenik. 2014.
\newblock \href {https://doi.org/10.1137/1.9781611973402.107} {{Approximation
  Algorithms for Stochastic Boolean Function Evaluation and Stochastic
  Submodular Set Cover}}.
\newblock In \emph{Proceedings of the 25th Annual ACM-SIAM Symposium on
  Discrete Algorithms}, pages 1453--1466. SIAM.

\bibitem[{Gema et~al.(2025)Gema, Leang, Hong, Devoto, Mancino, Saxena, He,
  Zhao, Du, Ghasemi~Madani, Barale, McHardy, Harris, Kaddour, Van~Krieken, and
  Minervini}]{gema-etal-2025-done}
Aryo~Pradipta Gema, Joshua Ong~Jun Leang, Giwon Hong, Alessio Devoto, Alberto
  Carlo~Maria Mancino, Rohit Saxena, Xuanli He, Yu~Zhao, Xiaotang Du,
  Mohammad~Reza Ghasemi~Madani, Claire Barale, Robert McHardy, Joshua Harris,
  Jean Kaddour, Emile Van~Krieken, and Pasquale Minervini. 2025.
\newblock \href {https://doi.org/10.18653/v1/2025.naacl-long.262} {{Are We Done
  with {MMLU}?}}
\newblock In \emph{Proceedings of the 2025 Conference of the Nations of the
  Americas Chapter of the Association for Computational Linguistics: Human
  Language Technologies (Volume 1: Long Papers)}, pages 5069--5096. Association
  for Computational Linguistics.

\bibitem[{Glazer et~al.(2025)Glazer, Erdil, Besiroglu
  et~al.}]{glazer-etal-2025-frontiermath}
Elliot Glazer, Ege Erdil, Tamay Besiroglu, et~al. 2025.
\newblock \href {https://arxiv.org/abs/2411.04872} {{{F}rontier{M}ath: A
  Benchmark for Evaluating Advanced Mathematical Reasoning in {AI}}}.
\newblock \emph{Preprint}, arXiv:2411.04872.

\bibitem[{Goel et~al.(2025)Goel, Str{\"u}ber, Auzina, Chandra, Kumaraguru,
  Kiela, Prabhu, Bethge, and Geiping}]{goel-etal-2025-great}
Shashwat Goel, Joschka Str{\"u}ber, Ilze~Amanda Auzina, Karuna~K. Chandra,
  Ponnurangam Kumaraguru, Douwe Kiela, Ameya Prabhu, Matthias Bethge, and Jonas
  Geiping. 2025.
\newblock \href {https://proceedings.mlr.press/v267/goel25b.html} {{Great
  Models Think Alike and this Undermines {AI} Oversight}}.
\newblock In \emph{Proceedings of the 42nd International Conference on Machine
  Learning}, volume 267, pages 19621--19678. PMLR.

\bibitem[{Golovin and Krause(2011)}]{golovin-krause-2011-adaptive}
Daniel Golovin and Andreas Krause. 2011.
\newblock \href {https://doi.org/10.1613/jair.3278} {{Adaptive Submodularity:
  Theory and Applications in Active Learning and Stochastic Optimization}}.
\newblock \emph{Journal of Artificial Intelligence Research}, 42:427--486.

\bibitem[{Gu et~al.(2026)Gu, Sun, Gang, and Xia}]{gu-etal-2026-anytime}
Runzhe Gu, Wenguang Sun, Bowen Gang, and Xintao Xia. 2026.
\newblock \href {https://proceedings.mlr.press/v306/gu26l.html} {{Anytime-Valid
  Inference for Online Ranking of Large Language Models}}.
\newblock In \emph{Proceedings of the 43rd International Conference on Machine
  Learning}, volume 306, pages 37229--37260. PMLR.

\bibitem[{Hara et~al.(2024)Hara, Matsuura, Honda, and
  Ito}]{hara-etal-2024-active}
Satoshi Hara, Mitsuru Matsuura, Junya Honda, and Shinji Ito. 2024.
\newblock \href {https://doi.org/10.1007/s10994-024-06603-1} {{Active Model
  Selection: A Variance Minimization Approach}}.
\newblock \emph{Machine Learning}, 113:8327--8345.

\bibitem[{Hariri et~al.(2026)Hariri, Hinczewski, Ma, and
  Chaudhary}]{hariri-etal-2026-ranking}
Mohsen Hariri, Michael Hinczewski, Jing Ma, and Vipin Chaudhary. 2026.
\newblock \href {https://doi.org/10.18653/v1/2026.acl-long.1544} {{Ranking
  Reasoning {LLM}s under Test-Time Scaling}}.
\newblock In \emph{Proceedings of the 64th Annual Meeting of the Association
  for Computational Linguistics (Volume 1: Long Papers)}, pages 33437--33478.
  Association for Computational Linguistics.

\bibitem[{Holzm{\"u}ller et~al.(2023)Holzm{\"u}ller, Zaverkin, K{\"a}stner, and
  Steinwart}]{holzmuller-etal-2023-framework}
David Holzm{\"u}ller, Viktor Zaverkin, Johannes K{\"a}stner, and Ingo
  Steinwart. 2023.
\newblock \href {https://www.jmlr.org/papers/v24/22-0937.html} {{A Framework
  and Benchmark for Deep Batch Active Learning for Regression}}.
\newblock \emph{Journal of Machine Learning Research}, 24(164):1--81.

\bibitem[{Huang et~al.(2026)Huang, Li, Ling, Lin, Zhong, and
  Wu}]{huang-etal-2026-zipbench}
Zhongzhan Huang, Junxin Li, Guoming Ling, Yupei Lin, Shanshan Zhong, and Hefeng
  Wu. 2026.
\newblock \href {https://doi.org/10.18653/v1/2026.emnlp-main.1879}
  {{{Z}ip{B}ench: Low-Cost Framework for Compressing Comprehensive Benchmarks
  of Large Language Models}}.
\newblock In \emph{Proceedings of the 2026 Conference on Empirical Methods in
  Natural Language Processing}, pages 42839--42869. Association for
  Computational Linguistics.

\bibitem[{Kossen et~al.(2021)Kossen, Farquhar, Gal, and
  Rainforth}]{kossen-etal-2021-active}
Jannik Kossen, Sebastian Farquhar, Yarin Gal, and Tom Rainforth. 2021.
\newblock \href {https://proceedings.mlr.press/v139/kossen21a.html} {{Active
  Testing: Sample-Efficient Model Evaluation}}.
\newblock In \emph{Proceedings of the 38th International Conference on Machine
  Learning}, volume 139, pages 5753--5763. PMLR.

\bibitem[{Lewenstein et~al.(2013)Lewenstein, Munro, and
  Raman}]{lewenstein-etal-2013-succinct}
Moshe Lewenstein, J.~Ian Munro, and Venkatesh Raman. 2013.
\newblock \href {https://arxiv.org/abs/1306.4287} {{Succinct Data Structures
  for Representing Equivalence Classes}}.
\newblock \emph{Preprint}, arXiv:1306.4287.

\bibitem[{Li and Xiong(2025)}]{li-xiong-2025-towards}
Guohong Li and Deyi Xiong. 2025.
\newblock \href {https://doi.org/10.18653/v1/2025.emnlp-main.716} {{Towards
  Optimal Evaluation Efficiency for Large Language Models}}.
\newblock In \emph{Proceedings of the 2025 Conference on Empirical Methods in
  Natural Language Processing}, pages 14176--14183. Association for
  Computational Linguistics.

\bibitem[{Li et~al.(2025)Li, Ma, Ballesteros, Benajiba, and
  Horwood}]{li-etal-2025-active}
Yang Li, Jie Ma, Miguel Ballesteros, Yassine Benajiba, and Graham Horwood.
  2025.
\newblock \href {https://proceedings.mlr.press/v267/li25bp.html} {{Active
  Evaluation Acquisition for Efficient {LLM} Benchmarking}}.
\newblock In \emph{Proceedings of the 42nd International Conference on Machine
  Learning}, volume 267, pages 35581--35602. PMLR.

\bibitem[{Liu et~al.(2022)Liu, Swayamdipta, Smith, and
  Choi}]{liu-etal-2022-wanli}
Alisa Liu, Swabha Swayamdipta, Noah~A. Smith, and Yejin Choi. 2022.
\newblock \href {https://doi.org/10.18653/v1/2022.findings-emnlp.508}
  {{{WANLI}: Worker and {AI} Collaboration for Natural Language Inference
  Dataset Creation}}.
\newblock In \emph{Findings of the Association for Computational Linguistics:
  EMNLP 2022}, pages 6826--6847. Association for Computational Linguistics.

\bibitem[{Maia~Polo et~al.(2024)Maia~Polo, Weber, Choshen, Sun, Xu, and
  Yurochkin}]{maia-polo-etal-2024-tinybenchmarks}
Felipe Maia~Polo, Lucas Weber, Leshem Choshen, Yuekai Sun, Gongjun Xu, and
  Mikhail Yurochkin. 2024.
\newblock \href {https://proceedings.mlr.press/v235/maia-polo24a.html}
  {{tiny{B}enchmarks: Evaluating {LLM}s with Fewer Examples}}.
\newblock In \emph{Proceedings of the 41st International Conference on Machine
  Learning}, volume 235, pages 34303--34326. PMLR.

\bibitem[{Montanaro(2010)}]{montanaro-2010-nonadaptive}
Ashley Montanaro. 2010.
\newblock \href {https://arxiv.org/abs/1001.0018} {{Nonadaptive Quantum Query
  Complexity}}.
\newblock \emph{Preprint}, arXiv:1001.0018.

\bibitem[{Nakov et~al.(2016)Nakov, Ritter, Rosenthal, Sebastiani, and
  Stoyanov}]{nakov-etal-2016-semeval}
Preslav Nakov, Alan Ritter, Sara Rosenthal, Fabrizio Sebastiani, and Veselin
  Stoyanov. 2016.
\newblock \href {https://doi.org/10.18653/v1/S16-1001} {{{S}em{E}val-2016 Task
  4: Sentiment Analysis in {T}witter}}.
\newblock In \emph{Proceedings of the 10th International Workshop on Semantic
  Evaluation (SemEval-2016)}, pages 1--18. Association for Computational
  Linguistics.

\bibitem[{Nash et~al.(2010)Nash, Segoufin, and Vianu}]{nash-etal-2010-views}
Alan Nash, Luc Segoufin, and Victor Vianu. 2010.
\newblock \href {https://doi.org/10.1145/1806907.1806913} {{Views and Queries:
  Determinacy and Rewriting}}.
\newblock \emph{ACM Transactions on Database Systems}, 35(3):1--41.

\bibitem[{Nguyen et~al.(2018)Nguyen, Ramanan, and
  Fowlkes}]{nguyen-etal-2018-active}
Phuc Nguyen, Deva Ramanan, and Charless Fowlkes. 2018.
\newblock \href {https://proceedings.mlr.press/v80/nguyen18d.html} {{Active
  Testing: An Efficient and Robust Framework for Estimating Accuracy}}.
\newblock In \emph{Proceedings of the 35th International Conference on Machine
  Learning}, volume~80, pages 3759--3768. PMLR.

\bibitem[{Nie et~al.(2020)Nie, Zhou, and Bansal}]{nie-etal-2020-learn}
Yixin Nie, Xiang Zhou, and Mohit Bansal. 2020.
\newblock \href {https://doi.org/10.18653/v1/2020.emnlp-main.734} {{What Can We
  Learn from Collective Human Opinions on Natural Language Inference Data?}}
\newblock In \emph{Proceedings of the 2020 Conference on Empirical Methods in
  Natural Language Processing (EMNLP)}, pages 9131--9143. Association for
  Computational Linguistics.

\bibitem[{Northcutt et~al.(2021)Northcutt, Athalye, and
  Mueller}]{northcutt-etal-2021-pervasive}
Curtis Northcutt, Anish Athalye, and Jonas Mueller. 2021.
\newblock \href
  {https://datasets-benchmarks-proceedings.neurips.cc/paper_files/paper/2021/file/f2217062e9a397a1dca429e7d70bc6ca-Paper-round1.pdf}
  {{Pervasive Label Errors in Test Sets Destabilize Machine Learning
  Benchmarks}}.
\newblock In \emph{Proceedings of the Neural Information Processing Systems
  Track on Datasets and Benchmarks}, volume~1.

\bibitem[{Okanovic et~al.(2025)Okanovic, Kirsch, Kasper, Hoefler, Krause, and
  G{\"u}rel}]{okanovic-etal-2025-models}
Patrik Okanovic, Andreas Kirsch, Jannes Kasper, Torsten Hoefler, Andreas
  Krause, and Nezihe~Merve G{\"u}rel. 2025.
\newblock \href {https://proceedings.mlr.press/v258/okanovic25a.html} {{All
  Models Are Wrong, Some Are Useful: Model Selection with Limited Labels}}.
\newblock In \emph{Proceedings of the 28th International Conference on
  Artificial Intelligence and Statistics}, volume 258, pages 2035--2043. PMLR.

\bibitem[{Panthi and Abdelfattah(2026)}]{panthi-abdelfattah-2026-same}
Sugam Panthi and Rabab Abdelfattah. 2026.
\newblock \href {https://doi.org/10.18653/v1/2026.findings-emnlp.1305} {{Same
  Ranking, Different Winner: How Scoring Targets Shape {LLM} Memory
  Benchmarks}}.
\newblock In \emph{Findings of the Association for Computational Linguistics:
  EMNLP 2026}, pages 27590--27606. Association for Computational Linguistics.

\bibitem[{Parry et~al.(2025)Parry, Fr{\"o}be, Scells, Schlatt, Faggioli,
  Zerhoudi, MacAvaney, and Yang}]{parry-etal-2025-variations}
Andrew Parry, Maik Fr{\"o}be, Harrisen Scells, Ferdinand Schlatt, Guglielmo
  Faggioli, Saber Zerhoudi, Sean MacAvaney, and Eugene Yang. 2025.
\newblock \href {https://doi.org/10.1145/3726302.3730308} {{Variations in
  Relevance Judgments and the Shelf Life of Test Collections}}.
\newblock In \emph{Proceedings of the 48th International ACM SIGIR Conference
  on Research and Development in Information Retrieval}, pages 3387--3397. ACM.

\bibitem[{Phan et~al.(2026)Phan, Gatti, Han, Li et~al.}]{phan-etal-2026-hle}
Long Phan, Alice Gatti, Ziwen Han, Nathaniel Li, et~al. 2026.
\newblock \href {https://doi.org/10.1038/s41586-025-09962-4} {{A Benchmark of
  Expert-Level Academic Questions to Assess {AI} Capabilities}}.
\newblock \emph{Nature}, 649(8099):1139--1146.

\bibitem[{Prabhu et~al.(2024)Prabhu, Udandarao, Torr, Bethge, Bibi, and
  Albanie}]{prabhu-etal-2024-efficient}
Ameya Prabhu, Vishaal Udandarao, Philip Torr, Matthias Bethge, Adel Bibi, and
  Samuel Albanie. 2024.
\newblock \href {https://doi.org/10.52202/079017-2357} {{Efficient Lifelong
  Model Evaluation in an Era of Rapid Progress}}.
\newblock In \emph{Advances in Neural Information Processing Systems},
  volume~37, pages 74089--74121. Curran Associates, Inc.

\bibitem[{Rahmani et~al.(2025)Rahmani, Siro, Aliannejadi, Craswell, Clarke,
  Faggioli, Mitra, Thomas, and Yilmaz}]{rahmani-etal-2025-judging}
Hossein~A. Rahmani, Clemencia Siro, Mohammad Aliannejadi, Nick Craswell,
  Charles L.~A. Clarke, Guglielmo Faggioli, Bhaskar Mitra, Paul Thomas, and
  Emine Yilmaz. 2025.
\newblock \href {https://arxiv.org/abs/2502.13908} {{Judging the Judges: A
  Collection of {LLM}-Generated Relevance Judgements}}.
\newblock \emph{Preprint}, arXiv:2502.13908.

\bibitem[{Rodriguez et~al.(2021)Rodriguez, Barrow, Hoyle, Lalor, Jia, and
  Boyd-Graber}]{rodriguez-etal-2021-evaluation}
Pedro Rodriguez, Joe Barrow, Alexander Hoyle, John~P. Lalor, Robin Jia, and
  Jordan Boyd-Graber. 2021.
\newblock \href {https://doi.org/10.18653/v1/2021.acl-long.346} {{Evaluation
  Examples are not Equally Informative: How should that change {NLP}
  Leaderboards?}}
\newblock In \emph{Proceedings of the 59th Annual Meeting of the Association
  for Computational Linguistics and the 11th International Joint Conference on
  Natural Language Processing (Volume 1: Long Papers)}, pages 4486--4503.
  Association for Computational Linguistics.

\bibitem[{Rosenthal et~al.(2017)Rosenthal, Farra, and
  Nakov}]{rosenthal-etal-2017-semeval}
Sara Rosenthal, Noura Farra, and Preslav Nakov. 2017.
\newblock \href {https://doi.org/10.18653/v1/S17-2088} {{{S}em{E}val-2017 Task
  4: Sentiment Analysis in {T}witter}}.
\newblock In \emph{Proceedings of the 11th International Workshop on Semantic
  Evaluation (SemEval-2017)}, pages 502--518. Association for Computational
  Linguistics.

\bibitem[{Sawade et~al.(2012)Sawade, Landwehr, and
  Scheffer}]{sawade-etal-2012-active}
Christoph Sawade, Niels Landwehr, and Tobias Scheffer. 2012.
\newblock \href
  {https://proceedings.neurips.cc/paper_files/paper/2012/hash/92fb0c6d1758261f10d052e6e2c1123c-Abstract.html}
  {{Active Comparison of Prediction Models}}.
\newblock In \emph{Advances in Neural Information Processing Systems},
  volume~25. Curran Associates, Inc.

\bibitem[{Stoica et~al.(2021)Stoica, Platanios, and
  P{\'o}czos}]{stoica-etal-2021-retacred}
George Stoica, Emmanouil~Antonios Platanios, and Barnab{\'a}s P{\'o}czos. 2021.
\newblock \href {https://ojs.aaai.org/index.php/AAAI/article/view/17631}
  {{{R}e-{TACRED}: Addressing Shortcomings of the {TACRED} Dataset}}.
\newblock In \emph{Proceedings of the AAAI Conference on Artificial
  Intelligence}, volume~35, pages 13843--13850.

\bibitem[{Takehi et~al.(2025)Takehi, Voorhees, Sakai, and
  Soboroff}]{takehi-etal-2025-lara}
Rikiya Takehi, Ellen~M. Voorhees, Tetsuya Sakai, and Ian Soboroff. 2025.
\newblock \href {https://doi.org/10.1145/3726302.3729916} {{{LLM}-Assisted
  Relevance Assessments: When Should We Ask {LLM}s for Help?}}
\newblock In \emph{Proceedings of the 48th International ACM SIGIR Conference
  on Research and Development in Information Retrieval}, pages 95--105. ACM.

\bibitem[{Vendrow et~al.(2025)Vendrow, Vendrow, Beery, and
  Madry}]{vendrow-etal-2025-platinum}
Joshua Vendrow, Edward Vendrow, Sara Beery, and Aleksander Madry. 2025.
\newblock \href {https://arxiv.org/abs/2502.03461} {{Do Large Language Model
  Benchmarks Test Reliability?}}
\newblock \emph{Preprint}, arXiv:2502.03461.

\bibitem[{Vivek et~al.(2024)Vivek, Ethayarajh, Yang, and
  Kiela}]{vivek-etal-2024-anchor}
Rajan Vivek, Kawin Ethayarajh, Diyi Yang, and Douwe Kiela. 2024.
\newblock \href {https://doi.org/10.18653/v1/2024.eacl-long.95} {{Anchor
  Points: Benchmarking Models with Much Fewer Examples}}.
\newblock In \emph{Proceedings of the 18th Conference of the European Chapter
  of the Association for Computational Linguistics (Volume 1: Long Papers)},
  pages 1576--1601. Association for Computational Linguistics.

\bibitem[{Waudby-Smith and Ramdas(2020)}]{waudby-smith-ramdas-2020-confidence}
Ian Waudby-Smith and Aaditya Ramdas. 2020.
\newblock \href
  {https://proceedings.neurips.cc/paper_files/paper/2020/hash/e96c7de8f6390b1e6c71556e4e0a4959-Abstract.html}
  {{Confidence Sequences for Sampling without Replacement}}.
\newblock In \emph{Advances in Neural Information Processing Systems},
  volume~33, pages 20204--20214. Curran Associates, Inc.

\bibitem[{Weber-Genzel et~al.(2024)Weber-Genzel, Peng, De~Marneffe, and
  Plank}]{weber-genzel-etal-2024-varierr}
Leon Weber-Genzel, Siyao Peng, Marie-Catherine De~Marneffe, and Barbara Plank.
  2024.
\newblock \href {https://doi.org/10.18653/v1/2024.acl-long.123} {{{V}ari{E}rr
  {NLI}: Separating Annotation Error from Human Label Variation}}.
\newblock In \emph{Proceedings of the 62nd Annual Meeting of the Association
  for Computational Linguistics (Volume 1: Long Papers)}, pages 2256--2269.
  Association for Computational Linguistics.

\bibitem[{White et~al.(2025)White, Dooley, Roberts
  et~al.}]{white-etal-2025-livebench}
Colin White, Samuel Dooley, Manley Roberts, et~al. 2025.
\newblock \href {https://arxiv.org/abs/2406.19314} {{{L}ive{B}ench: A
  Challenging, Contamination-Limited {LLM} Benchmark}}.
\newblock In \emph{The Thirteenth International Conference on Learning
  Representations}.

\bibitem[{Yao et~al.(2026)Yao, Zhang, Song, Yao, Fu, Sun, Wei, Jiang, Yang, and
  Wang}]{yao-etal-2026-rankcert}
Zhengtao Yao, Hongbo Zhang, Liuyang Song, Haoyang Yao, Rong Fu, Jingyu Sun,
  Chenhao Wei, Lingyu Jiang, Guang Yang, and Siheng Wang. 2026.
\newblock \href {https://arxiv.org/abs/2612.04061} {{RankCert: Certifying Close
  Comparisons in {AI} Leaderboards with {FDR}-Controlled Deployment
  Decisions}}.
\newblock \emph{Preprint}, arXiv:2612.04061.

\bibitem[{Zhai et~al.(2026)Zhai, Wang, Wang
  et~al.}]{zhai-etal-2026-hle-verified}
Weiqi Zhai, Zhihai Wang, Jinghang Wang, et~al. 2026.
\newblock \href {https://arxiv.org/abs/2602.13964} {{{HLE}-{V}erified: A
  Systematic Verification and Structured Revision of {H}umanity's {L}ast
  {E}xam}}.
\newblock \emph{Preprint}, arXiv:2602.13964.

\bibitem[{Zhang et~al.(2025)Zhang, Dorner, and
  Hardt}]{zhang-etal-2025-benchmark}
Guanhua Zhang, Florian~E. Dorner, and Moritz Hardt. 2025.
\newblock \href {https://doi.org/10.52202/085713-4528} {{How Benchmark
  Prediction from Fewer Data Misses the Mark}}.
\newblock In \emph{Advances in Neural Information Processing Systems},
  volume~38, pages 135638--135678. Curran Associates, Inc.

\bibitem[{Zhou et~al.(2026)Zhou, Huang, Zhao, Han, Wang, Chen, Yang, Bao, Dong,
  Xu, Zhu, Cao, and Zhao}]{zhou-etal-2026-lost}
Hongli Zhou, Hui Huang, Ziqing Zhao, Lvyuan Han, Huicheng Wang, Kehai Chen,
  Muyun Yang, Wei Bao, Jian Dong, Bing Xu, Conghui Zhu, Hailong Cao, and Tiejun
  Zhao. 2026.
\newblock \href {https://doi.org/10.1609/aaai.v40i41.40814} {{Lost in
  Benchmarks? Rethinking Large Language Model Benchmarking with Item Response
  Theory}}.
\newblock In \emph{Proceedings of the AAAI Conference on Artificial
  Intelligence}, volume~40, pages 35085--35093.

\bibitem[{Zouhar et~al.(2025)Zouhar, Cui, and Sachan}]{zouhar-etal-2025-select}
Vil{\'e}m Zouhar, Peng Cui, and Mrinmaya Sachan. 2025.
\newblock \href {https://doi.org/10.1162/tacl.a.60} {{How to Select Datapoints
  for Efficient Human Evaluation of {NLG} Models?}}
\newblock \emph{Transactions of the Association for Computational Linguistics},
  13:1789--1811.

\end{thebibliography}
\end{document}